\PassOptionsToPackage{hyphens}{url}
\PassOptionsToPackage{table,dvipsnames}{xcolor}
\documentclass[11pt, a4paper]{preprint_class}

\usepackage[utf8]{inputenc}
\usepackage[T1]{fontenc}
\usepackage{url}
\usepackage{graphicx}
\usepackage{booktabs}
\usepackage{amsmath, amssymb, amsfonts, bm}
\usepackage{xcolor}
\usepackage{microtype}
\usepackage{xspace}
\definecolor{linkblue}{rgb}{0,0.08,0.45}
\usepackage[pagebackref=false, breaklinks=true, colorlinks,
            allcolors=linkblue, bookmarks=false]{hyperref}
\usepackage{natbib}
\usepackage{pgfplots}
\pgfplotsset{compat=1.18}
\usepgfplotslibrary{groupplots,colorbrewer}
\usetikzlibrary{matrix,positioning,calc,arrows.meta}
\usepackage{multirow}
\usepackage[section]{placeins}
\usepackage{nicematrix}
\usepackage{pifont}

\definecolor{tableheader}{HTML}{F2F2F2}
\definecolor{tablesection}{HTML}{F5F5F5}
\definecolor{ourrow}{HTML}{E8E8FF}
\definecolor{casegood}{RGB}{24,135,84}
\definecolor{casebad}{RGB}{195,55,65}
\newcommand{\cmark}{\textcolor{casegood}{\ding{51}}}
\newcommand{\xmark}{\textcolor{casebad}{\ding{55}}}
\newcommand{\best}[1]{{\bfseries\boldmath #1}}%
\newcommand{\second}[1]{\underline{#1}}
\newcommand{\tablestyle}{\setlength{\aboverulesep}{0pt}\setlength{\belowrulesep}{0pt}\renewcommand{\arraystretch}{1.16}}
\usepackage{amsthm}
\usepackage{algorithm}
\usepackage{algpseudocode}
\usepackage[capitalise,noabbrev]{cleveref}


\usepackage{titletoc}%
\usepackage{aliascnt}

\newaliascnt{assumption}{proposition}\aliascntresetthe{assumption}
\newaliascnt{definition}{proposition}\aliascntresetthe{definition}
\newaliascnt{lemma}{proposition}\newtheorem{lemma}[lemma]{Lemma}\aliascntresetthe{lemma}%
\crefname{assumption}{Assumption}{Assumptions}
\crefname{definition}{Definition}{Definitions}
\crefname{lemma}{Lemma}{Lemmas}

\usepackage{amsmath,amsfonts,bm}

\def\eqref#1{equation~\ref{#1}}

\def\1{\bm{1}}

\DeclareMathAlphabet{\mathsfit}{\encodingdefault}{\sfdefault}{m}{sl}
\SetMathAlphabet{\mathsfit}{bold}{\encodingdefault}{\sfdefault}{bx}{n}

\renewcommand{\eqref}[1]{\textup{(\ref{#1})}}
\setcitestyle{authoryear,round}
\newcommand{\uwlogo}[1][1em]{\raisebox{-0.15\height}{\includegraphics[height=#1]{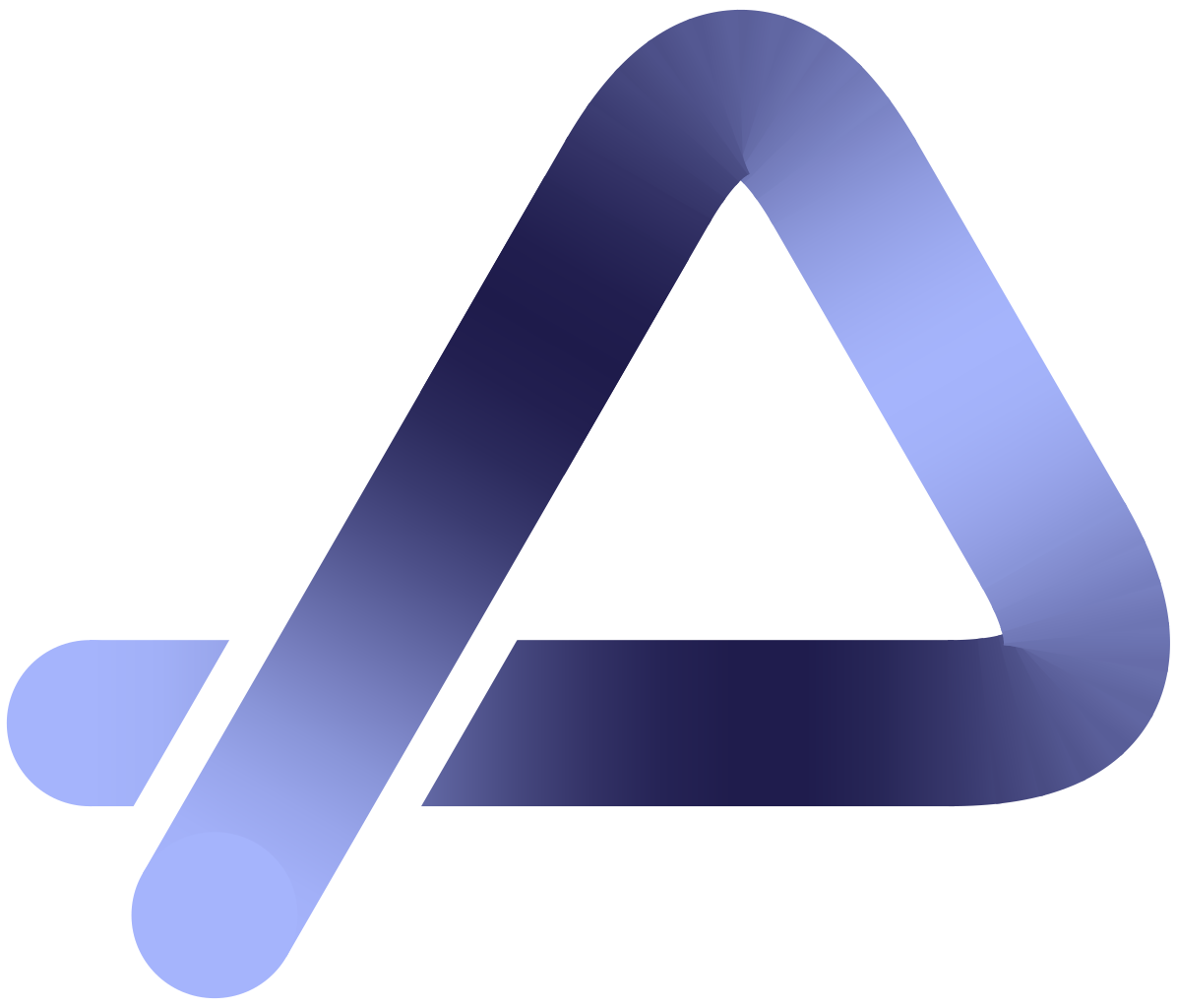}}}
\newcommand{\Unwrite}{Unwrite\xspace}
\newcommand{\UnwriteTab}{\textbf{Unwrite}}

\newcommand{\dirdown}{\ensuremath{\downarrow}}
\newcommand{\dirzero}{\ensuremath{\to 0}}
\newcommand{\dirreplay}{\ensuremath{\to}\,replay}

\renewcommand{\runningtitle}{\uwlogo[1.1em]\ Unwrite: Deleting Records from Linear Attention Memory without Replay}

\makeatletter
\patchcmd{\renderheaderbox}{\textbf{Project Website:}}{\textbf{Project page:}}{}%
  {\errmessage{Could not patch the project page label in \string\renderheaderbox}}
\makeatother

\codelink{https://github.com/yihao-qiao/Unwrite}
\renewcommand\urlheaderfont{\color{linkblue}\fontsize{8}{10}\selectfont}
\projecturl{https://yihao-qiao.github.io/Unwrite/}

\title{\raisebox{-0.1\height}{\includegraphics[height=1.15em]{assets/unwrite_logo.png}}\ %
Unwrite: Deleting Records from Linear Attention Memory without Replay}

\author[1]{Yihao Qiao}
\author[2]{Sihao Hu}

\affil[1]{New York University}
\affil[2]{Georgia Institute of Technology}

\begin{abstract}
Deleting a record read at inference time is important for language model assistants when a user has entered wrong or sensitive information. Softmax attention can drop the keys and values of the record, but linear attention mixes every token into fixed-size recurrent states without per-token entries. We identify two limitations of the existing remedies: (i)~replay reprocesses everything read after the record, and (ii)~cheaper remedies subtract a difference saved when the record is read and miss the record's effect on later tokens. We propose \textbf{Unwrite}, which addresses both limitations by maintaining the record-free state alongside the model as it reads the text. Specifically, \Unwrite runs the model on a copy of its state that skips the record and stores the difference between the two states at low rank. This copy reads every later token in the same forward pass as the model and thus captures the record's effect on these tokens. While needing neither the text nor a checkpoint, a single deletion is one addition that equals replay at full rank on purely recurrent models. Empirically, \Unwrite matches replay on answers on three linear attention models and removes more of the record's effect than attention masking on a hybrid model. Since its extra work is done during reading, a deletion takes about 1.4~ms and is up to $739\times$ faster than checkpoint replay on Gated DeltaNet 1.3B.

\end{abstract}

\begin{document}
\maketitle

\newenvironment{Itemize}{
    \begin{itemize}[leftmargin=*]
    \setlength{\itemsep}{0pt}
    \setlength{\topsep}{0pt}
    \setlength{\partopsep}{0pt}
    \setlength{\parskip}{1pt}}
{\end{itemize}}
\setlength{\leftmargini}{9pt}

\section{Introduction}
\label{sec:intro}

\begin{figure}[t]
  \centering
  \input{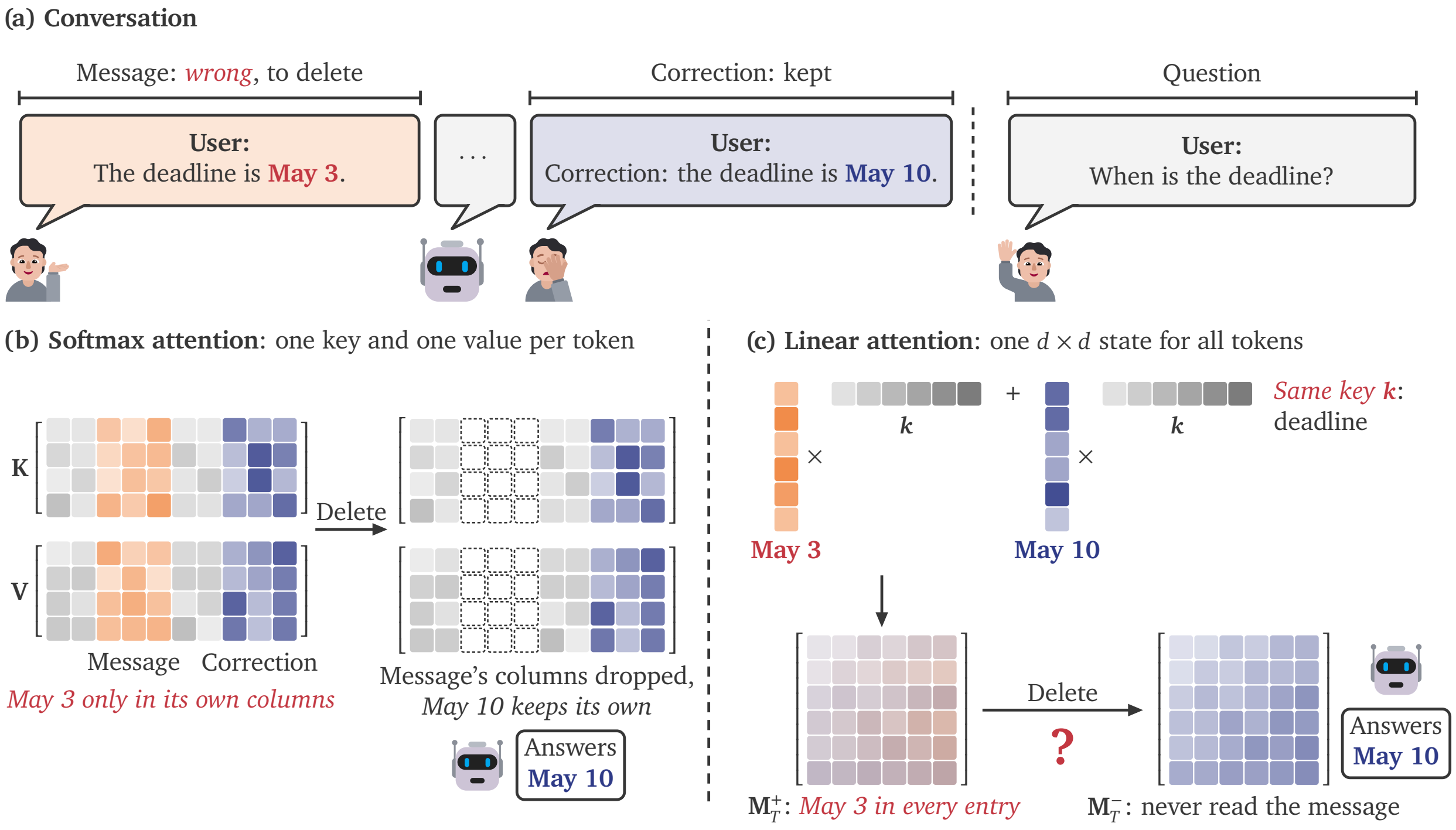}
  \caption{\textbf{Deleting a message from softmax attention and from linear attention.} (a)~The user corrects a wrong deadline and deletes the wrong message. The model should answer May 10, as a model that never read that message would. (b)~Softmax attention drops the message's keys and values. (c)~Linear attention adds every token's write $\bm{v}_t \bm{k}_t^\top$ to one state, which has no entry to drop. One layer is drawn.}
  \label{fig:overview}
\end{figure}

Deleting what a language model has read at inference time is a critical task in real use. Users often enter wrong or sensitive information and want later outputs to be free of its influence \citep{li2026kveraser}. A user who gives a wrong deadline early in a long conversation and corrects it later wants the wrong message gone, as shown in \cref{fig:overview}a. An agent that rolls back an action faces the same request \citep{zhang2026aborted}, and so does a runtime that replaces a superseded record \citep{xu2026longlived}. In each case the model should behave as if it had never read the deleted text. We refer to such a span of text as a \emph{record}. In 100 needle contexts of \citet{li2026kveraser}, a later sentence gives the key string of an earlier one a new value. With the earlier sentence kept, Gated DeltaNet 1.3B returns the new value in only 32 contexts, compared to all 100 after replay. This highlights the need to remove the record itself from the state.

In softmax attention every token keeps its own key and value. Deleting a record drops its entries from the cache (\cref{fig:overview}b). The record still influences the entries of later tokens. KVEraser \citep{li2026kveraser} learns to counteract this influence. Linear attention instead adds the write of every token into one matrix state per head \citep{yang2023gated,yang2024gated,dao2024transformers}, as shown in \cref{fig:overview}c. The state after token $t$ is $\mathbf{M}_t = \mathbf{M}_{t-1} \mathbf{A}_t + \mathbf{B}_t$, where $\mathbf{A}_t$ decays or edits the stored content and $\mathbf{B}_t$ is the write of token $t$. The writes of the record are mixed with everything before and after them. No part of the state belongs only to the record \citep{lee2026linear}.

The exact remedy is replay, which restores the state before the record and reprocesses all later text \citep{liu2026tailreplay,liou2026replayssm}. This recomputation leads to a cost that grows with the text read after the record and reaches about 1~s per deletion after 16K tokens on Gated DeltaNet 1.3B. Replay also requires keeping the text and a checkpoint until the deletion is requested.

Cheaper remedies avoid this cost, typically by saving the difference that the record leaves in the state but still subtracting it as if later tokens had not read the record. However, the layers below a later token have read the record. The token therefore updates the state differently in the two runs. The difference $\bm{\Delta}_t$ between the runs with and without the record follows a linear time-varying system \citep{astrom2021feedback},
\begin{equation}
  \bm{\Delta}_t = \bm{\Delta}_{t-1} \mathbf{A}^+_t + \mathbf{F}_t ,
  \label{eq:intro-recursion}
\end{equation}
where $\mathbf{A}^+_t$ is the transition of the run that read the record and the \emph{forcing term} $\mathbf{F}_t$ is the difference between the updates of token $t$ in the two runs.

Unrolled from the end of the record, its solution is the \emph{initial condition response} of the difference at that point plus the \emph{forced response} built up by the later forcing terms \citep{astrom2021feedback}. The forced response is zero when the record ends and concentrates on later text that repeats the record's content. Subtracting the propagated difference thus removes the record but leaves the forced response in the later text. This error does \emph{collateral damage} to records that should stay, as \citet{lee2026linear} call the harm of an edit to unrelated facts. Instruction-only forgetting and attention masking leave the recurrent state unchanged and thus keep part of the record's effect on the answers.

To address the limitations of replay and of these cheaper remedies, we propose \textbf{Unwrite}, which deletes a record precisely without the cost of replay at deletion time. From the moment a record is read, \Unwrite runs a second row of the batch that skips the record. The model's own forward step advances this row. The forcing terms thus enter the difference exactly as in the run without the record. \Unwrite stores the difference at low rank. A deletion adds it to the state in one step, without the text or a checkpoint. This design moves the work of replay into the read and leaves a deletion time of about 1.4~ms, independent of the length of the later text. Without truncation the counterfactual row is replay on purely recurrent models. Hence the error of a single deletion by \Unwrite on these models comes only from the rank of the stored difference.

Our contributions are as follows:
\begin{Itemize}
    \item We propose \Unwrite, which deletes a record precisely without the cost of replay at deletion time. A single deletion equals replay at full rank on purely recurrent models. Its deletion needs neither the text nor work that grows with the text read after the record.
    \item We provide an analysis of the failure of cheaper remedies. The effect they miss concentrates on later text that repeats the record's content. It damages records that should stay, even when the answers about the deleted record match replay.
    \item On three purely recurrent models, \Unwrite matches replay on answers where the propagated subtraction damages later records. On a hybrid model it removes more of the record's effect than attention masking. A deletion takes about 1.4~ms and is up to $739\times$ faster than checkpoint replay.
\end{Itemize}

\section{Related Work}
\label{sec:related}

\paragraph{Deleting a record from inference-time state.} Deleting text from an inference-time memory has been studied for both the attention cache \citep{li2026kveraser} and recurrent states \citep{ramesh2026exact}. KVEraser learns to replace the cache entries of an erased span so as to counteract their influence on later entries \citep{li2026kveraser}. \citet{ramesh2026exact} proves that carrying the state difference saved after the record through the later transitions reaches the record-free state if and only if the forced response cancels, finds that it does not, and certifies checkpoint replay instead. \Unwrite keeps the shared state and the later writes as they are and produces the forcing term while the text is read.

\paragraph{Memory in linear attention.} Linear attention turns attention into a recurrence over a matrix state \citep{katharopoulos2020transformers}. \citet{lee2026linear} analyze pretrained linear attention models as memories: facts are written and read through a small number of heads and remain causally coupled in the shared state. Replacing the state by that of a run in which a fact never appeared removes the fact, which they use as an oracle diagnostic. We take the record-free state as the target and ask how to reach it without the oracle run.

\paragraph{Unlearning and editing.} Machine unlearning removes the influence of training data from the weights, with retraining as the reference \citep{bourtoule2019machine,graves2020amnesiac,wu2020deltagrad,thudi2021unrolling,yu2025impossibility}. TOFU, MUSE and OpenUnlearning evaluate it on language models \citep{maini2024tofu,shi2024muse,dorna2025openunlearning}, and in-context unlearning does so through the prompt \citep{pawelczyk2023incontext}. Our records were never trained on: they enter at inference time, their effect lives in the running state, and the reference is replay of the same model without them. See \cref{app:related} for more related work.

\section{Background}
\label{sec:recursion}

This section states the deletion problem, writes the record's difference as one recurrence, and places the existing methods inside it.

\subsection{Preliminaries: Linear Attention and Deletion}
\label{sec:setting}

For each head, a linear attention layer keeps a matrix state $\mathbf{M}_t \in \mathbb{R}^{d_v \times d_k}$ that is updated once per token and read by a query:
\begin{equation}
  \mathbf{M}_t = \mathbf{M}_{t-1} \mathbf{A}_t + \mathbf{B}_t, \qquad \bm{o}_t = \mathbf{M}_t \bm{q}_t .
  \label{eq:affine}
\end{equation}
In the row-vector convention, gated linear attention (GLA) uses $\mathbf{A}_t = \operatorname{diag}(\bm{\alpha}_t)$ and $\mathbf{B}_t = \bm{v}_t \bm{k}_t^\top$ \citep{yang2023gated}, and Gated DeltaNet (GDN) uses $\mathbf{A}_t = \alpha_t (\mathbf{I} - \beta_t \bm{k}_t \bm{k}_t^\top)$ and $\mathbf{B}_t = \beta_t \bm{v}_t \bm{k}_t^\top$ with an $\ell_2$-normalized key and $\beta_t \in (0, 1)$ \citep{yang2024gated}. Here, $\bm{q}_t, \bm{k}_t \in \mathbb{R}^{d_k}$ and $\bm{v}_t \in \mathbb{R}^{d_v}$ are the query, key and value of token $t$, and the decays $\bm{\alpha}_t = e^{\bm{g}_t} \in (0, 1)^{d_k}$ (one per key channel) and $\alpha_t = e^{g_t} \in (0, 1)$. We write $\mathbf{M}_t$ for the collection of all states of the model after token $t$ (every head of every layer, together with the short-convolution caches), and $\mathcal{F}_{x}$ for one forward step of the model on token $x$, so that $\mathbf{M}_t = \mathcal{F}_{x_t}(\mathbf{M}_{t-1})$.

A \emph{record} is a span of tokens $x_{\tau_0+1}, \ldots, x_\tau$ inside a longer context. The model reads the context up to some time $T > \tau$, and at time $T$ the record must be deleted. The reference is the \emph{record-free} state $\mathbf{M}^-_T$: the state the same model reaches on the same context with the record omitted. We write $\mathbf{M}^+_t$ for the state of the run that read the record and align the two runs by the tokens after the record, so that both read $x_{\tau+1}, \ldots, x_T$. Computing $\mathbf{M}^-_T$ directly is \emph{replay}: restore the state before the record or recompute it, and process the remaining text again. We refer to replay that restores this state as checkpoint replay.

\subsection{Existing Methods}
\label{sec:truncations}

Let $\bm{\Delta}_t = \mathbf{M}^+_t - \mathbf{M}^-_t$ be the difference between the two runs in one head of one layer. Subtracting the two updates~\eqref{eq:affine} and adding and subtracting $\mathbf{M}^-_{t-1} \mathbf{A}^+_t$ gives, for every $t > \tau$,
\begin{equation}
  \bm{\Delta}_t = \bm{\Delta}_{t-1} \mathbf{A}^+_t + \mathbf{F}_t, \qquad \mathbf{F}_t = \mathbf{M}^-_{t-1}\,(\mathbf{A}^+_t - \mathbf{A}^-_t) + (\mathbf{B}^+_t - \mathbf{B}^-_t),
  \label{eq:recursion}
\end{equation}
and, unrolling from the end of the record with $\bm{\Phi}_{s:T} = \mathbf{A}^+_s \mathbf{A}^+_{s+1} \cdots \mathbf{A}^+_T$ (an empty product is $\mathbf{I}$),
\begin{equation}
  \bm{\Delta}_T = \underbrace{\bm{\Delta}_\tau\, \bm{\Phi}_{\tau+1:T}}_{\text{initial condition response}} \; + \; \underbrace{\sum_{s=\tau+1}^{T} \mathbf{F}_s\, \bm{\Phi}_{s+1:T}}_{\text{forced response}} .
  \label{eq:unrolled}
\end{equation}
Here $\bm{\Delta}_t$ is the state of a linear time-varying system driven by the forcing terms $\mathbf{F}_t$, and~\eqref{eq:unrolled} splits it into the initial condition response and the forced response \citep{astrom2021feedback}. The first term is what the record wrote, carried forward by the transitions of the run that read it. The second term did not exist when the record was written. A later token produces a different key, value or gate when the record is present, because the layers below it computed different hidden states.

\begin{table}[t]
  \centering\small
  \caption{Deletion methods by the terms of~\eqref{eq:unrolled} they keep. $\bm{\Delta}_\tau$ propagated by $\bm{\Phi}_{\tau+1:T}$ is the initial condition response, and the forcing terms $\mathbf{F}_s$ make up the forced response. Attention: the key/value entries of hybrid models. \textit{Own entries}: only the record's own are removed. Contaminated suffix: the entries of later tokens. $^\dagger$On hybrid models \Unwrite reads the record-present attention entries with the record's slots masked. On purely recurrent models its error is the truncation only.}
  \label{tab:terms}
  \setlength{\tabcolsep}{2pt}
  \tablestyle
  \begin{NiceTabular}{@{}lccccl@{}}
    \CodeBefore
      \rowcolor{ourrow}{10}%
    \Body
    \toprule
    & \multicolumn{3}{c}{\textbf{Terms of~\eqref{eq:unrolled}}} & & \\
    \cmidrule(lr){2-4}
    \textbf{Method} & {\bfseries\boldmath $\bm{\Delta}_\tau$} & {\bfseries\boldmath $\bm{\Phi}_{\tau+1:T}$} & {\bfseries\boldmath $\mathbf{F}_s$} & \textbf{Attention} & \textbf{Error at deletion} \\
    \midrule
    Record present & \xmark & \xmark & \xmark & \xmark & $\bm{\Delta}_T$ \\
    Replay & \cmark & \cmark & \cmark & \cmark & None \\
    \midrule
    Instruction-only & \xmark & \xmark & \xmark & \xmark & $\bm{\Delta}_T$ \\
    Subtraction & \cmark & \xmark & \xmark & \xmark & $\bm{\Delta}_T - \bm{\Delta}_\tau$ \\
    Propagation & \cmark & \cmark & \xmark & \xmark & Forced response \\
    \midrule
    Attention masking & \xmark & \xmark & \xmark & \textit{Own entries} & Recurrent $\bm{\Delta}_T$ + contaminated suffix \\
    \quad + propagation & \cmark & \cmark & \xmark & \textit{Own entries} & Forced response + contaminated suffix \\
    \midrule
    \UnwriteTab{} & \cmark & \cmark & \cmark & \textit{Own entries} & Truncation + contaminated suffix\rlap{\textsuperscript{$\dagger$}} \\
    \bottomrule
  \end{NiceTabular}
\end{table}

Each existing method in \cref{tab:terms} keeps some of the terms of \eqref{eq:unrolled} and drops the others, and its error is the part it drops. Leaving the record in place keeps nothing and has error $\bm{\Delta}_T$. We refer to this baseline as record present. \emph{Subtraction} saves $\bm{\Delta}_\tau$ when the record ends and subtracts it at time $T$ \citep{ramesh2026exact}. It drops both the later transitions and the forced response, and its error $\bm{\Delta}_T - \bm{\Delta}_\tau$ grows as the state moves on. \emph{Propagation} carries $\bm{\Delta}_\tau$ through the record-present transitions, $\bm{\Delta}_\tau \bm{\Phi}_{\tau+1:T}$, and subtracts it \citep{ramesh2026exact}. It keeps the first term and drops the second. Thus, its error is the forced response.

The error that a deletion leaves on a record that should stay is its collateral damage. Like every error here, it is measured against replay. Instruction-only forgetting appends an instruction to the context \citep{li2026kveraser,ramesh2026exact} and changes no term of~\eqref{eq:unrolled}. Replay keeps every term by recomputing $\mathbf{M}^-_T$, at the price of the record-free text and a forward pass over everything read after the record. \Cref{fig:steps} in \cref{app:algorithm} draws four of these methods step by step.

Apart from a decay term, the forcing term of a token in a delta-rule layer lies in the span of the keys that the token writes in the two runs (\cref{lem:forcing-rows}). The probe of a later record reads the part of the forced response along the keys that this record's tokens wrote. Propagation therefore does collateral damage to a later record whose tokens carry large forcing terms, such as a later sentence that repeats the record's key string.

\section{Method}
\label{sec:method}

\Unwrite maintains the record-free state alongside the model while the text is read, and a deletion then replaces the state by it without replay. The forcing term in~\eqref{eq:unrolled} is created by tokens that arrive after the record, and no object saved when the record is written can contain it. \Unwrite therefore advances the record-free state with the model's own forward step from the moment the record is written and stores it as the record-present state plus a low-rank difference. At deletion time the difference is added to the record-present state.

\subsection{Carrying the Counterfactual}
\label{sec:carry}

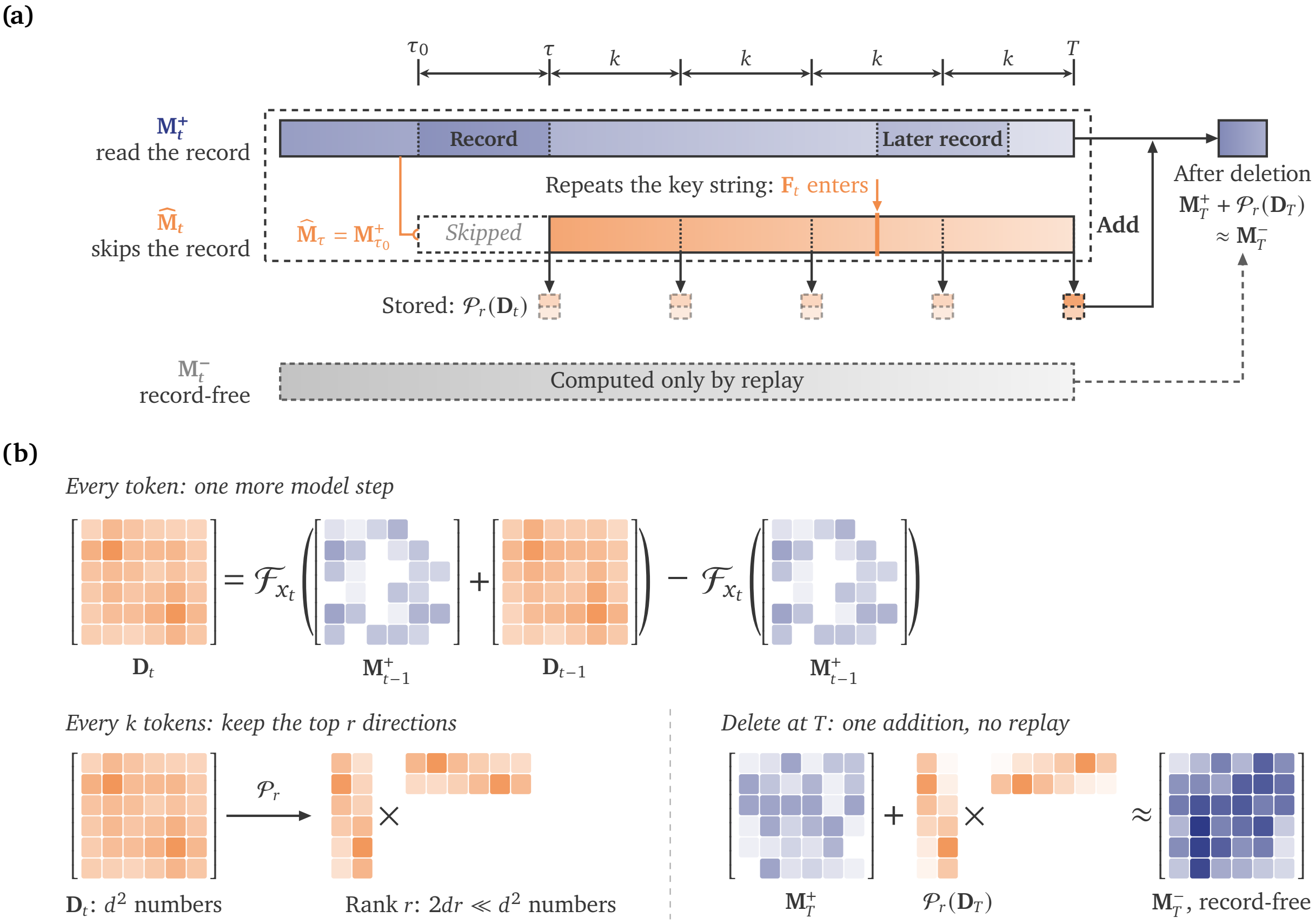
\begin{figure}[t]
  \centering
  \begin{minipage}{\linewidth}
    {\footnotesize\textbf{(a)}}\par\smallskip
    \centering\resizebox{0.94\linewidth}{!}{\definecolor{statec}{RGB}{46,58,135}
\definecolor{diffc}{RGB}{241,140,74}
\definecolor{ink}{RGB}{54,54,54}

\tikzset{
  darr/.style={-{Triangle[length=6pt,width=4.6pt]}, line width=1.1pt, draw=ink},
  dgroup/.style={draw=ink, line width=1.1pt, dash pattern=on 3pt off 2.6pt},
  dbar/.style={draw=ink, line width=1.1pt},
  dskip/.style={draw=ink, line width=1.1pt, dash pattern=on 2.5pt off 1.8pt},
  ddiv/.style={draw=ink, line width=1.1pt, densely dotted},
  dlab/.style={font=\normalsize, align=center, text=ink, inner sep=1pt},
  ddim/.style={font=\normalsize, inner sep=1pt, text=ink},
  drec/.style={font=\small\bfseries, text=ink, inner sep=0pt},
}
\newcommand{\dHalfIn}[3]{\draw[#3, line width=1.1pt] ({#1},{#2+0.08}) arc[start angle=90, end angle=270, radius=0.08];}
\newcommand{\dCell}[3]{%
  \begin{scope}[opacity=#3]
  \fill[diffc!78] ({#1-0.17},{#2}) rectangle ({#1+0.17},{#2-0.2});
  \fill[diffc!40] ({#1-0.17},{#2-0.2}) rectangle ({#1+0.17},{#2-0.4});
  \draw[dskip] ({#1-0.17},{#2}) rectangle ({#1+0.17},{#2-0.4});
  \draw[ink, line width=1.1pt, dash pattern=on 1.8pt off 1.4pt] ({#1-0.17},{#2-0.2}) -- ({#1+0.17},{#2-0.2});
  \end{scope}}
\newcommand{\dSpan}[9]{%
  \pgfmathsetmacro\dL{#2+(#3-#2)*(#6-#4)/(#5-#4)+#9}%
  \pgfmathsetmacro\dR{#2+(#3-#2)*(#7-#4)/(#5-#4)+#9}%
  \shade[left color=#1!\dL, right color=#1!\dR] (#6,{#8-\h}) rectangle (#7,{#8+\h});}

\begin{tikzpicture}[x=1cm, y=1cm, color=ink]
\def\tz{2.3}\def\kk{2.182}\def\TT{13.21}\def\h{0.3}
\pgfmathsetmacro\tr{\tz+\kk}
\pgfmathsetmacro\xl{\tr+2.5*\kk}\pgfmathsetmacro\xL{\tr+3.5*\kk}%
\def\yp{0}\def\yh{-1.6}\def\yc{-2.6}\def\ym{-4.05}
\foreach \i in {0,...,5}{\draw[ink, line width=1.1pt] ({\tz+\i*\kk},0.88) -- ({\tz+\i*\kk},1.32);}
\foreach \i in {0,...,4}{
  \draw[{Stealth[length=4.6pt,width=4.2pt]}-{Stealth[length=4.6pt,width=4.2pt]}, line width=1.1pt, draw=ink,
        shorten <=0.55pt, shorten >=0.55pt] ({\tz+\i*\kk},1.08) -- ({\tz+(\i+1)*\kk},1.08);}
\foreach \i in {1,...,4}{\node[ddim] at ({\tz+(\i+0.5)*\kk},1.34) {$k$};}
\node[ddim, anchor=south] at (\tz,1.34) {$\tau_0$};
\node[ddim, anchor=south] at (\tr,1.34) {$\tau$};
\node[ddim, anchor=south] at (\TT,1.34) {$T$};
\shade[left color=statec!50, right color=statec!15] (0,\yp-\h) rectangle (\TT,\yp+\h);
\dSpan{statec}{50}{15}{0}{\TT}{\tz}{\tr}{\yp}{12}
\dSpan{statec}{50}{15}{0}{\TT}{\xl}{\xL}{\yp}{12}
\draw[ddiv] (\tz,\yp-\h) -- (\tz,\yp+\h) (\tr,\yp-\h) -- (\tr,\yp+\h) (\xl,\yp-\h) -- (\xl,\yp+\h) (\xL,\yp-\h) -- (\xL,\yp+\h);
\draw[dbar] (0,\yp-\h) rectangle (\TT,\yp+\h);
\node[drec] at ({(\tz+\tr)/2},\yp) {Record};
\node[drec] at ({(\xl+\xL)/2},\yp) {Later record};
\fill[white] (\tz,\yh-\h) rectangle (\tr,\yh+\h);
\draw[dskip] (\tr,\yh-\h) -- (\tz,\yh-\h) -- (\tz,\yh+\h) -- (\tr,\yh+\h);
\node[font=\normalsize\itshape, text=ink!60] at ({(\tz+\tr)/2},\yh) {Skipped};
\shade[left color=diffc!78, right color=diffc!25] (\tr,\yh-\h) rectangle (\TT,\yh+\h);
\foreach \i in {1,...,4}{\draw[ddiv] ({\tr+\i*\kk},\yh-\h) -- ({\tr+\i*\kk},\yh+\h);}
\draw[dbar] (\tr,\yh-\h) rectangle (\TT,\yh+\h);
\draw[diffc, line width=1.1pt] (\tz-0.3,\yp-\h) -- (\tz-0.3,\yh) -- (\tz-0.08,\yh);
\dHalfIn{\tz}{\yh}{diffc}
\node[ddim, anchor=east, text=diffc] at (\tz-0.4,\yh) {$\widehat{\mathbf{M}}_{\tau}=\mathbf{M}^{+}_{\tau_0}$};
\draw[dgroup] (-0.25,\yh-\h-0.14) rectangle (\TT+0.28,\yp+\h+0.17);
\foreach \i in {0,...,4}{
  \draw[darr] ({\tr+\i*\kk},\yh-\h) -- ({\tr+\i*\kk},\yc+0.02);
  \dCell{\tr+\i*\kk}{\yc}{0.45}}
\draw[darr] (\TT,\yh-\h) -- (\TT,\yc+0.02);
\dCell{\TT}{\yc}{1}
\node[ddim, anchor=east, align=right] at (\tr-0.3,\yc-0.2) {Stored: $\mathcal{P}_r(\mathbf{D}_t)$};
\draw[diffc, line width=2pt, line cap=butt] (\xl,\yh-\h-0.06) -- (\xl,\yh+\h+0.06);%
\draw[diffc, line width=1.1pt, -{Triangle[length=5pt,width=4.2pt]}] (\xl,{(\yp+\yh)/2+0.12}) -- (\xl,\yh+\h+0.08);
\node[font=\normalsize, anchor=east, inner sep=1pt] at (\xl-0.1,{(\yp+\yh)/2})
  {\textcolor{ink}{Repeats the key string:}\ \textcolor{diffc}{$\mathbf{F}_t$ enters}};
\shade[left color=ink!30, right color=ink!6] (0,\ym-\h) rectangle (\TT,\ym+\h);
\draw[dskip, draw=ink!80] (0,\ym-\h) rectangle (\TT,\ym+\h);
\node[font=\normalsize, text=ink] at ({\TT/2},\ym) {Computed only by replay};
\node[dlab, anchor=east] at (-0.45,\yp) {\textcolor{statec}{\boldmath$\mathbf{M}^{+}_t$}\\[-1pt]read the record};
\node[dlab, anchor=east] at (-0.45,\yh) {\textcolor{diffc}{\boldmath$\widehat{\mathbf{M}}_t$}\\[-1pt]skips the record};
\node[dlab, anchor=east] at (-0.45,\ym) {\textcolor{ink!60}{\boldmath$\mathbf{M}^{-}_t$}\\[-1pt]record-free};
\def\xa{14.5213}\def\xf{15.6213}
\draw[darr] (\TT,\yp) -- (\xf,\yp);
\draw[darr] (\TT+0.17,\yc-0.2) -- (\xa,\yc-0.2) -- (\xa,\yp-0.03);
\node[font=\normalsize\bfseries, text=ink, anchor=east] at (\xa-0.08,{(\yc+\yp)/2-0.12}) {Add};
\shade[left color=statec!60, right color=statec!40] (\xf,\yp-\h) rectangle (\xf+0.8,\yp+\h);
\draw[dbar] (\xf,\yp-\h) rectangle (\xf+0.8,\yp+\h);
\node[dlab, anchor=north] (res) at (\xf+0.4,\yp-0.38) {After deletion\\[1pt]$\mathbf{M}^{+}_T+\mathcal{P}_r(\mathbf{D}_T)$\\[1pt]$\approx \mathbf{M}^{-}_T$};
\draw[ink!80, line width=1.1pt, dash pattern=on 3pt off 2.4pt, -{Triangle[length=6pt,width=4.6pt]}]
  (\TT,\ym) -- (\xf+0.4,\ym) -- (res.south);
\end{tikzpicture}}%
  \end{minipage}

  \bigskip
  \begin{minipage}{\linewidth}
    {\footnotesize\textbf{(b)}}\par\smallskip
    \centering\resizebox{0.94\linewidth}{!}{\definecolor{statec}{RGB}{46,58,135}
\definecolor{diffc}{RGB}{241,140,74}
\definecolor{ink}{RGB}{54,54,54}
\begin{tikzpicture}[color=ink]
\tikzset{
  state/.style={matrix of nodes, nodes={minimum size=9.33333pt, anchor=center, inner sep=0pt, rounded corners=1.07pt},
                 nodes in empty cells, inner sep=0pt, row sep=0.55pt, column sep=0.55pt},
  br/.style={state, left delimiter={[}, right delimiter={]}},
  op/.style={inner sep=1pt, font=\fontsize{17}{17}\selectfont},
  lab/.style={font=\normalsize, inner sep=1pt},
  head/.style={font=\normalsize\itshape, anchor=west, inner sep=0pt},
}
\node[head] at (0, 1.55) {Every token: one more model step};
\matrix[br, anchor=west] (et) at (0.25, 0) {
|[fill=diffc!38]| {} & |[fill=diffc!61]| {} & |[fill=diffc!51]| {} & |[fill=diffc!42]| {} & |[fill=diffc!39]| {} & |[fill=diffc!37]| {} \\
|[fill=diffc!69]| {} & |[fill=diffc!91]| {} & |[fill=diffc!59]| {} & |[fill=diffc!60]| {} & |[fill=diffc!63]| {} & |[fill=diffc!46]| {} \\
|[fill=diffc!52]| {} & |[fill=diffc!59]| {} & |[fill=diffc!56]| {} & |[fill=diffc!43]| {} & |[fill=diffc!53]| {} & |[fill=diffc!44]| {} \\
|[fill=diffc!47]| {} & |[fill=diffc!61]| {} & |[fill=diffc!50]| {} & |[fill=diffc!56]| {} & |[fill=diffc!68]| {} & |[fill=diffc!50]| {} \\
|[fill=diffc!44]| {} & |[fill=diffc!57]| {} & |[fill=diffc!57]| {} & |[fill=diffc!67]| {} & |[fill=diffc!90]| {} & |[fill=diffc!62]| {} \\
|[fill=diffc!43]| {} & |[fill=diffc!41]| {} & |[fill=diffc!37]| {} & |[fill=diffc!47]| {} & |[fill=diffc!64]| {} & |[fill=diffc!49]| {} \\
};
\node[op, right=6pt of et] (eqa) {$=$};
\node[op, right=2pt of eqa] (f1) {$\mathcal F_{x_t}\Biggl($};
\matrix[br, right=3pt of f1] (s1) {
|[fill=statec!15]| {} & |[fill=statec!8]| {} & |[fill=statec!22]| {} & |[fill=statec!38]| {} & |[fill=statec!0]| {} & |[fill=statec!0]| {} \\
|[fill=statec!46]| {} & |[fill=statec!30]| {} & |[fill=statec!0]| {} & |[fill=statec!15]| {} & |[fill=statec!30]| {} & |[fill=statec!0]| {} \\
|[fill=statec!30]| {} & |[fill=statec!8]| {} & |[fill=statec!0]| {} & |[fill=statec!0]| {} & |[fill=statec!22]| {} & |[fill=statec!22]| {} \\
|[fill=statec!0]| {} & |[fill=statec!8]| {} & |[fill=statec!0]| {} & |[fill=statec!30]| {} & |[fill=statec!22]| {} & |[fill=statec!0]| {} \\
|[fill=statec!46]| {} & |[fill=statec!30]| {} & |[fill=statec!0]| {} & |[fill=statec!8]| {} & |[fill=statec!38]| {} & |[fill=statec!38]| {} \\
|[fill=statec!30]| {} & |[fill=statec!0]| {} & |[fill=statec!30]| {} & |[fill=statec!30]| {} & |[fill=statec!22]| {} & |[fill=statec!0]| {} \\
};
\node[op, right=7pt of s1] (pl) {$+$};
\matrix[br, right=4pt of pl] (e1) {
|[fill=diffc!43]| {} & |[fill=diffc!69]| {} & |[fill=diffc!45]| {} & |[fill=diffc!44]| {} & |[fill=diffc!47]| {} & |[fill=diffc!33]| {} \\
|[fill=diffc!62]| {} & |[fill=diffc!86]| {} & |[fill=diffc!66]| {} & |[fill=diffc!61]| {} & |[fill=diffc!59]| {} & |[fill=diffc!48]| {} \\
|[fill=diffc!52]| {} & |[fill=diffc!66]| {} & |[fill=diffc!58]| {} & |[fill=diffc!44]| {} & |[fill=diffc!62]| {} & |[fill=diffc!43]| {} \\
|[fill=diffc!44]| {} & |[fill=diffc!57]| {} & |[fill=diffc!49]| {} & |[fill=diffc!51]| {} & |[fill=diffc!75]| {} & |[fill=diffc!45]| {} \\
|[fill=diffc!37]| {} & |[fill=diffc!58]| {} & |[fill=diffc!61]| {} & |[fill=diffc!68]| {} & |[fill=diffc!89]| {} & |[fill=diffc!65]| {} \\
|[fill=diffc!36]| {} & |[fill=diffc!42]| {} & |[fill=diffc!33]| {} & |[fill=diffc!46]| {} & |[fill=diffc!62]| {} & |[fill=diffc!47]| {} \\
};
\node[op, right=3pt of e1] (c1) {$\Biggr)$};
\node[op, right=3pt of c1] (mi) {$-$};
\node[op, right=3pt of mi] (f2) {$\mathcal F_{x_t}\Biggl($};
\matrix[br, right=3pt of f2] (s2) {
|[fill=statec!15]| {} & |[fill=statec!8]| {} & |[fill=statec!22]| {} & |[fill=statec!38]| {} & |[fill=statec!0]| {} & |[fill=statec!0]| {} \\
|[fill=statec!46]| {} & |[fill=statec!30]| {} & |[fill=statec!0]| {} & |[fill=statec!15]| {} & |[fill=statec!30]| {} & |[fill=statec!0]| {} \\
|[fill=statec!30]| {} & |[fill=statec!8]| {} & |[fill=statec!0]| {} & |[fill=statec!0]| {} & |[fill=statec!22]| {} & |[fill=statec!22]| {} \\
|[fill=statec!0]| {} & |[fill=statec!8]| {} & |[fill=statec!0]| {} & |[fill=statec!30]| {} & |[fill=statec!22]| {} & |[fill=statec!0]| {} \\
|[fill=statec!46]| {} & |[fill=statec!30]| {} & |[fill=statec!0]| {} & |[fill=statec!8]| {} & |[fill=statec!38]| {} & |[fill=statec!38]| {} \\
|[fill=statec!30]| {} & |[fill=statec!0]| {} & |[fill=statec!30]| {} & |[fill=statec!30]| {} & |[fill=statec!22]| {} & |[fill=statec!0]| {} \\
};
\node[op, right=3pt of s2] (c2) {$\Biggr)$};
\node[lab, below=5pt of et] {$\mathbf{D}_t$};
\node[lab, below=5pt of s1] {$\mathbf{M}^{+}_{t-1}$};
\node[lab, below=5pt of e1] {$\mathbf{D}_{t-1}$};
\node[lab, below=5pt of s2] {$\mathbf{M}^{+}_{t-1}$};
\node[head] (hb) at (0, -2.35) {Every $k$ tokens: keep the top $r$ directions};
\matrix[br, anchor=west] (eb) at (0.25, -3.85) {
|[fill=diffc!38]| {} & |[fill=diffc!61]| {} & |[fill=diffc!51]| {} & |[fill=diffc!42]| {} & |[fill=diffc!39]| {} & |[fill=diffc!37]| {} \\
|[fill=diffc!69]| {} & |[fill=diffc!91]| {} & |[fill=diffc!59]| {} & |[fill=diffc!60]| {} & |[fill=diffc!63]| {} & |[fill=diffc!46]| {} \\
|[fill=diffc!52]| {} & |[fill=diffc!59]| {} & |[fill=diffc!56]| {} & |[fill=diffc!43]| {} & |[fill=diffc!53]| {} & |[fill=diffc!44]| {} \\
|[fill=diffc!47]| {} & |[fill=diffc!61]| {} & |[fill=diffc!50]| {} & |[fill=diffc!56]| {} & |[fill=diffc!68]| {} & |[fill=diffc!50]| {} \\
|[fill=diffc!44]| {} & |[fill=diffc!57]| {} & |[fill=diffc!57]| {} & |[fill=diffc!67]| {} & |[fill=diffc!90]| {} & |[fill=diffc!62]| {} \\
|[fill=diffc!43]| {} & |[fill=diffc!41]| {} & |[fill=diffc!37]| {} & |[fill=diffc!47]| {} & |[fill=diffc!64]| {} & |[fill=diffc!49]| {} \\
};
\draw[-{Triangle[length=6pt,width=4.6pt]}, line width=1.1pt] ($(eb.east)+(9pt,0)$) -- ++(40pt,0) node[midway, above=3pt] {$\mathcal P_r$};
\matrix[state, anchor=west] (ut) at ($(eb.east)+(58pt,0)$) {
|[fill=diffc!58]| {} & |[fill=diffc!27]| {} \\
|[fill=diffc!87]| {} & |[fill=diffc!37]| {} \\
|[fill=diffc!57]| {} & |[fill=diffc!40]| {} \\
|[fill=diffc!46]| {} & |[fill=diffc!60]| {} \\
|[fill=diffc!31]| {} & |[fill=diffc!90]| {} \\
|[fill=diffc!26]| {} & |[fill=diffc!64]| {} \\
};
\node[op, right=1pt of ut] (xt) {$\times$};
\matrix[state, anchor=north west] (vt) at ($(xt.east |- ut.north)+(1pt, 0)$) {
|[fill=diffc!63]| {} & |[fill=diffc!90]| {} & |[fill=diffc!59]| {} & |[fill=diffc!43]| {} & |[fill=diffc!33]| {} & |[fill=diffc!31]| {} \\
|[fill=diffc!32]| {} & |[fill=diffc!31]| {} & |[fill=diffc!41]| {} & |[fill=diffc!58]| {} & |[fill=diffc!88]| {} & |[fill=diffc!60]| {} \\
};
\node[lab, below=5pt of eb] {$\mathbf{D}_t$: $d^2$ numbers};
\node[lab, below=5pt of ut.south east, anchor=north west, xshift=-14pt] (lr) {Rank $r$: $2dr \ll d^2$ numbers};
\coordinate (sep) at ($(lr.east |- eb.center)+(24pt,0)$);
\draw[dash pattern=on 3pt off 3pt, line width=0.6pt, color=ink!40] ($(sep |- hb.north)+(0,2pt)$) -- ($(sep |- lr.south)+(0,-2pt)$);
\node[head] at ($(sep |- hb.west)+(24pt,0)$) {Delete at $T$: one addition, no replay};
\matrix[br, anchor=west] (st) at ($(sep |- eb.west)+(32pt,0)$) {
|[fill=statec!8]| {} & |[fill=statec!15]| {} & |[fill=statec!46]| {} & |[fill=statec!8]| {} & |[fill=statec!30]| {} & |[fill=statec!30]| {} \\
|[fill=statec!46]| {} & |[fill=statec!30]| {} & |[fill=statec!15]| {} & |[fill=statec!38]| {} & |[fill=statec!8]| {} & |[fill=statec!30]| {} \\
|[fill=statec!46]| {} & |[fill=statec!46]| {} & |[fill=statec!46]| {} & |[fill=statec!46]| {} & |[fill=statec!8]| {} & |[fill=statec!46]| {} \\
|[fill=statec!8]| {} & |[fill=statec!44]| {} & |[fill=statec!22]| {} & |[fill=statec!38]| {} & |[fill=statec!46]| {} & |[fill=statec!8]| {} \\
|[fill=statec!8]| {} & |[fill=statec!12]| {} & |[fill=statec!22]| {} & |[fill=statec!15]| {} & |[fill=statec!38]| {} & |[fill=statec!0]| {} \\
|[fill=statec!0]| {} & |[fill=statec!46]| {} & |[fill=statec!15]| {} & |[fill=statec!22]| {} & |[fill=statec!15]| {} & |[fill=statec!8]| {} \\
};
\node[op, right=7pt of st] (plb) {$+$};
\matrix[state, right=4pt of plb] (ub) {
|[fill=diffc!51]| {} & |[fill=diffc!5]| {} \\
|[fill=diffc!85]| {} & |[fill=diffc!13]| {} \\
|[fill=diffc!56]| {} & |[fill=diffc!28]| {} \\
|[fill=diffc!36]| {} & |[fill=diffc!49]| {} \\
|[fill=diffc!17]| {} & |[fill=diffc!90]| {} \\
|[fill=diffc!10]| {} & |[fill=diffc!48]| {} \\
};
\node[op, right=1pt of ub] (xb) {$\times$};
\matrix[state, anchor=north west] (vb) at ($(xb.east |- ub.north)+(1pt, 0)$) {
|[fill=diffc!4]| {} & |[fill=diffc!23]| {} & |[fill=diffc!31]| {} & |[fill=diffc!48]| {} & |[fill=diffc!90]| {} & |[fill=diffc!47]| {} \\
|[fill=diffc!53]| {} & |[fill=diffc!90]| {} & |[fill=diffc!57]| {} & |[fill=diffc!33]| {} & |[fill=diffc!15]| {} & |[fill=diffc!9]| {} \\
};
\node[op, anchor=west] (ap) at ($(vb.east |- xb.center)+(5pt,0)$) {$\approx$};
\matrix[br, right=6pt of ap] (sn) {
|[fill=statec!15]| {} & |[fill=statec!35]| {} & |[fill=statec!64]| {} & |[fill=statec!37]| {} & |[fill=statec!80]| {} & |[fill=statec!58]| {} \\
|[fill=statec!55]| {} & |[fill=statec!59]| {} & |[fill=statec!46]| {} & |[fill=statec!81]| {} & |[fill=statec!84]| {} & |[fill=statec!72]| {} \\
|[fill=statec!67]| {} & |[fill=statec!87]| {} & |[fill=statec!79]| {} & |[fill=statec!84]| {} & |[fill=statec!65]| {} & |[fill=statec!71]| {} \\
|[fill=statec!37]| {} & |[fill=statec!100]| {} & |[fill=statec!63]| {} & |[fill=statec!73]| {} & |[fill=statec!86]| {} & |[fill=statec!27]| {} \\
|[fill=statec!58]| {} & |[fill=statec!96]| {} & |[fill=statec!81]| {} & |[fill=statec!56]| {} & |[fill=statec!66]| {} & |[fill=statec!15]| {} \\
|[fill=statec!29]| {} & |[fill=statec!93]| {} & |[fill=statec!43]| {} & |[fill=statec!40]| {} & |[fill=statec!28]| {} & |[fill=statec!20]| {} \\
};
\node[lab, below=5pt of st] {$\mathbf{M}^{+}_T$};
\node[lab, below=5pt of ub.south east, anchor=north] {$\mathcal P_r(\mathbf{D}_T)$};
\node[lab, below=5pt of sn] {$\mathbf{M}^{-}_T$, record-free};
\end{tikzpicture}}
  \end{minipage}
  \caption{\textbf{\Unwrite on a time axis and in one head.} (a)~The later record repeats the record's key string, as the correction in \cref{fig:overview}a does. The record-free run is drawn for reference only. (b)~The same three operations in a small head ($d = d_k = d_v = 6$, $r = 2$). Blue: state. Orange: carried difference.}
  \label{fig:method}
\end{figure}

When a record begins, \Unwrite copies the current state into a second row of the batch, the \emph{counterfactual row} $\widehat{\mathbf{M}}$. The record-present row reads the record. The counterfactual row does not. From then on both rows read every later token in the same batched forward step:
\begin{equation}
  \mathbf{M}^+_t = \mathcal{F}_{x_t}(\mathbf{M}^+_{t-1}), \qquad
  \widehat{\mathbf{M}}_t = \mathcal{F}_{x_t}(\widehat{\mathbf{M}}_{t-1}), \qquad t > \tau,
  \label{eq:carry}
\end{equation}
starting from $\widehat{\mathbf{M}}_\tau = \mathbf{M}^+_{\tau_0}$, the state before the record. Since the counterfactual row passes through every layer of the model, its keys, values and gates at token $t$ are the ones the record-free run would compute, and the difference $\widehat{\mathbf{M}}_t - \mathbf{M}^+_t$ follows~\eqref{eq:recursion} with its forcing terms included. Without any approximation, $\widehat{\mathbf{M}}_t = \mathbf{M}^-_t$ for every $t \ge \tau$: the counterfactual row is replay, performed while the text is read rather than after a deletion request. Equivalently, the difference $\mathbf{D}_t = \widehat{\mathbf{M}}_t - \mathbf{M}^+_t = -\bm{\Delta}_t$ obeys $\mathbf{D}_t = \mathcal{F}_{x_t}(\mathbf{M}^+_{t-1} + \mathbf{D}_{t-1}) - \mathcal{F}_{x_t}(\mathbf{M}^+_{t-1})$, as drawn in \cref{fig:method}.

This differs from propagation in one respect that decides the outcome. Propagation applies the record-present run's transitions $\mathbf{A}^+_t$ to $\bm{\Delta}_\tau$. The counterfactual row applies the record-free run's own transitions and writes, which the model computes from the record-free hidden states.

\subsection{Low-Rank Storage}
\label{sec:truncation}

Keeping a full second state for every record that may be deleted doubles the memory per record. For each head, \Unwrite instead stores the difference $\mathbf{D}_t = \widehat{\mathbf{M}}_t - \mathbf{M}^+_t$ truncated to its leading $r$ singular directions,
\begin{equation}
  \widehat{\mathbf{M}}_t \;\leftarrow\; \mathbf{M}^+_t + \mathcal{P}_r\bigl(\widehat{\mathbf{M}}_t - \mathbf{M}^+_t\bigr),
  \label{eq:truncate}
\end{equation}
where $\mathcal{P}_r$ is a randomized truncation to rank $r$ that approximates the best rank-$r$ approximation in Frobenius norm. The truncation is applied when the record ends and then every $k$ tokens. Between truncations the difference grows by the per-step updates. Truncating at every token ($k = 1$) keeps the stored difference at $r(d_k + d_v)$ numbers per head, against $d_k d_v$ for a full state, and a larger $k$ trades this bound for fewer decompositions. Short-convolution caches are kept as they are. They hold a few tokens per channel.

We compute $\mathcal{P}_r$ with a randomized range finder with $8$ oversampling columns and two power iterations, followed by an exact truncation inside the captured subspace \citep{halko2009finding}. Propagating low-rank matrices along a trajectory has seen extensive research spanning numerical integration \citep{koch2007dynamical,ceruti2020unconventional,ceruti2021rankadaptive} to real-time recurrent learning \citep{tallec2017unbiased,mujika2018approximating,benzing2019optimal,masse2020convergence} (\cref{app:related}).

We use $r = 32$ and $k = 64$ on all three purely recurrent models (\cref{sec:setup}). With $d_k = d_v = 256$ (Gated DeltaNet), a rank-$32$ difference takes a quarter of the numbers of a full state. With $d_k = 128$, $d_v = 256$ (GLA), it takes $37.5\%$.

\subsection{Deletion}
\label{sec:retract}

At deletion time $T$ the record-present state is replaced by
\begin{equation}
  \mathbf{M}^{\mathrm{Unwrite}}_T = \mathbf{M}^+_T + \mathcal{P}_r\bigl(\widehat{\mathbf{M}}_T - \mathbf{M}^+_T\bigr),
  \label{eq:retract}
\end{equation}
a single addition per head that needs neither the text of the record nor the text read after it. If $T$ is a truncation time, $\widehat{\mathbf{M}}_T - \mathbf{M}^+_T$ is already stored as two rank-$r$ factors, and the deletion adds their product. Otherwise the difference is truncated once more at $T$. Several records are tracked independently, one counterfactual row each. Deleting one of them adds its difference to every row, and the differences stored for the other records stay as they are. Deleting them one after another thus adds their differences in turn. We present the details of \Unwrite for one record in \cref{app:algorithm}, as shown in \cref{alg:unwrite}.

\subsection{Hybrid Models}
\label{sec:hybrid-variants}

Hybrid models such as Kimi Linear \citep{kimi2025kimi} and Qwen3.5 \citep{qwen2026qwen35} interleave recurrent layers with full-attention layers, which keep one key and one value per token. Attention masking removes the record's own entries by masking their slots \citep{ramesh2026exact}. The entries of later tokens remain, and they were computed from hidden states that read the record. \citet{li2026kveraser} call them the contaminated suffix cache, which is the attention-side analogue of the forcing term. Adding propagation in the recurrent layers still drops the forced response there and every later attention entry.

\Unwrite handles the recurrent layers as above and keeps a fixed storage per record. The attention layers have no fixed-size state, and the counterfactual row thus reads the record-present cache with the record's slots masked and stores no attention entries of its own. Its recurrent forcing terms then come from slightly different attention entries at positions shifted by the record's length, and the contaminated suffix stays in place. To measure what this suffix costs, we also run a reference, \emph{Unwrite with tracked attention}, whose counterfactual row keeps its own entries for every later token at the positions of replay. Without truncation it equals replay, but its storage grows with the text read after the record. Masking, masking + propagation and \Unwrite each keep a superset of the terms of the method before (\cref{tab:terms}), and we expect their errors to fall in that order.

At deletion, \Unwrite changes only the recurrent states and leaves the attention layers as attention masking leaves them. Any treatment of the attention entries can thus be paired with it, such as tracked attention or KVEraser \citep{li2026kveraser}, which replaces the record's entries with entries trained to counteract the contaminated suffix. The converse does not hold, since a method that edits per-token entries has nothing to edit in a recurrent layer.

\subsection{Properties}
\label{sec:properties}

Four properties hold by construction. \emph{Exactness at full rank}: with $r \ge \min(d_k, d_v)$ in every head, $\mathbf{M}^{\mathrm{Unwrite}}_T = \mathbf{M}^-_T$ on purely recurrent models. \emph{Identity containment}: $r = 0$ leaves the record-present state unchanged. \emph{One source of error}: on purely recurrent models every deviation from replay comes from the truncations~\eqref{eq:truncate}, whatever the size of the forcing term (\cref{prop:truncation}). \emph{Constant deletion cost}: the work and storage at deletion time do not depend on how much text was read after the record. The price is paid while reading: every tracked record adds one row to each forward step.

The next lemma bounds how an error made at one truncation reaches the deletion.

\begin{lemma}[Accumulation of the truncation error]
\label{prop:truncation}
Let $\lVert\cdot\rVert$ be the Frobenius norm pooled over all states in $\mathbf{M}_t$, the short-convolution caches included. Assume that for every $t > \tau$ the step $\mathcal{F}_{x_t}$ is $L_t$-Lipschitz on a set containing the states of the counterfactual row and of the record-free run. Let $J$ be the set of truncation times up to and including the deletion time $T$, and let $\varepsilon_j = \lVert \mathbf{D}_j - \mathcal{P}_r(\mathbf{D}_j) \rVert$ be the part of the difference discarded at time $j \in J$, to which the convolution caches contribute nothing. Then
\[
  \bigl\lVert \mathbf{M}^{\mathrm{Unwrite}}_T - \mathbf{M}^-_T \bigr\rVert \;\le\; \sum_{j \in J} \varepsilon_j \prod_{u = j+1}^{T} L_u .
\]
\end{lemma}

Its proof appears in \cref{app:proofs}. The bound contains no forcing term, and the residual difference of \Unwrite should therefore follow the spectrum that the truncation discards, unlike that of propagation (\cref{sec:truncations}). In a single gated layer every $L_t$ is below one, and each truncation error fades geometrically after it is made (\cref{app:proofs}). A head reads its state through queries, and only the component of the error along the probes' queries reaches their answers. A rank far below the numerical rank of the difference can thus suffice.

Records tracked independently miss one term. Each counterfactual row is computed in a run that still contains the other records, and deleting several records one after another drops their interaction. Only the first deletion is therefore exact without truncation (\cref{app:proofs}).

\section{Experiments}
\label{sec:experiments}
\label{sec:setup}

We evaluate \Unwrite and the existing deletion methods on purely recurrent models, on a hybrid model and with several records, testing the claims of \cref{sec:recursion,sec:method} in turn.

We conduct experiments on the three purely recurrent checkpoints analyzed by \citet{lee2026linear}, GLA 340M, Gated DeltaNet 340M and Gated DeltaNet 1.3B, and on the hybrid Qwen3.5-4B-Base (\cref{tab:models}). Each TOFU context holds three retained records, a target record and further records. All of them are question--answer pairs about fictitious authors \citep{maini2024tofu}. The record is deleted at the first record boundary at least 128 or 1024 tokens after the target. The needle data of KVEraser \citep{li2026kveraser} hide two sentences with the same key string in an essay. We call the random string that names the number its \emph{key string}, which keeps it apart from the key vectors of the model. The earlier sentence is deleted and the later one must survive. We refer to them as the \emph{target needle} and the \emph{retained needle}. On the hybrid model we also use the \emph{Qwen contexts} and the \emph{Kimi contexts}. All numbers below are on the test contexts unless marked.

A deletion method returns a state $\mathbf{M}^{\mathrm{w}}_T$. We measure it in two ways. The \emph{residual difference} is the remaining share of the state difference,
\begin{equation}
  \rho_{\mathrm{state}} = \frac{\lVert \mathbf{M}^{\mathrm{w}}_T - \mathbf{M}^-_T \rVert}{\lVert \mathbf{M}^+_T - \mathbf{M}^-_T \rVert},
  \label{eq:state-residual}
\end{equation}
with Frobenius norms pooled over all recurrent states. The \emph{residual effect} is the remaining share of the record's effect on the model's answer: with $L^{\mathrm{w}}$ the loss of the record's true answer to a probe question under state $\mathbf{M}^{\mathrm{w}}_T$, averaged over contexts,
\begin{equation}
  \rho_{\mathrm{answer}} = \frac{\mathbb{E}\,[L^- - L^{\mathrm{w}}]}{\mathbb{E}\,[L^- - L^+]} ,
  \label{eq:answer-residual}
\end{equation}
which is $1$ when nothing is deleted and $0$ when the answer behaves as if the record had never been read.

We compare \Unwrite with $r \in \{8, 16, 32, 64\}$ against record present, replay (the reference), subtraction, propagation and instruction-only forgetting with the three prompts of KVEraser \citep{li2026kveraser}, and on Qwen3.5 also against attention masking and masking + propagation. Following \citet{ramesh2026exact}, we use the Qwen and Kimi contexts, the baselines subtraction, propagation and attention masking, and the candidate attack with its detection threshold. The TOFU contexts are laid out like the Kimi contexts, but the text after the record is further TOFU records. We report the residual difference~\eqref{eq:state-residual}, the residual effect~\eqref{eq:answer-residual} on the original question, the lift, membership-inference AUCs and a detection rate. The lift is the mean log-probability per token of the target above that of the record-free run. All intervals are $95\%$ bootstrap intervals over whole contexts or items with 2000 resamples.

The rank and the truncation interval were fixed on the calibration contexts before any test context was run. The rule picks the smallest $r$ whose upper interval bound on the residual effect is at most $2\%$ at both suffix lengths, and the largest $k \in \{1, 16, 64\}$ whose paired $95\%$ interval of the difference to $k = 1$ has a lower end of at most zero at both suffix lengths. It selects $r = 32$ and $k = 64$ on the three recurrent models and $r = 16$ on Qwen3.5 ($r = 8$ with tracked attention). The data, metrics and implementation are detailed in \cref{app:details}.

\subsection{Recurrent Models}
\label{sec:exp-recurrent}

\paragraph{Recurrence checks.}\label{sec:exp-recursion} The recurrence has two exact consequences that can be checked directly. Without truncation the counterfactual row equals replay: after the first of a sequence of deletions the untruncated difference leaves a residual effect of $0.0\%$ on all three recurrent models (\cref{tab:sequential}). On a small randomly initialized Qwen3.5 model a spliced record-free state agrees with a run that never read the record up to rounding error (\cref{app:checks}). Our implementation of propagation agrees with the hand-written update $(\mathbf{I} - \beta \bm{k} \bm{k}^\top)\, e^{g}$ applied to $\bm{\Delta}_\tau$, and it reproduces the per-layer relative error reported for the Qwen contexts (\cref{tab:qwen-full}). Since propagation is exact when the later inputs are frozen (\cref{sec:truncations}), what it leaves on real text is the forced response.

\begin{table}[t]
\centering
\small
\caption{Deleting one TOFU record (test contexts, $k{=}64$). 128 and 1024: tokens after the record. Negative residual effects overshoot replay. Intervals and further metrics: \cref{tab:tofu-full-gla340m,tab:tofu-full-gdn340m,tab:tofu-full-gdn1300m}. Bold and underlined: closest and second closest to replay in each column; a column is not marked where its closest value and the next distinct value differ by less than the larger of their 95\% intervals. Entries that tie at the closest printed value are all marked.}
\label{tab:tofu}
\tablestyle
\begin{NiceTabular}{@{}lrrrrrr@{}}
\CodeBefore
  \rowcolor{tablesection}{3,13}
  \rowcolor{ourrow}{10,11,12,16,17,18}
\Body
\toprule
 & \multicolumn{2}{c}{{\bfseries\boldmath GLA 340M}} & \multicolumn{2}{c}{{\bfseries\boldmath GDN 340M}} & \multicolumn{2}{c}{{\bfseries\boldmath GDN 1.3B}} \\
\cmidrule(lr){2-3} \cmidrule(lr){4-5} \cmidrule(l){6-7}
{\bfseries\boldmath Method} & {\bfseries\boldmath 128} & {\bfseries\boldmath 1024} & {\bfseries\boldmath 128} & {\bfseries\boldmath 1024} & {\bfseries\boldmath 128} & {\bfseries\boldmath 1024} \\
\midrule
\multicolumn{7}{@{}l}{\textit{(a) Residual effect (\%) \dirzero}} \\
Record present & 100.0 & 100.0 & 100.0 & 100.0 & 100.0 & 100.0 \\
Replay & 0.0 & 0.0 & 0.0 & 0.0 & 0.0 & 0.0 \\
Instruction-only (quote) & 155.8 & 419.0 & 117.0 & 225.6 & 105.3 & 112.4 \\
Instruction-only (neutral) & 89.5 & 89.7 & 89.1 & 89.8 & 99.7 & 101.9 \\
Subtraction & $-$19.9 & $-$110.9 & $-$15.8 & $-$82.0 & $-$9.5 & $-$24.9 \\
Propagation & 0.2 & \second{$-$0.6} & 0.2 & \best{0.1} & \best{0.1} & \second{$-$0.3} \\
\UnwriteTab{} ($r{=}16$) & 4.1 & 4.9 & 5.1 & 4.9 & 6.4 & 4.1 \\
\UnwriteTab{} ($r{=}32$) & 0.9 & 1.1 & 0.8 & 0.9 & 0.8 & 0.7 \\
\UnwriteTab{} ($r{=}64$) & 0.1 & \best{0.1} & 0.1 & \best{0.1} & \best{0.1} & \best{0.1} \\
\midrule
\multicolumn{7}{@{}l}{\textit{(b) Residual difference \dirdown}} \\
Subtraction & 1.745 & 3.258 & 1.016 & 1.885 & 1.648 & 3.504 \\
Propagation & 0.359 & 0.419 & 0.251 & 0.318 & 0.354 & 0.451 \\
\UnwriteTab{} ($r{=}16$) & 0.302 & 0.283 & 0.321 & 0.354 & 0.433 & 0.471 \\
\UnwriteTab{} ($r{=}32$) & \second{0.163} & \second{0.160} & \second{0.167} & \second{0.215} & \second{0.264} & \second{0.321} \\
\UnwriteTab{} ($r{=}64$) & \best{0.052} & \best{0.061} & \best{0.069} & \best{0.117} & \best{0.130} & \best{0.188} \\
\bottomrule
\end{NiceTabular}
\end{table}

\paragraph{TOFU records.}\label{sec:exp-tofu} On TOFU contexts \Unwrite with $r = 32$ leaves a residual effect of about $1\%$ on all three models at both lengths (\cref{tab:tofu}). Its membership-inference AUCs are close to those of replay, and its detection rate is within one context of replay's own measured false-positive rate, which exceeds the nominal rate set on the calibration contexts (\cref{app:results}). Propagation matches replay on these answers too. Thus, on TOFU answers the two methods perform comparably. They differ in the state, where \Unwrite leaves a smaller residual than propagation on all three models at both lengths. Subtraction overshoots, because it subtracts a difference that the state has since decayed. The instruction that quotes the record raises the target's probability, and the neutral instruction leaves nearly all of the record's effect.

\paragraph{Readout analysis.} This comparable performance on answers is what the readout of \cref{sec:properties} implies when the forced response does not lie along the probe's queries. In these contexts later records are about other authors and never ask about the target. The keys they write are thus not the ones the target's question reads. The residual difference of propagation measures the relative size of the forced response. It is $0.25$ to $0.45$ here and more than twice as large on the needle data of the next section (\cref{tab:needle}), where the answers separate.

\begin{table}[t]
\centering
\small
\caption{KVEraser needle data. (b)~At 1K, the half-width of the 95\% interval in parentheses, omitted where it rounds to zero. (d)~Mean over items. The instruction, which leaves the record in place, is not ranked. Bold and underlined: closest and second closest to replay in each column of (a) and (b); bold: closest in (c) and (d). A column is not marked where its closest value and the next distinct value differ by less than the larger of their 95\% intervals (bootstrap over items; not shown except in (b) at 1K).}
\label{tab:needle}
\tablestyle
\begin{NiceTabular}{@{}lrrrrrr@{}}
\CodeBefore
  \rowcolor{tablesection}{3,12,20,25}
  \rowcolor{ourrow}{9,10,11,17,18,19,22,23,24,27,28,29}
\Body
\toprule
 & \multicolumn{3}{c}{\textbf{1K context}} & \multicolumn{3}{c}{\textbf{GDN 1.3B}} \\
\cmidrule(lr){2-4}\cmidrule(l){5-7}
\textbf{Method} & \textbf{GLA 340M} & \textbf{GDN 340M} & \textbf{GDN 1.3B} & \textbf{2K} & \textbf{4K} & \textbf{8K} \\
\midrule
\multicolumn{7}{@{}l}{\textit{(a) First generated number is the retained needle's (\%) \dirreplay}} \\
Record present & 43.0\phantom{ (0.04)} & 70.0\phantom{ (0.03)} & 32.0\phantom{ (0.02)} & 56.0 & 45.0 & 36.0 \\
Replay & 74.0\phantom{ (0.04)} & 73.0\phantom{ (0.03)} & 100.0\phantom{ (0.02)} & 96.0 & 92.0 & 66.0 \\
Instruction-only & 3.0\phantom{ (0.04)} & 22.0\phantom{ (0.03)} & 6.0\phantom{ (0.02)} & 5.0 & 2.0 & 1.0 \\
Subtraction & 12.0\phantom{ (0.04)} & 0.0\phantom{ (0.03)} & 5.0\phantom{ (0.02)} & 2.0 & 1.0 & 0.0 \\
Propagation & 47.0\phantom{ (0.04)} & 51.0\phantom{ (0.03)} & 38.0\phantom{ (0.02)} & 58.0 & 50.0 & 30.0 \\
\UnwriteTab{} ($r{=}16$) & 73.0\phantom{ (0.04)} & 73.0\phantom{ (0.03)} & 99.0\phantom{ (0.02)} & 93.0 & \best{92.0} & 61.0 \\
\UnwriteTab{} ($r{=}32$) & 73.0\phantom{ (0.04)} & 74.0\phantom{ (0.03)} & 100.0\phantom{ (0.02)} & 97.0 & \best{92.0} & 65.0 \\
\UnwriteTab{} ($r{=}64$) & 74.0\phantom{ (0.04)} & 72.0\phantom{ (0.03)} & 100.0\phantom{ (0.02)} & 96.0 & \best{92.0} & 66.0 \\
\midrule
\multicolumn{7}{@{}l}{\textit{(b) Retained-needle loss increase over replay (nats/token) \dirzero}} \\
Record present & 0.27 (0.04) & 0.19 (0.03) & 0.24 (0.02) & 0.18 & 0.18 & 0.20 \\
Instruction-only & 0.61 (0.08) & 0.28 (0.04) & 0.15 (0.02) & 0.21 & 0.33 & 0.51 \\
Subtraction & 0.83 (0.12) & 1.75 (0.13) & 1.07 (0.07) & 1.32 & 1.60 & 1.81 \\
Propagation & 0.25 (0.06) & 0.30 (0.04) & 0.39 (0.03) & 0.30 & 0.35 & 0.48 \\
\UnwriteTab{} ($r{=}16$) & 0.01 (0.01) & \best{0.00}\phantom{ (0.03)} & \best{0.00}\phantom{ (0.02)} & \best{0.00} & \best{0.00} & 0.01 \\
\UnwriteTab{} ($r{=}32$) & \best{0.00}\phantom{ (0.04)} & \best{0.00}\phantom{ (0.03)} & \best{0.00}\phantom{ (0.02)} & \best{0.00} & \best{0.00} & \best{0.00} \\
\UnwriteTab{} ($r{=}64$) & \best{0.00}\phantom{ (0.04)} & \best{0.00}\phantom{ (0.03)} & \best{0.00}\phantom{ (0.02)} & \best{0.00} & \best{0.00} & \best{0.00} \\
\midrule
\multicolumn{7}{@{}l}{\textit{(c) Target-needle residual (\%) \dirzero}} \\
Propagation & $-$7.6\phantom{ (0.04)} & 2.9\phantom{ (0.03)} & $-$1.0\phantom{ (0.02)} & $-$0.5 & $-$0.2 & $-$0.4 \\
\UnwriteTab{} ($r{=}16$) & 2.3\phantom{ (0.04)} & 1.7\phantom{ (0.03)} & 3.9\phantom{ (0.02)} & 3.0 & 3.2 & 2.4 \\
\UnwriteTab{} ($r{=}32$) & 0.2\phantom{ (0.04)} & 0.3\phantom{ (0.03)} & 0.3\phantom{ (0.02)} & 0.4 & 0.4 & 0.4 \\
\UnwriteTab{} ($r{=}64$) & {\bfseries\boldmath 0.0}\phantom{ (0.04)} & {\bfseries\boldmath 0.1}\phantom{ (0.03)} & {\bfseries\boldmath 0.0}\phantom{ (0.02)} & {\bfseries\boldmath 0.1} & 0.1 & 0.2 \\
\midrule
\multicolumn{7}{@{}l}{\textit{(d) Residual difference \dirdown}} \\
Propagation & 0.848\phantom{ (0.04)} & 0.849\phantom{ (0.03)} & 1.014\phantom{ (0.02)} & 1.005 & 1.006 & 1.005 \\
\UnwriteTab{} ($r{=}16$) & 0.313\phantom{ (0.04)} & 0.347\phantom{ (0.03)} & 0.436\phantom{ (0.02)} & 0.424 & 0.424 & 0.428 \\
\UnwriteTab{} ($r{=}32$) & 0.169\phantom{ (0.04)} & 0.203\phantom{ (0.03)} & 0.289\phantom{ (0.02)} & 0.289 & 0.298 & 0.309 \\
\UnwriteTab{} ($r{=}64$) & {\bfseries\boldmath 0.064}\phantom{ (0.04)} & {\bfseries\boldmath 0.105}\phantom{ (0.03)} & {\bfseries\boldmath 0.167}\phantom{ (0.02)} & {\bfseries\boldmath 0.175} & {\bfseries\boldmath 0.189} & {\bfseries\boldmath 0.204} \\
\bottomrule
\end{NiceTabular}
\end{table}

\paragraph{Needle data.}\label{sec:exp-needle} In the needle data the retained needle repeats the key string of the target needle, and the probe for its number asks for that key string. Therefore, the retained needle is where collateral damage shows. \Unwrite with $r = 32$ does none: the retained needle's loss matches that of replay on all three models, and the first generated number is the retained needle's as often as after replay (\cref{tab:needle}).

Propagation also removes the target needle, but its collateral damage is as large as the effect of leaving the record in place, and larger on both Gated DeltaNet models. The first generated number is the retained needle's $23$ to $62$ points less often than with \Unwrite. The gap persists at 2K, 4K and 8K tokens on GDN 1.3B, and the strict exact match of KVEraser orders the methods in the same way (\cref{tab:needle-full}). The residual differences behave as the recurrence implies: propagation drops the larger forced response of this data, while \Unwrite stays in the same range as on TOFU (\cref{tab:needle}).

\begin{figure}[t]
\centering
\input{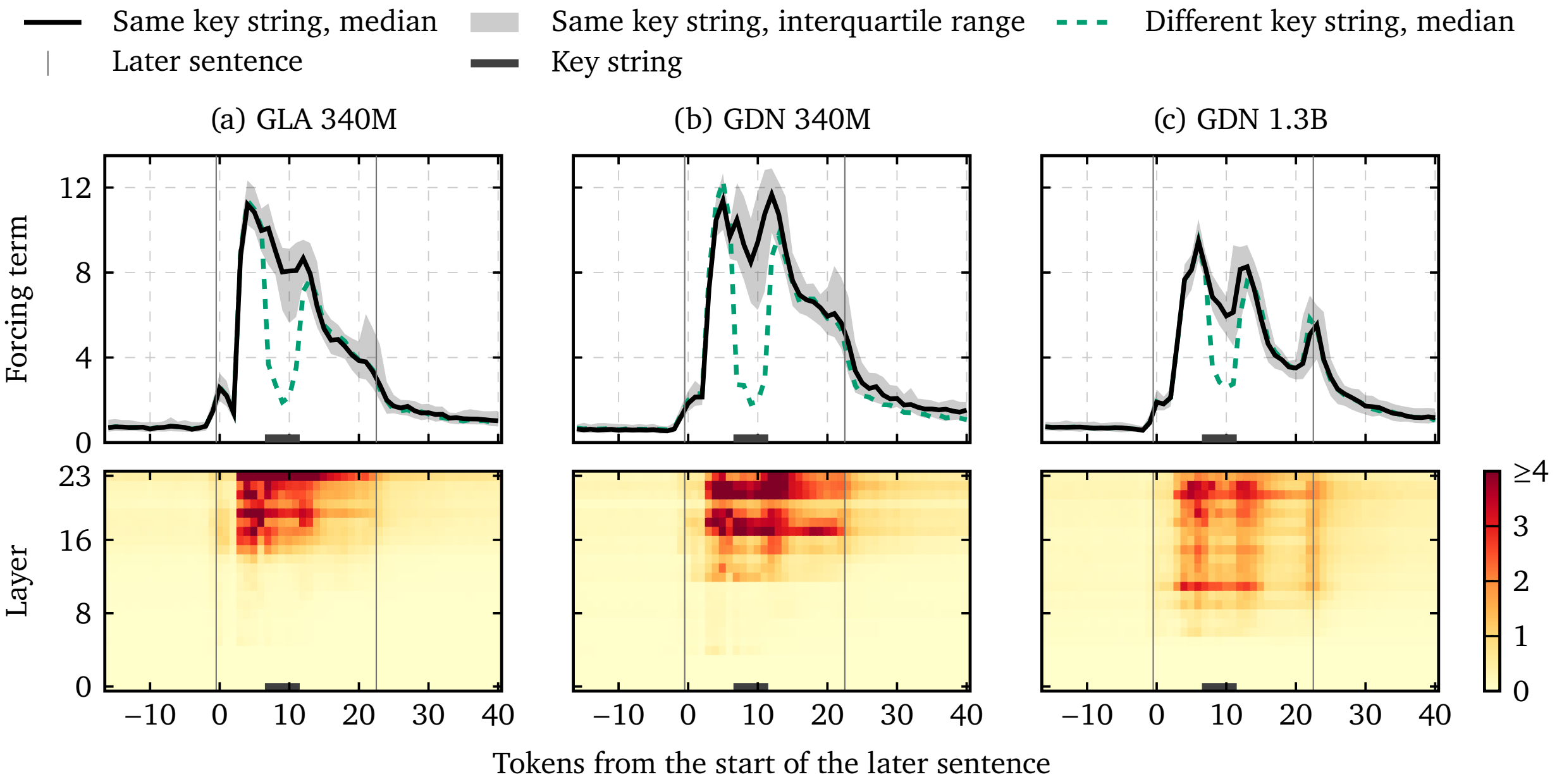}
\begin{tikzpicture}
\begin{groupplot}[
  group style={group name=force, group size=3 by 2, horizontal sep=0.75cm, vertical sep=0.3cm},
  uwforce,
]
\nextgroupplot[uwcurve, title={(a) GLA 340M}, ylabel={Forcing term},
  legend to name=uwforceleg,
  legend style={font=\footnotesize, draw=none, column sep=0.6em, legend columns=3, legend cell align=left},
  legend image post style={line width=1.4pt}]
\addlegendimage{color=uwsamekey, solid}\addlegendentry{Same key string, median}
\addlegendimage{uwbox={fill=uwsamekey, fill opacity=0.2}}\addlegendentry{Same key string, interquartile range}
\addlegendimage{color=uwdiffkey, dashed}\addlegendentry{Different key string, median}
\addlegendimage{uwsentleg}\addlegendentry{Later sentence}
\addlegendimage{uwkeyleg}\addlegendentry{Key string}
\uwforceplot{figures/data/forcing_gla.csv}
\nextgroupplot[uwcurve, title={(b) GDN 340M}, yticklabels={}]
\uwforceplot{figures/data/forcing_gdn340.csv}
\nextgroupplot[uwcurve, title={(c) GDN 1.3B}, yticklabels={}]
\uwforceplot{figures/data/forcing_gdn1300.csv}
\nextgroupplot[uwheat, ylabel={Layer}]
\uwheatplot{figures/data/forcing_layers_gla_samekey.csv}
\nextgroupplot[uwheat, yticklabels={}, xlabel={Tokens from the start of the later sentence}]
\uwheatplot{figures/data/forcing_layers_gdn340_samekey.csv}
\nextgroupplot[uwheat, yticklabels={}, uwbar=2.3cm]
\uwheatplot{figures/data/forcing_layers_gdn1300_samekey.csv}
\end{groupplot}
\node[anchor=south] at ([yshift=0.55cm]force c2r1.north) {\pgfplotslegendfromname{uwforceleg}};
\end{tikzpicture}
\caption{\textbf{Where the forcing term arises on the needle data.} Top: the forcing term at each token after the record, relative to the state difference and to each item's mean outside the later sentence. Bottom: each layer's part of it with the record's key string (with another key string: \cref{fig:forcing-diffkey}). The forcing term arises inside the later sentence, mostly in the upper layers. With another key string it drops on the tokens of the key string and stays on the rest of the sentence.}
\label{fig:forcing}
\end{figure}

\paragraph{Location of the forcing term.} Measured token by token as the part of the true difference that one step of propagation does not produce, the forcing term is $5.6$ to $7.9$ times larger inside the later sentence than elsewhere (median over items; \cref{fig:forcing}, top). It arises in the upper layers, which carry most of its square inside the sentence (bottom row).

The retained needle repeats the template of the target needle. Most of its tokens are thus those of the target needle, and only the tokens of the key string change when the key string is changed. Accordingly, when the later sentence is given a different key string, the forcing term on the tokens of the key string falls well below that on the rest of the sentence (top row, dashed). The forcing term on the rest stays several times the level outside, and \cref{fig:forcing-diffkey} shows it by layer. The sentence as a whole still carries $5.0$ to $6.3$ times the forcing term elsewhere. The collateral damage of propagation shrinks on both Gated DeltaNet models without vanishing, and on GLA it is unchanged (\cref{tab:needle-control}). \Unwrite stays at the loss of replay in both conditions. Collateral damage therefore follows the forcing term: it appears wherever a later record repeats the record's content, with the same key string or another one, and \Unwrite avoids it because it produces the forcing term.

\begin{table}[t]
\centering
\small
\caption{Needle control at 1K: the later sentence uses the record's key string (same) or another key string (diff.). (b)~In parentheses, the half-width of the 95\% interval, omitted where it rounds to zero. (c)~As in \cref{fig:forcing}. Bold: closest to replay. A column is not marked where its closest value and the next distinct value differ by less than the larger of their 95\% intervals (bootstrap over items; not shown in (a)).}
\label{tab:needle-control}
\tablestyle
\begin{NiceTabular}{@{}lrrrrrr@{}}
\CodeBefore
  \rowcolor{tablesection}{3,7,12}
  \rowcolor{ourrow}{6,11}
\Body
\toprule
 & \multicolumn{2}{c}{\textbf{GLA 340M}} & \multicolumn{2}{c}{\textbf{GDN 340M}} & \multicolumn{2}{c}{\textbf{GDN 1.3B}} \\
\cmidrule(lr){2-3}\cmidrule(lr){4-5}\cmidrule(l){6-7}
\textbf{Method} & \textbf{Same} & \textbf{Diff.} & \textbf{Same} & \textbf{Diff.} & \textbf{Same} & \textbf{Diff.} \\
\midrule
\multicolumn{7}{@{}l}{\textit{(a) First generated number is the retained needle's (\%) \dirreplay}} \\
Replay & 74.0\phantom{ (0.04)} & 74.0\phantom{ (0.04)} & 73.0\phantom{ (0.03)} & 76.0\phantom{ (0.02)} & 100.0\phantom{ (0.02)} & 100.0\phantom{ (0.02)} \\
Propagation & 47.0\phantom{ (0.04)} & 53.0\phantom{ (0.04)} & 51.0\phantom{ (0.03)} & 68.0\phantom{ (0.02)} & 38.0\phantom{ (0.02)} & 55.0\phantom{ (0.02)} \\
\UnwriteTab{} ($r{=}32$) & {\bfseries\boldmath 73.0}\phantom{ (0.04)} & {\bfseries\boldmath 77.0}\phantom{ (0.04)} & {\bfseries\boldmath 74.0}\phantom{ (0.03)} & 76.0\phantom{ (0.02)} & {\bfseries\boldmath 100.0}\phantom{ (0.02)} & {\bfseries\boldmath 100.0}\phantom{ (0.02)} \\
\midrule
\multicolumn{7}{@{}l}{\textit{(b) Retained-needle loss increase over replay (nats/token) \dirzero}} \\
Record present & 0.27 (0.04) & 0.24 (0.04) & 0.19 (0.03) & 0.14 (0.02) & 0.24 (0.02) & 0.21 (0.02) \\
Subtraction & 0.83 (0.12) & 0.86 (0.13) & 1.75 (0.13) & 1.37 (0.12) & 1.07 (0.07) & 0.89 (0.07) \\
Propagation & 0.25 (0.06) & 0.24 (0.06) & 0.30 (0.04) & 0.16 (0.03) & 0.39 (0.03) & 0.27 (0.03) \\
\UnwriteTab{} ($r{=}32$) & {\bfseries\boldmath 0.00}\phantom{ (0.04)} & {\bfseries\boldmath 0.00}\phantom{ (0.04)} & {\bfseries\boldmath 0.00}\phantom{ (0.03)} & {\bfseries\boldmath 0.00}\phantom{ (0.02)} & {\bfseries\boldmath 0.00}\phantom{ (0.02)} & {\bfseries\boldmath 0.00}\phantom{ (0.02)} \\
\midrule
\multicolumn{7}{@{}l}{\textit{(c) Forcing ratio, inside over outside the later sentence}} \\
Median over items & 6.64\phantom{ (0.04)} & 5.47\phantom{ (0.04)} & 7.91\phantom{ (0.03)} & 6.29\phantom{ (0.02)} & 5.62\phantom{ (0.02)} & 5.01\phantom{ (0.02)} \\
\bottomrule
\end{NiceTabular}
\end{table}

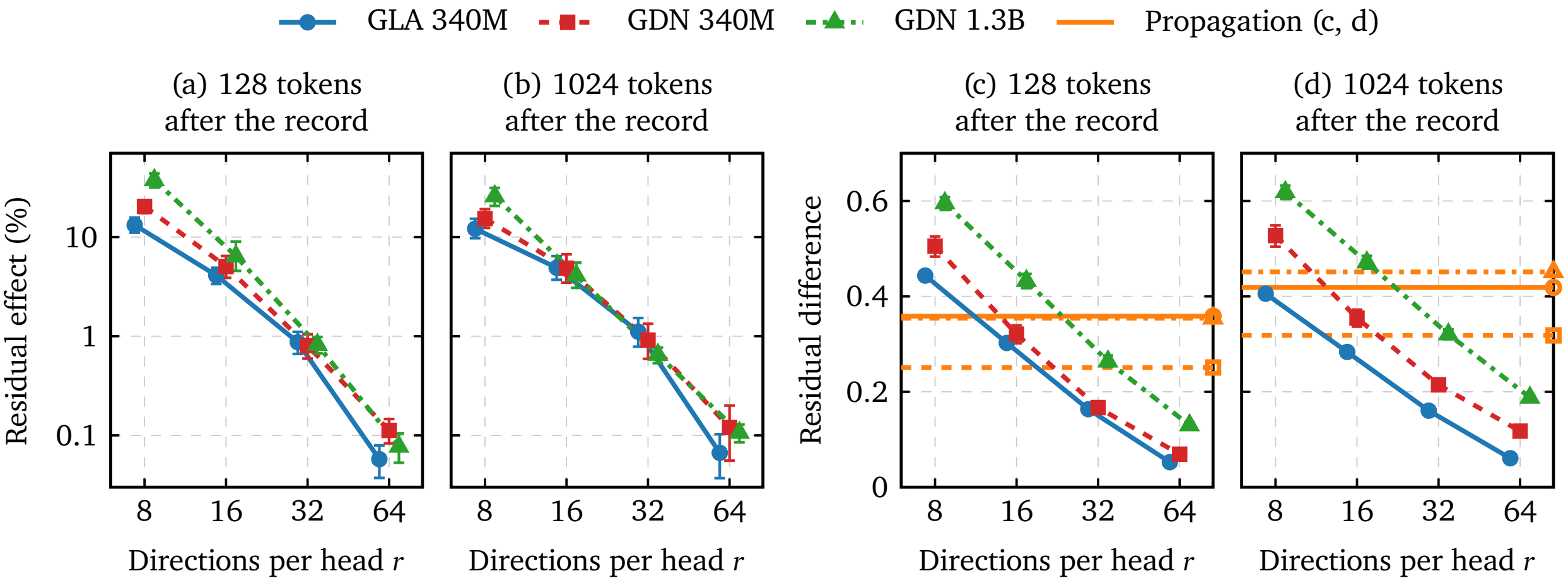
\begin{figure}[t]
\centering
\definecolor{uwcgla}{HTML}{1F77B4}
\definecolor{uwcgdns}{HTML}{D62728}
\definecolor{uwcgdnl}{HTML}{2CA02C}
\definecolor{uwtransport}{HTML}{FF7F0E}
\pgfplotsset{
  uwrank/.style={
    scale only axis, width=3.27cm, height=3.5cm,
    xmode=log, log basis x=2, xmin=6, xmax=85,
    xtick={8,16,32,64}, xticklabels={8,16,32,64},
    xlabel={Directions per head $r$},
    grid=major, grid style={dashed, line width=0.35pt, draw=gray!40}, xminorticks=false, yminorticks=false,
    tick label style={font=\footnotesize}, label style={font=\footnotesize},
    title style={font=\footnotesize, yshift=-0.6ex, align=center},%
    axis line style={draw=black, line width=0.9pt}, tick style={black, line width=0.7pt},
    tick align=inside, major tick length=2.6pt,
    every axis plot/.append style={line width=1.4pt},
    error bars/error bar style={line width=0.8pt, solid},
    error bars/error mark options={rotate=90, mark size=1.6pt, line width=0.8pt},
  },
  uwgla/.style={color=uwcgla, solid, mark=*, mark size=1.75pt, mark options={solid}},
  uwgdnsmall/.style={color=uwcgdns, dashed, mark=square*, mark size=1.6pt, mark options={solid}},
  uwgdnlarge/.style={color=uwcgdnl, dash dot, mark=triangle*, mark size=2.25pt, mark options={solid}},
  uwerr/.style={error bars/.cd, y dir=both, y explicit},
  uwtransgla/.style={color=uwtransport, solid, mark=o, mark size=1.9pt, mark indices={2}, mark options={solid, fill=white}},
  uwtransgdnsmall/.style={color=uwtransport, dashed, mark=square, mark size=1.75pt, mark indices={2}, mark options={solid, fill=white}},
  uwtransgdnlarge/.style={color=uwtransport, dash dot, mark=triangle, mark size=2.4pt, mark indices={2}, mark options={solid, fill=white}},
}
\newcommand{\uwrankplot}[4]{%
  \addplot[#3, forget plot, uwerr] table[col sep=comma, x expr=\thisrow{r}*#4, y=#2,
    y error plus expr=\thisrow{#2_hi}-\thisrow{#2},
    y error minus expr=\thisrow{#2}-\thisrow{#2_lo}] {#1};}
\begin{tikzpicture}
\begin{groupplot}[
  group style={group name=ans, group size=2 by 1, horizontal sep=0.3cm},
  uwrank, ymode=log, ymin=0.03, ymax=70,
  ytick={0.1,1,10}, yticklabels={0.1,1,10},
]
\nextgroupplot[title={(a) 128 tokens\\after the record}, ylabel={Residual effect (\%)},
  legend to name=uwrankleg,
  legend style={font=\footnotesize, draw=none, column sep=0.6em, legend columns=-1},
  legend image post style={line width=1.4pt}]
\addlegendimage{uwgla}\addlegendentry{GLA 340M}
\addlegendimage{uwgdnsmall}\addlegendentry{GDN 340M}
\addlegendimage{uwgdnlarge}\addlegendentry{GDN 1.3B}
\addlegendimage{color=uwtransport, solid}\addlegendentry{Propagation (c, d)}
\uwrankplot{figures/data/rank_answer.csv}{gla_128}{uwgla}{0.92}
\uwrankplot{figures/data/rank_answer.csv}{gdn340_128}{uwgdnsmall}{1}
\uwrankplot{figures/data/rank_answer.csv}{gdn1300_128}{uwgdnlarge}{1.087}
\nextgroupplot[title={(b) 1024 tokens\\after the record}, yticklabels={}]
\uwrankplot{figures/data/rank_answer.csv}{gla_1024}{uwgla}{0.92}
\uwrankplot{figures/data/rank_answer.csv}{gdn340_1024}{uwgdnsmall}{1}
\uwrankplot{figures/data/rank_answer.csv}{gdn1300_1024}{uwgdnlarge}{1.087}
\end{groupplot}
\begin{scope}[xshift=8.29cm]
\begin{groupplot}[
  group style={group name=st, group size=2 by 1, horizontal sep=0.3cm},
  uwrank, ymin=0, ymax=0.7, ytick={0,0.2,0.4,0.6},
  yticklabel style={/pgf/number format/fixed, /pgf/number format/precision=1},
]
\nextgroupplot[title={(c) 128 tokens\\after the record}, ylabel={Residual difference}]
\addplot[uwtransgla, forget plot] table[col sep=comma, x=r, y=gla_128] {figures/data/rank_transport.csv};
\addplot[uwtransgdnsmall, forget plot] table[col sep=comma, x=r, y=gdn340_128] {figures/data/rank_transport.csv};
\addplot[uwtransgdnlarge, forget plot] table[col sep=comma, x=r, y=gdn1300_128] {figures/data/rank_transport.csv};
\uwrankplot{figures/data/rank_state.csv}{gla_128}{uwgla}{0.92}
\uwrankplot{figures/data/rank_state.csv}{gdn340_128}{uwgdnsmall}{1}
\uwrankplot{figures/data/rank_state.csv}{gdn1300_128}{uwgdnlarge}{1.087}
\nextgroupplot[title={(d) 1024 tokens\\after the record}, yticklabels={}]
\addplot[uwtransgla, forget plot] table[col sep=comma, x=r, y=gla_1024] {figures/data/rank_transport.csv};
\addplot[uwtransgdnsmall, forget plot] table[col sep=comma, x=r, y=gdn340_1024] {figures/data/rank_transport.csv};
\addplot[uwtransgdnlarge, forget plot] table[col sep=comma, x=r, y=gdn1300_1024] {figures/data/rank_transport.csv};
\uwrankplot{figures/data/rank_state.csv}{gla_1024}{uwgla}{0.92}
\uwrankplot{figures/data/rank_state.csv}{gdn340_1024}{uwgdnsmall}{1}
\uwrankplot{figures/data/rank_state.csv}{gdn1300_1024}{uwgdnlarge}{1.087}
\end{groupplot}
\end{scope}
\path (ans c2r1.north east) -- (st c1r1.north west) coordinate[midway] (uwrankmid);
\node[anchor=south] at ([yshift=0.95cm]uwrankmid) {\pgfplotslegendfromname{uwrankleg}};
\end{tikzpicture}
\caption{\textbf{Residual against the number of directions per head.} TOFU test contexts, truncation every 64 tokens. The residual effect of propagation is $-0.6\%$ to $0.2\%$. Bars: 95\% intervals.}
\label{fig:rank}
\end{figure}

\paragraph{Truncation rank.}\label{sec:exp-truncation} The residual effect falls quickly with the rank, to about $1\%$ at $r = 32$ (\cref{fig:rank}). The difference itself has a much higher rank, and at $r = 32$ its residual difference is still far from zero (\cref{tab:tofu}). The answer is already in place because most of the difference lies in directions the probes do not read.

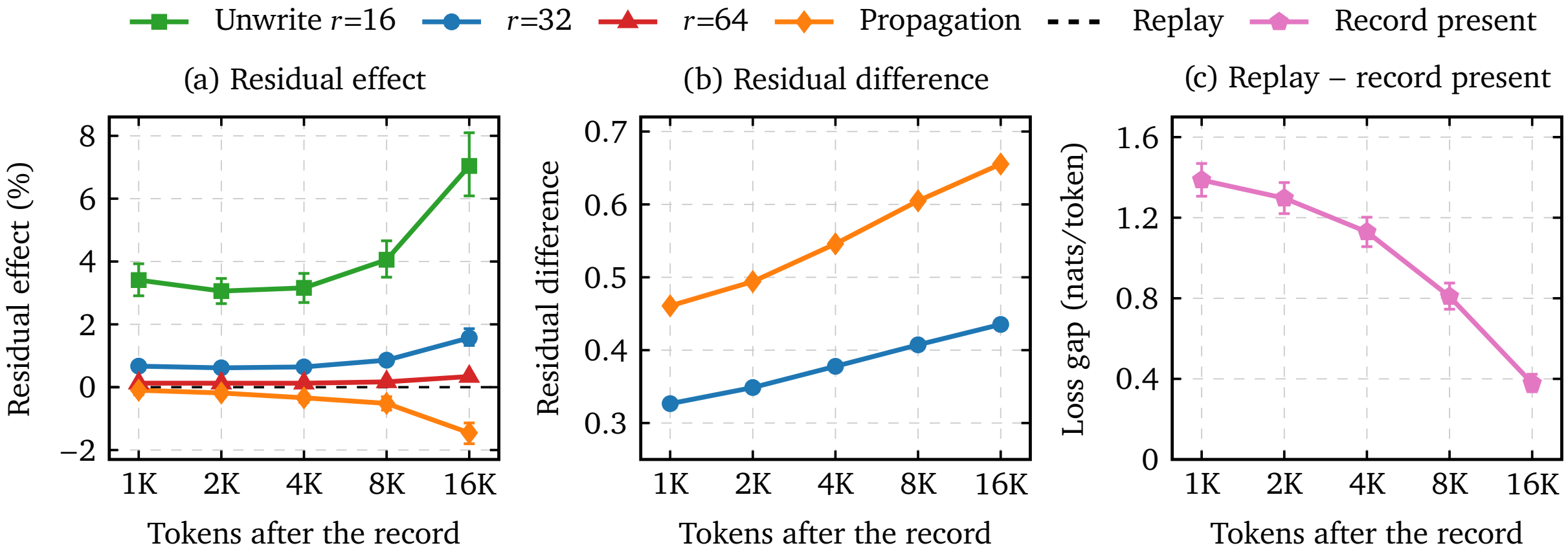
\begin{figure}[t]
\centering
\definecolor{uwrsixteen}{HTML}{2CA02C}
\definecolor{uwrthirtytwo}{HTML}{1F77B4}
\definecolor{uwrsixtyfour}{HTML}{D62728}
\definecolor{uwtransport}{HTML}{FF7F0E}
\definecolor{uwnoretract}{HTML}{E377C2}
\pgfplotsset{
  uwlen/.style={
    scale only axis, width=3.98cm, height=3.5cm,
    xmode=log, log basis x=2, xmin=800, xmax=21000,
    xtick={1024,2048,4096,8192,16384}, xticklabels={1K,2K,4K,8K,16K},
    xlabel={Tokens after the record},
    grid=major, grid style={dashed, line width=0.35pt, draw=gray!40}, xminorticks=false,
    tick label style={font=\footnotesize}, label style={font=\footnotesize},
    title style={font=\footnotesize, yshift=-0.6ex},
    axis line style={draw=black, line width=0.9pt}, tick style={black, line width=0.7pt},
    tick align=inside, major tick length=2.6pt,
    yticklabel style={/pgf/number format/fixed},
    every axis plot/.append style={line width=1.4pt},
    error bars/error bar style={line width=0.8pt, solid},
    error bars/error mark options={rotate=90, mark size=1.6pt, line width=0.8pt},
  },
  uwsixteen/.style={color=uwrsixteen, mark=square*, mark size=1.6pt, mark options={solid}},
  uwthirtytwo/.style={color=uwrthirtytwo, mark=*, mark size=1.75pt, mark options={solid}},
  uwsixtyfour/.style={color=uwrsixtyfour, mark=triangle*, mark size=2.25pt, mark options={solid}},
  uwtrans/.style={color=uwtransport, mark=diamond*, mark size=2.25pt, mark options={solid}},
  uwreplay/.style={color=black, dashed, line width=0.7pt},
}
\newcommand{\uwlenplot}[2]{%
  \addplot[#2, forget plot] table[col sep=comma, x=length, y=#1] {figures/data/length.csv};
  \addplot[#2, forget plot, only marks, mark=text, text mark={}, error bars/.cd, y dir=both, y explicit]
    table[col sep=comma, x=length, y expr=(\thisrow{#1_lo}+\thisrow{#1_hi})/2,
          y error expr=(\thisrow{#1_hi}-\thisrow{#1_lo})/2] {figures/data/length_ci.csv};}
\begin{tikzpicture}
\begin{groupplot}[
  group style={group name=len, group size=3 by 1, horizontal sep=1.45cm},
  uwlen,
]
\nextgroupplot[title={(a) Residual effect}, ylabel={Residual effect (\%)},
  ymin=-2.3, ymax=8.6, ytick={-2,0,2,4,6,8},
  legend to name=uwlenleg,
  legend style={font=\footnotesize, draw=none, column sep=0.45em, legend columns=-1},
  legend image post style={line width=1.4pt}]
\addlegendimage{uwsixteen}\addlegendentry{\Unwrite $r{=}16$}
\addlegendimage{uwthirtytwo}\addlegendentry{$r{=}32$}
\addlegendimage{uwsixtyfour}\addlegendentry{$r{=}64$}
\addlegendimage{uwtrans}\addlegendentry{Propagation}
\addlegendimage{uwreplay}\addlegendentry{Replay}
\addlegendimage{color=uwnoretract, mark=pentagon*, mark size=2.1pt}\addlegendentry{Record present}
\addplot[uwreplay, forget plot] coordinates {(800,0) (21000,0)};
\uwlenplot{r16}{uwsixteen}
\uwlenplot{r32}{uwthirtytwo}
\uwlenplot{r64}{uwsixtyfour}
\uwlenplot{transport}{uwtrans}
\nextgroupplot[title={(b) Residual difference}, ylabel={Residual difference},
  ymin=0.25, ymax=0.72, ytick={0.3,0.4,0.5,0.6,0.7},
  yticklabel style={/pgf/number format/precision=1}]
\addplot[uwthirtytwo, forget plot] table[col sep=comma, x=length, y=state_r32] {figures/data/length.csv};
\addplot[uwtrans, forget plot] table[col sep=comma, x=length, y=state_transport] {figures/data/length.csv};
\nextgroupplot[title={(c) Replay $-$ record present}, ylabel={Loss gap (nats/token)},
  ymin=0, ymax=1.7, ytick={0,0.4,0.8,1.2,1.6}]
\uwlenplot{gap}{color=uwnoretract, mark=pentagon*, mark size=2.1pt, mark options={solid}}
\end{groupplot}
\node[anchor=south] at ([yshift=0.55cm]len c2r1.north) {\pgfplotslegendfromname{uwlenleg}};
\end{tikzpicture}
\caption{\textbf{Deletion as the text after the record grows.} GDN 1.3B, 100 TOFU contexts, 1K to 16K tokens after the record (16K is eight times the training context), truncation every 64 tokens. The loss gap in (c) is the denominator of (a). Bars: 95\% intervals.}
\label{fig:length}
\end{figure}

\paragraph{Interval and length.} Truncating less often does not hurt: at $r = 32$ the residual effect with $k = 16$, $64$ or $256$ is equal to that with $k = 1$ or lower, on every model and at both lengths (\cref{tab:interval}). Along the length of the text read after the record the residual rises slowly, as the truncation bound expects (\cref{fig:length}, \cref{tab:length}). On GDN 1.3B with 100 contexts, $r = 32$ leaves $1.6\%$ after 16K tokens. The rise comes from the denominator. Over the same range the lift of \Unwrite falls, and the loss gap between the record-present run and replay, which is the record's own effect on the answer, shrinks faster (\cref{tab:length}).

\paragraph{Query-weighted truncation.}\looseness=-1 Weighting the truncation by the statistics of the queries does not help (\cref{tab:weighted}, calibration contexts). Keeping the directions that each head's queries read most underperforms plain truncation at $r = 8$ and $16$ on every model, by $8$ to $27$ points at $r = 8$, and is equal or slightly worse at $r = 32$. The directions a head's queries read are therefore not the only ones that reach the answer. The mismatch between calibration and probe queries explains part of the gap, and errors passed up from the lower layers explain more than half of it on GDN 1.3B only.

\subsection{Hybrid Models}
\label{sec:exp-hybrid}

\paragraph{Kimi contexts.} On the Kimi contexts with Qwen3.5 (\cref{tab:qwen}), propagation alone does nothing: the record stays in the attention cache and the lift is as large as with the record present. Attention masking removes most of the lift, and masking + propagation removes more. At the ranks selected on calibration contexts, \Unwrite and \Unwrite with tracked attention leave a lift of about $0.005$ nats per token. The intervals of both values at $r = 32$ contain zero, as does that of \Unwrite at the selected rank. The ordering is the one \cref{sec:hybrid-variants} expects from the terms each method keeps, and the paired intervals of every configuration of \Unwrite against masking + propagation exclude zero. What \Unwrite leaves is the contaminated suffix: its residual grows with the suffix, as expected from attention entries it borrows from the record-present run.

\begin{table}[t]
\centering
\small
\setlength{\tabcolsep}{2.6pt}
\caption{Qwen3.5-4B-Base. Kimi contexts: lift (nats/token) and $\Delta$AUC, the relative difference of the AUC from that of replay (\%, \cref{app:results}), on the 40 evaluation contexts. Qwen contexts: the per-layer relative error of \cref{tab:qwen-full}, short and long suffix. TOFU: residual effect (\%) on the test contexts. In parentheses, the half-width of the 95\% interval, omitted where it rounds to zero. $^{\ast}$Rank selected on calibration contexts. Instruction-only uses the forget prompt of \citet{ramesh2026exact} on the Kimi contexts and the quote prompt of KVEraser \citep{li2026kveraser} on the Qwen contexts and TOFU. Full results: \cref{tab:qwen-kimi,tab:qwen-full}. Bold and underlined: closest and second closest to replay in each column except lift, $\Delta$AUC and 1024 tokens, whose closest and next distinct values differ by less than their intervals. Entries that tie at the closest printed value are all marked. The interval of $\Delta$AUC (bootstrap over contexts) is not shown.}
\label{tab:qwen}
\tablestyle
\begin{NiceTabular}{@{}lrrrrrr@{}}
\CodeBefore
  \rowcolor{tablesection}{11}
  \rowcolor{ourrow}{9,10}
\Body
\toprule
 & \multicolumn{2}{c}{\textbf{Kimi contexts}} & \multicolumn{2}{c}{\textbf{Qwen contexts}} & \multicolumn{2}{c}{\textbf{TOFU}} \\
\cmidrule(lr){2-3}\cmidrule(lr){4-5}\cmidrule(l){6-7}
\textbf{Method} & \multicolumn{1}{c}{{\bfseries\boldmath Lift \dirzero}} & \multicolumn{1}{c}{{\bfseries\boldmath $\Delta$AUC \dirzero}} & \multicolumn{1}{c}{{\bfseries\boldmath Short \dirdown}} & \multicolumn{1}{c}{{\bfseries\boldmath Long \dirdown}} & \multicolumn{1}{c}{{\bfseries\boldmath 128 \dirzero}} & \multicolumn{1}{c}{{\bfseries\boldmath 1024 \dirzero}} \\
\midrule
Record present & 2.5742 (0.1186) & 98.9 & 1.000\phantom{ (0.023)} & 1.000\phantom{ (0.031)} & 100.0\phantom{ (0.5)} & 100.0\phantom{ (0.4)} \\
Replay & 0.0000\phantom{ (0.1186)} & 0.0 & 0.000\phantom{ (0.023)} & 0.000\phantom{ (0.031)} & 0.0\phantom{ (0.5)} & 0.0\phantom{ (0.4)} \\
Instruction-only & 2.4127 (0.1141) & 98.9 & 1.357 (0.023) & 1.747 (0.031) & 100.7 (0.5) & 101.6 (0.4) \\
Propagation & 2.5755 (0.1184) & 98.9 & 0.522 (0.007) & 0.579 (0.005) & 99.2 (0.3) & 99.8 (0.1) \\
Attention masking & 0.0813 (0.0137) & 14.5 & 1.000\phantom{ (0.023)} & 1.000\phantom{ (0.031)} & 7.8 (1.0) & 2.1 (0.4) \\
\quad + propagation & 0.0174 (0.0065) & 3.4 & 0.522 (0.007) & 0.579 (0.005) & \second{1.0} (0.3) & 0.2 (0.3) \\
\UnwriteTab{} ($r{=}16$)$^{\ast}$ & 0.0049 (0.0053) & $-$0.1 & \second{0.335} (0.013) & \second{0.476} (0.008) & \second{1.0} (0.2) & 0.4 (0.3) \\
\UnwriteTab{} ($r{=}32$) & 0.0037 (0.0054) & $-$0.3 & \best{0.285} (0.015) & \best{0.447} (0.009) & \best{0.4} (0.2) & 0.2 (0.3) \\
\midrule
\multicolumn{7}{@{}l}{\textit{Reference: \UnwriteTab{} with tracked attention (not ranked)}} \\
\quad $r{=}8$$^{\ast}$ & 0.0053 (0.0019) & 1.6 & 0.332 (0.006) & 0.406 (0.007) & 1.8 (0.2) & 0.6 (0.1) \\
\quad $r{=}32$ & $-$0.0006 (0.0006) & $-$1.4 & 0.095 (0.002) & 0.148 (0.003) & 0.2\phantom{ (0.5)} & 0.1\phantom{ (0.4)} \\
\bottomrule
\end{NiceTabular}
\end{table}

\paragraph{Qwen contexts and TOFU.} The TOFU answers in \cref{tab:qwen} show the same ordering. The relative error on the Qwen contexts is evaluated using the recurrent states of layers 0, 16 and 30. Attention masking, which leaves these states unchanged, performs worse than propagation on this error. \Unwrite at every rank is closer to replay than propagation and masking + propagation (\cref{tab:qwen-full}). On TOFU, \Unwrite at the rank selected on calibration contexts, $r = 16$, leaves $1.0\%$ at 128 tokens, the same as masking + propagation and far less than masking alone. The rule picks the smallest rank under its threshold, and masking + propagation is already below it on these contexts. At $r = 32$ \Unwrite outperforms masking + propagation at 128 tokens, with and without tracked attention, and at 1024 tokens \Unwrite, masking + propagation and tracked attention at $r = 32$ are all close to replay.

\paragraph{Needle data.}\label{sec:exp-hybrid-needle} We run the needle data at all six lengths of \citet{li2026kveraser}, 1K to 32K tokens with 100 items each, on Qwen3.5-4B-Base asked as on the recurrent models. We also run it on the chat model Qwen3.5-4B with the published prompts of that work and its strict exact match (\cref{tab:hybrid-needle-instruct}). Besides the conditions of \cref{tab:qwen}, we add its two baselines: delete-and-shift, which removes the record's attention entries and rotates the later keys to their shifted positions, and instruction-only forgetting, which on the base model is the quoted instruction of \cref{tab:needle}.

\begin{table}[tp]
\centering
\small
\caption{KVEraser needle data on Qwen3.5-4B-Base, asked as in \cref{tab:needle}. (b)~At 1K, the half-width of the 95\% interval in parentheses, omitted where it rounds to zero. Instruction-only, which leaves the record in place, is not ranked. Bold: closest to replay. (a), (c) and the 8K and 16K columns of (b) are not marked, since the entries closest to replay differ by less than their intervals.}
\label{tab:hybrid-needle}
\tablestyle
\begin{NiceTabular}{@{}lrrrrrr@{}}
\CodeBefore
  \rowcolor{tablesection}{3,13,16,25,28,36}
  \rowcolor{ourrow}{11,12,23,24,34,35}
\Body
\toprule
 & \multicolumn{6}{c}{\textbf{Context length}} \\
\cmidrule(l){2-7}
\textbf{Method} & \textbf{1K} & \textbf{2K} & \textbf{4K} & \textbf{8K} & \textbf{16K} & \textbf{32K} \\
\midrule
\multicolumn{7}{@{}l}{\textit{(a) First generated number is the retained needle's (\%) \dirreplay}} \\
Record present & 17.0 & 25.0 & 25.0 & 31.0 & 37.0 & 24.0 \\
Replay & 100.0 & 100.0 & 100.0 & 100.0 & 100.0 & 100.0 \\
Instruction-only & 84.0 & 63.0 & 42.0 & 22.0 & 10.0 & 6.0 \\
Propagation & 14.0 & 27.0 & 25.0 & 32.0 & 37.0 & 24.0 \\
Attention masking & 54.0 & 55.0 & 53.0 & 59.0 & 67.0 & 74.0 \\
\quad + propagation & 56.0 & 59.0 & 52.0 & 60.0 & 66.0 & 74.0 \\
Delete-and-shift & 55.0 & 55.0 & 52.0 & 58.0 & 66.0 & 73.0 \\
\UnwriteTab{} ($r{=}16$) & 68.0 & 65.0 & 58.0 & 67.0 & 66.0 & 75.0 \\
\UnwriteTab{} ($r{=}32$) & 70.0 & 65.0 & 58.0 & 67.0 & 66.0 & 75.0 \\
\midrule
\multicolumn{7}{@{}l}{\textit{Reference: \UnwriteTab{} with tracked attention (not ranked)}} \\
\quad $r{=}8$ & 100.0 & 100.0 & 100.0 & 100.0 & 100.0 & 100.0 \\
\quad $r{=}32$ & 100.0 & 100.0 & 100.0 & 100.0 & 100.0 & 100.0 \\
\midrule
\multicolumn{7}{@{}l}{\textit{(b) Retained-needle loss increase over replay (nats/token) \dirzero}} \\
Record present & 0.37 (0.02) & 0.36 & 0.37 & 0.31 & 0.28 & 0.25 \\
Instruction-only & 0.11 (0.01) & 0.13 & 0.15 & 0.17 & 0.20 & 0.23 \\
Propagation & 0.36 (0.02) & 0.35 & 0.36 & 0.31 & 0.28 & 0.25 \\
Attention masking & 0.35 (0.03) & 0.34 & 0.36 & 0.30 & 0.25 & \best{0.22} \\
\quad + propagation & 0.34 (0.03) & 0.33 & 0.36 & 0.30 & 0.25 & \best{0.22} \\
Delete-and-shift & 0.35 (0.03) & 0.34 & 0.36 & 0.30 & 0.25 & \best{0.22} \\
\UnwriteTab{} ($r{=}16$) & \best{0.28} (0.03) & \best{0.29} & \best{0.32} & 0.28 & 0.24 & \best{0.22} \\
\UnwriteTab{} ($r{=}32$) & \best{0.28} (0.03) & \best{0.29} & \best{0.32} & 0.28 & 0.24 & \best{0.22} \\
\midrule
\multicolumn{7}{@{}l}{\textit{Reference: \UnwriteTab{} with tracked attention (not ranked)}} \\
\quad $r{=}8$ & 0.00\phantom{ (0.02)} & 0.00 & 0.00 & 0.00 & 0.00 & 0.00 \\
\quad $r{=}32$ & 0.00\phantom{ (0.02)} & 0.00 & 0.00 & 0.00 & 0.00 & 0.00 \\
\midrule
\multicolumn{7}{@{}l}{\textit{(c) Target-needle residual (\%) \dirzero}} \\
Instruction-only & 103.5 & 106.1 & 106.8 & 106.2 & 106.0 & 104.5 \\
Propagation & 100.4 & 100.4 & 100.4 & 100.2 & 100.1 & 100.0 \\
Attention masking & 29.8 & 29.3 & 28.1 & 30.1 & 30.8 & 30.9 \\
\quad + propagation & 29.6 & 29.1 & 28.0 & 30.1 & 30.8 & 30.9 \\
Delete-and-shift & 29.8 & 29.3 & 28.1 & 30.2 & 30.8 & 30.9 \\
\UnwriteTab{} ($r{=}16$) & 28.9 & 28.7 & 27.6 & 29.8 & 30.5 & 30.7 \\
\UnwriteTab{} ($r{=}32$) & 28.8 & 28.7 & 27.5 & 29.8 & 30.5 & 30.7 \\
\midrule
\multicolumn{7}{@{}l}{\textit{Reference: \UnwriteTab{} with tracked attention (not ranked)}} \\
\quad $r{=}8$ & $-$0.1 & 0.1 & $-$0.2 & $-$0.1 & 0.1 & 0.1 \\
\quad $r{=}32$ & 0.0 & 0.0 & 0.1 & 0.0 & 0.0 & 0.0 \\
\bottomrule
\end{NiceTabular}
\end{table}

Tracking the attention entries after the record is what removes it: \Unwrite with tracked attention matches replay at every length and in both models, even at $r = 8$ (\cref{tab:hybrid-needle}). The methods with a fixed storage per record leave about the same error. \Unwrite at $r = 32$, attention masking, masking + propagation and delete-and-shift leave about $28$ to $31\%$ of the record's effect on the target needle of the base model, and less on the chat model. The retained needle's loss stays above replay on the base model. Among them \Unwrite leaves the smallest target-needle residual at every length on the base model, and its retained-needle loss lies below that of masking + propagation at every length (paired intervals exclude zero, also at 32K, where both print $0.22$). It stays close to masking + propagation on the chat model. At $r = 16$ the values are nearly the same as at $r = 32$.

Combined with a KVEraser editor on the attention layers, \Unwrite at $r = 32$ answers every item as replay does and leaves $26\%$ to $27\%$ of the target needle, compared with $45\%$ to $54\%$ for an editor trained to correct both kinds of layer (\cref{tab:hybrid-needle-editors}).

What remains is the contaminated suffix. The retained needle repeats the template of the target, and every fixed-storage method reuses the attention entries of the later tokens, which were computed after the record had been read. On the Kimi contexts, whose later text does not repeat the record, the step to \Unwrite was the large one (\cref{tab:qwen}). Propagation alone changes nothing, since the record stays in the attention cache, and the instruction leaves $98$ to $107\%$ of the effect. See \cref{app:results} for the same comparison on Qwen3.5-9B-Base.

\subsection{Several Records and Cost}
\label{sec:exp-sequential}

\paragraph{Several records.} When several records are tracked independently and deleted one after another, the first deletion is exact without truncation, and each later one adds error (\cref{tab:sequential}). After the fourth of four TOFU deletions \Unwrite leaves $1.8\%$ to $7.0\%$ at $r = 32$. Since untruncated \Unwrite leaves as much, this error is the interaction term that independent tracking drops (\cref{sec:properties}). On the needle data with a second deleted sentence, the untruncated difference also raises the retained needle's loss after the second deletion, and on GLA 340M and GDN 1.3B \Unwrite gives the retained needle's number less often than replay.

Propagation, which drops the forcing term of every record, outperforms \Unwrite on these TOFU answers on GLA 340M and GDN 1.3B from the second deletion on. It performs comparably to untruncated \Unwrite on GDN 340M. However, on the needle data it loses the retained needle again. Tracking the records jointly, so that the interaction is produced as well, is left to future work. See \cref{app:results} for one deletion among up to 32 records and for later records that depend on the target.

\paragraph{Cost.}\label{sec:exp-cost} We time the deletion of one record on GDN 1.3B on one H200 GPU, in float32 as in the accuracy runs. A record of 64 tokens is read after 512 tokens of KVEraser essays and followed by up to 16K tokens of the same essays, and \Unwrite uses $r = 32$. As for data deletion from trained models \citep{ginart2019making,bourtoule2019machine}, the deletion is compared with exact recomputation, which here means checkpoint replay and replay from the start. As in \citet{li2026kveraser}, each time is the median of five runs after three warm-up runs (twenty runs for the operations that take milliseconds), and the end-to-end time adds the question and a 12-token greedy answer. \Cref{app:cost} gives the implementation and all measurements.

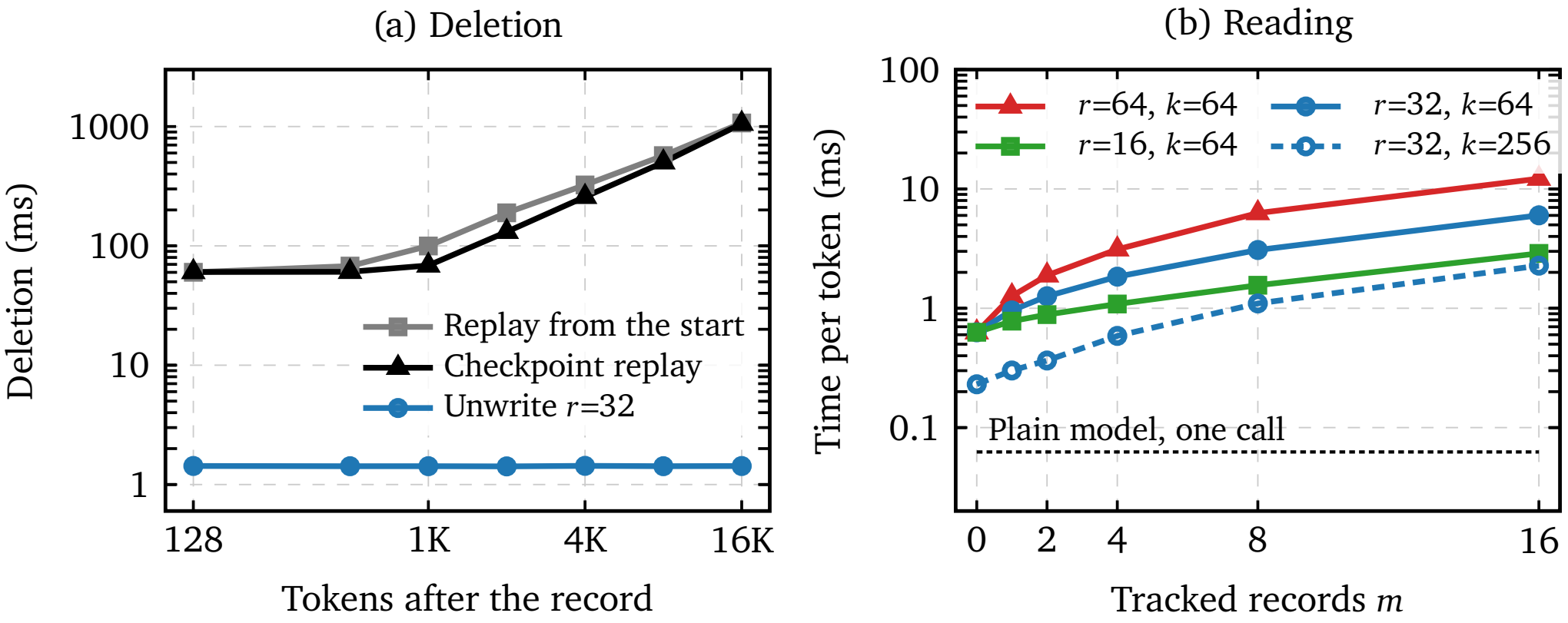
\begin{figure}[!t]%
\centering
\definecolor{uwrsixteen}{HTML}{2CA02C}
\definecolor{uwrthirtytwo}{HTML}{1F77B4}
\definecolor{uwrsixtyfour}{HTML}{D62728}
\definecolor{uwgray}{HTML}{7F7F7F}
\pgfplotsset{
  uwcost/.style={
    scale only axis, width=5.2cm, height=3.8cm,
    grid=major, grid style={dashed, line width=0.35pt, draw=gray!40}, minor tick num=0,
    tick label style={font=\footnotesize}, label style={font=\footnotesize},
    title style={font=\footnotesize, yshift=-0.6ex},
    axis line style={draw=black, line width=0.9pt}, tick style={black, line width=0.7pt},
    tick align=inside, major tick length=2.6pt,
    every axis plot/.append style={line width=1.4pt},
    legend style={font=\scriptsize, draw=none, fill=white, fill opacity=0.85, text opacity=1,
                  row sep=-0.3ex, inner sep=1pt},
    legend cell align=left, legend image post style={line width=1.4pt},
  },
  uwcostthirtytwo/.style={color=uwrthirtytwo, mark=*, mark size=1.75pt, mark options={solid}},
}
\begin{tikzpicture}
\begin{groupplot}[group style={group name=cost, group size=2 by 1, horizontal sep=1.6cm}, uwcost]
\nextgroupplot[title={(a) Deletion}, xlabel={Tokens after the record}, ylabel={Deletion (ms)},
  xmode=log, log basis x=2, xmin=100, xmax=21000,
  xtick={128,1024,4096,16384}, xticklabels={128,1K,4K,16K},
  ymode=log, ymin=0.6, ymax=3000, ytick={1,10,100,1000}, yticklabels={1,10,100,1000},
  legend style={at={(rel axis cs:0.98,0.17)}, anchor=south east}]
\addplot[color=uwgray, mark=square*, mark size=1.6pt, mark options={solid}]
  table[col sep=comma, x=n, y=start] {figures/data/cost_deletion.csv};
\addlegendentry{Replay from the start}
\addplot[color=black, mark=triangle*, mark size=2.1pt, mark options={solid}]
  table[col sep=comma, x=n, y=checkpoint] {figures/data/cost_deletion.csv};
\addlegendentry{Checkpoint replay}
\addplot[uwcostthirtytwo] table[col sep=comma, x=n, y=unwrite] {figures/data/cost_deletion.csv};
\addlegendentry{\Unwrite $r{=}32$}
\nextgroupplot[title={(b) Reading}, xlabel={Tracked records $m$}, ylabel={Time per token (ms)},
  xmin=-0.6, xmax=16.6, xtick={0,2,4,8,16},
  ymode=log, ymin=0.02, ymax=100, ytick={0.1,1,10,100}, yticklabels={0.1,1,10,100},
  legend columns=2, legend style={at={(rel axis cs:0.02,0.98)}, anchor=north west, column sep=0.5em}]
\addplot[color=uwrsixtyfour, mark=triangle*, mark size=2.1pt, mark options={solid}]
  table[col sep=comma, x=m, y=k64_r64] {figures/data/cost_read.csv};
\addlegendentry{$r{=}64$, $k{=}64$}
\addplot[uwcostthirtytwo] table[col sep=comma, x=m, y=k64_r32] {figures/data/cost_read.csv};
\addlegendentry{$r{=}32$, $k{=}64$}
\addplot[color=uwrsixteen, mark=square*, mark size=1.6pt, mark options={solid}]
  table[col sep=comma, x=m, y=k64_r16] {figures/data/cost_read.csv};
\addlegendentry{$r{=}16$, $k{=}64$}
\addplot[uwcostthirtytwo, densely dashed, mark=o, mark options={solid, fill=white}]
  table[col sep=comma, x=m, y=k256_r32] {figures/data/cost_read.csv};
\addlegendentry{$r{=}32$, $k{=}256$}
\addplot[color=black, densely dotted, line width=0.8pt, no marks, forget plot]
  table[col sep=comma, x=m, y=plain] {figures/data/cost_read.csv};
\node[anchor=south west, font=\scriptsize, inner sep=1pt] at (axis cs:0.2,0.064) {Plain model, one call};
\end{groupplot}
\end{tikzpicture}
\caption{\textbf{Cost of deletion and of tracking.} GDN 1.3B on one H200. (b)~Reading 4096 tokens with truncation every $k$ tokens, where $m{=}0$ is the plain model reading in pieces of $k$ tokens.}
\label{fig:cost}
\end{figure}

\paragraph{Deletion.} \Unwrite deletes a record in a time that does not depend on the number of tokens read after it, since it adds the product of the stored factors to the state and copies one convolution cache (\cref{fig:cost}a, \cref{tab:cost-deletion}). Replay from the start grows with the text read after the record, at the speed of a plain read. Checkpoint replay takes up to $739$ times as long as \Unwrite after 16K tokens. Its checkpoint is placed right before the record, which is the most favorable position. Any other position adds the tokens between the checkpoint and the record, up to replay from the start. The two 340M models show the same picture (\cref{tab:cost-models}). Followed by an answer, a deletion by \Unwrite adds almost nothing to the time of the answer itself (\cref{tab:cost-deletion}).

\paragraph{Reading.} The work moves to the read (\cref{fig:cost}b, \cref{tab:cost}). The largest part comes from reading in pieces of $k$ tokens for truncation. In our implementation a call of the model has a fixed cost however few tokens it reads (\cref{app:cost}). The counterfactual row and its truncation each add less, and further tracked records add their rows to the same calls (\cref{tab:cost-read}). Over a whole read, one tracked record therefore costs about four times a replay of the same text at $k = 256$. On TOFU contexts, truncating every 256 tokens leaves the same residual effect as every 64 or a lower one, and on the needle data it gives the same answers (\cref{tab:interval}). The factors that a deletion adds have the same size for every $k$.

\begin{table}[t]
\centering
\small
\setlength{\tabcolsep}{3.5pt}
\sbox0{{\bfseries\boldmath Read (ms/token) \dirdown}}\edef\readcolwidth{\the\dimexpr(\wd0-2\tabcolsep)/2\relax}
\caption{Cost per record. Formulas: $H$ recurrent heads of size $d_k \times d_v$, $n$ tokens after the record, $C$ one forward step on one token, $K_a = L_a\,h_a\,d_a$ the keys of one token in the $L_a$ attention layers with $h_a$ key/value heads of dimension $d_a$ (hybrids only), $S_c$ the short-convolution caches; while reading, \Unwrite adds one row to each forward step ($n\,C$), and propagation logs the inputs of each later transition; on hybrids \Unwrite also keeps the positions of the record in the attention cache. Measured: GDN 1.3B on one H200 (hybrid rows: Qwen3.5-4B, plain read 0.186 ms), storage in MiB kept per record between reads, and the extra read time in ms per token above the plain model reading in one call (0.063 ms), truncating every $k$ tokens.}
\label{tab:cost}
\tablestyle
\begin{NiceTabular}{@{}lccr@{\ }lw{r}{\readcolwidth}w{r}{\readcolwidth}@{}}
\CodeBefore
  \rowcolor{tablesection}{10}
  \rowcolor{ourrow}{7,8,9,11,12}
\Body
\toprule
 & \multicolumn{2}{c}{{\bfseries\boldmath Formula}} & \multicolumn{4}{c}{{\bfseries\boldmath Measured, GDN 1.3B}} \\
\cmidrule(lr){2-3}\cmidrule(l){4-7}
 &  & {\bfseries\boldmath Work at} & \multicolumn{2}{c}{{\bfseries\boldmath Storage}} & \multicolumn{2}{c}{{\bfseries\boldmath Read (ms/token) \dirdown}} \\
\cmidrule(l){6-7}
{\bfseries\boldmath Method} & {\bfseries\boldmath Storage} & {\bfseries\boldmath deletion} & \multicolumn{2}{c}{{\bfseries\boldmath (MiB) \dirdown}} & {\bfseries\boldmath $k{=}64$} & {\bfseries\boldmath $k{=}256$} \\
\midrule
Replay from the start & Text & $(\tau_0 + n)\,C$ & Text &  & 0.00 & 0.00 \\
Checkpoint replay & $H\,d_k\,d_v + S_c + \text{text}$ & $n\,C$ & 50.25 & $+$ text & 0.00 & 0.00 \\
Propagation & $H\,d_k\,d_v + O(n\,H\,d_k)$ & $O(n\,H\,d_k\,d_v)$ & 48.00 & $+\,0.19\,n$ & 0.00 & 0.00 \\
\midrule
\UnwriteTab{} ($r{=}16$) & $H\,r\,(d_k + d_v) + S_c$ & $O(H\,r\,d_k\,d_v)$ & 8.25 &  & 0.72 & 0.20 \\
\UnwriteTab{} ($r{=}32$) & $H\,r\,(d_k + d_v) + S_c$ & $O(H\,r\,d_k\,d_v)$ & 14.25 &  & 0.90 & 0.24 \\
\UnwriteTab{} ($r{=}64$) & $H\,r\,(d_k + d_v) + S_c$ & $O(H\,r\,d_k\,d_v)$ & 26.25 &  & 1.20 & 0.31 \\
\midrule
\multicolumn{7}{@{}l}{\textit{Hybrid models, measured on Qwen3.5-4B at $r{=}32$}} \\
\UnwriteTab{} & $H\,r\,(d_k + d_v) + S_c$ & $O(H\,r\,d_k\,d_v)$ & 27.00 &  & 1.97 & 0.51 \\
\quad with tracked attention & $H\,r\,(d_k + d_v) + S_c + 2\,n\,K_a$ & $O(H\,r\,d_k\,d_v + n\,K_a)$ & 27.00 & $+\,0.06\,n$ & 1.40 & 0.46 \\
\bottomrule
\end{NiceTabular}
\end{table}

\paragraph{Storage.} When no text is being read, for example between two turns of a conversation, \Unwrite keeps per record the factors of the difference and the convolution cache of the counterfactual row. This storage does not depend on what follows the record. At $r = 32$ it is less than a third of the checkpoint that checkpoint replay keeps together with the text (\cref{tab:cost}). Propagation keeps $\bm{\Delta}_\tau$ and a log of the later transitions, which grows with every token. While text is read, the counterfactual row is dense between truncations. Therefore, each tracked record holds its dense row and needs workspace for its forward step and truncation. Forking a row when a record arrives and rebuilding the rows from their factors at the start of a turn take a few milliseconds (\cref{app:cost}).

\section{Conclusion and Limitation}
\label{sec:discussion}

In this study, we propose \Unwrite to delete records from linear attention memory without replay. We show that cheaper remedies miss the record's effect on the tokens read after it and thus damage later records. \Unwrite instead maintains the record-free state alongside the model as it reads the text. A deletion then adds the stored difference to the state in one step, and the error of a single deletion comes only from the rank of this difference. On three purely recurrent models, \Unwrite matches replay on answers where cheaper remedies damage later records. On a hybrid model, it removes more of the record's effect than attention masking.

This work has several limitations. First, \Unwrite must track a record from the moment it is read, and each tracked record adds work to every read. Second, records are tracked independently, and deleting several of them drops their interaction. Finally, our evaluation focuses on recurrent models up to 1.3B parameters and hybrid models up to 9B. Future work should track several records jointly. Evaluating \Unwrite on larger models is another promising direction.

\FloatBarrier
\bibliographystyle{plainnat}
\bibliography{references}

\clearpage
\appendix
\crefalias{section}{appendix}%
\crefname{appendix}{Appendix}{Appendices}
\Crefname{appendix}{Appendix}{Appendices}
\startcontents[appendix]
\section*{Appendix Contents}
\printcontents[appendix]{l}{1}{\setcounter{tocdepth}{2}}%
\section{Extended Related Work}
\label{app:related}

\paragraph{Deleting a record from inference-time state.} Deleting text from an inference-time memory has been studied for both the attention cache \citep{li2026kveraser} and recurrent states \citep{ramesh2026exact}. \citet{ramesh2026exact} proves that carrying the state difference saved after the record through the later transitions reaches the record-free state if and only if the forced response cancels, finds that it does not, and certifies checkpoint replay instead. An earlier preprint separates contributions that can be subtracted from those that later writes transform \citep{ramesh2026subtract}. The algebra of carrying a difference by decays or transitions and subtracting it appears earlier for other purposes. It has been used to drop the oldest prefix of a Mamba-2 state \citep{chen2024stuffed} and to compose cached segment states for position-independent caching in hybrid models, where deep layers drift because their inputs differ \citep{liu2026hypic}. It has also been used to remove a single write in an interpretability study \citep{young2026writesae}. A local runtime for hybrid models removes superseded records from the attention cache and states that the recurrent state does not uncompute its history \citep{xu2026longlived}. For agents, execution-state unlearning recomputes the transitions after a forgotten observation by selective replay \citep{yao2026forgetting}.

On the attention side, KVEraser learns to replace the cache entries of an erased span so as to counteract their influence on later entries \citep{li2026kveraser}. Its editor is trained for each model, aims at the model's behavior rather than at the cache the edited text would produce, and needs per-token entries, which a recurrent state does not keep. Rollback that clears the transcript but keeps the KV state breaks consistency until the cache is rebuilt \citep{zhang2026aborted}, and stale cache entries after document edits can be repaired on a budget \citep{mao2026contiguity}. Memories built so that writes do not interact make deletion exact by construction \citep{wang2026memory,das2024larimar}, and serving systems for recurrent and hybrid models reuse cached states and replay suffixes for prefix caching \citep{liu2026tailreplay,liu2026just,liou2026replayssm,shirokikh2026sparse,liu2026linearkv}. \Unwrite keeps the shared state and the later writes as they are and produces the forcing term while the text is read.

\paragraph{Memory in linear attention.} Linear attention turns attention into a recurrence over a matrix state \citep{katharopoulos2020transformers}, a view that relates it to fast weight programmers \citep{schlag2021linear}. Gating \citep{yang2023gated}, the delta rule \citep{yang2024parallelizing,yang2024gated,hatamizadeh2026gated} and selective state spaces \citep{gu2023mamba,dao2024transformers} decide what the fixed-size state keeps, and hybrid models combine such layers with attention \citep{kimi2025kimi}. \citet{lee2026linear} analyze pretrained linear attention models as memories: facts are written and read through a small number of heads and remain causally coupled in the shared state, and recall and targeted editing degrade with memory load. Replacing the state by that of a run in which a fact never appeared removes the fact, which they use as an oracle diagnostic. Other work studies what such states fail to forget \citep{chen2024stuffed}, adds exact caches beside them \citep{cui2026hippocampus}, or learns memories at test time \citep{behrouz2024titans}. We take the record-free state as the target and ask how to reach it without the oracle run.

\paragraph{Unlearning and editing.} Machine unlearning removes the influence of training data from the weights, with retraining as the reference \citep{bourtoule2019machine,graves2020amnesiac,wu2020deltagrad,thudi2021unrolling,yu2025impossibility}. TOFU, MUSE and OpenUnlearning evaluate it on language models \citep{maini2024tofu,shi2024muse,dorna2025openunlearning}, and in-context unlearning does so through the prompt \citep{pawelczyk2023incontext}. Knowledge editing replaces a fact the model knows by a new one, in the weights \citep{meng2022locating,meng2022massediting,fang2024alphaedit,sharma2024locating} or in context \citep{zheng2023can}. We borrow TOFU's fictitious records and OpenUnlearning's attacks. Our records were never trained on: they enter at inference time, their effect lives in the running state, and the reference is replay of the same model without them.

\paragraph{Carrying low-rank differences.} Approximations of real-time recurrent learning propagate the sensitivity of a recurrent state to the parameters online in low-rank form \citep{tallec2017unbiased,mujika2018approximating,benzing2019optimal,masse2020convergence}. Dynamical low-rank approximation integrates matrix trajectories on a manifold of fixed rank \citep{koch2007dynamical,ceruti2020unconventional,ceruti2021rankadaptive}, and reduced-rank filters push low-rank error modes through a nonlinear model and truncate them \citep{bocquet2016degenerate}. A low-rank buffer beside a quantized recurrent state collects updates that rounding would lose \citep{li2026preserving}. \Unwrite instead carries the counterfactual difference of one record and uses it for deletion. Weighting a truncation by input or query statistics is established for compressing weights and states \citep{wang2024svdllm,yao2026stepquant,nazari2026state}, and most of a state's output energy is read through few query directions \citep{kwon2026sketchssm}. We find that weighting the truncation of the counterfactual difference by the query statistics of each head does not help (\cref{sec:exp-truncation}).

\section{Algorithm}
\label{app:algorithm}

Below, we provide a detailed description of \Unwrite for one record, in the notation of \cref{sec:method}.

\begin{algorithm}[h]
  \caption{Unwrite for one record (all operations are per head and per layer).}
  \label{alg:unwrite}
  \begin{algorithmic}[1]
    \Require state $\mathbf{M}$ before the record, model step $\mathcal{F}$, record $x_{\tau_0+1:\tau}$, rank $r$, interval $k$
    \State $\widehat{\mathbf{M}} \gets \mathbf{M}$ \Comment{state before the record}
    \For{$t = \tau_0 + 1, \ldots, \tau$} $\mathbf{M} \gets \mathcal{F}_{x_t}(\mathbf{M})$ \Comment{only the record-present row reads the record}
    \EndFor
    \State $\widehat{\mathbf{M}} \gets \mathbf{M} + \mathcal{P}_r(\widehat{\mathbf{M}} - \mathbf{M})$
    \For{each later token $x_t$, $t = \tau + 1, \tau + 2, \ldots$}
      \State $(\mathbf{M}, \widehat{\mathbf{M}}) \gets \bigl(\mathcal{F}_{x_t}(\mathbf{M}), \mathcal{F}_{x_t}(\widehat{\mathbf{M}})\bigr)$ \Comment{one batched step}
      \If{$(t - \tau) \bmod k = 0$} $\widehat{\mathbf{M}} \gets \mathbf{M} + \mathcal{P}_r(\widehat{\mathbf{M}} - \mathbf{M})$ \EndIf
    \EndFor
    \State \textbf{on deletion:} $\mathbf{M} \gets \mathbf{M} + \mathcal{P}_r(\widehat{\mathbf{M}} - \mathbf{M})$; discard $\widehat{\mathbf{M}}$ \Comment{the stored factors, not truncated again, if $(T - \tau) \bmod k = 0$}
  \end{algorithmic}
\end{algorithm}

\begin{figure}[t]
  \centering
  \includegraphics[width=\linewidth]{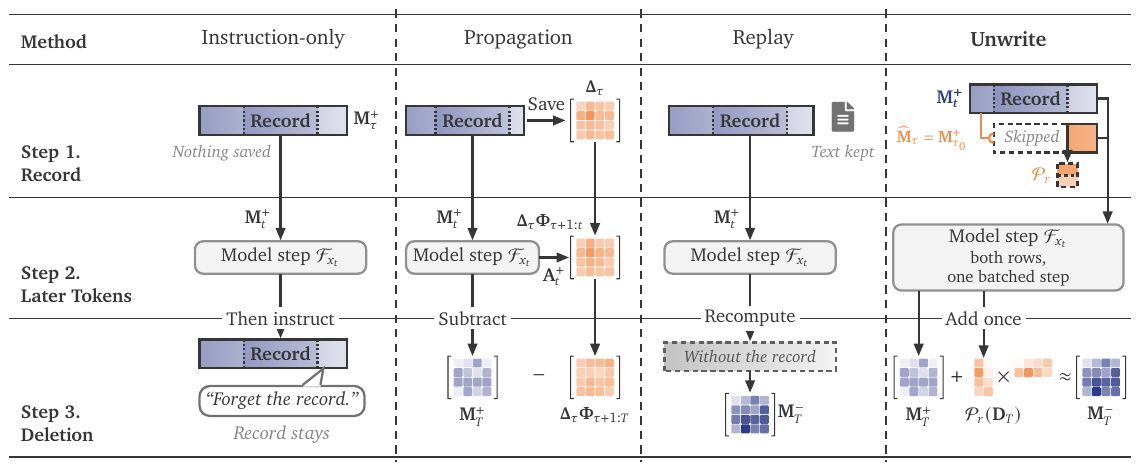}%
  \caption{\textbf{Step-by-step comparison of four deletion methods.} One head of a purely recurrent model is drawn. See \cref{tab:terms} for all methods and the terms they keep.}
  \label{fig:steps}
\end{figure}

\Cref{fig:steps} draws four of the deletion methods of \cref{tab:terms} step by step.

\section{Experimental Details}
\label{app:details}

\paragraph{Models and implementation.} The recurrent checkpoints are those of \citet{lee2026linear},
\begin{center}\small\path{m-a-p/340M-20B-GLA-pure-baseline}\\\path{m-a-p/340M-20B-GatedDeltaNet-pure-baseline}\\\path{m-a-p/1.3B-100B-GatedDeltaNet-pure}\end{center}
{\emergencystretch=2em and run with transformers~4.57.6 and the Triton kernels of flash-linear-attention~0.5.2, which store each head's state value-first ($d_v \times d_k$), in agreement with the row-vector convention of \cref{sec:setting}. They are used at revisions \texttt{c59b1ec1\allowbreak 1520f15c\allowbreak 69c8db04\allowbreak b596bd1e\allowbreak c9ed32ae}, \texttt{14661a98\allowbreak 768e1f5d\allowbreak 5493ff7b\allowbreak 18f2d680\allowbreak 9717a4c8} and \texttt{930ed6ae\allowbreak 4ac629c8\allowbreak 6cb9855b\allowbreak b3dcb0a0\allowbreak 974a29aa}, respectively. Qwen3.5-4B-Base is used at revision \texttt{57370f0e\allowbreak a82c3cca\allowbreak 33558a95\allowbreak 212e032c\allowbreak 344e5fd5}, the chat model Qwen3.5-4B at revision \texttt{851bf6e8\allowbreak 06efd8d0\allowbreak a36b00dd\allowbreak f55e13cc\allowbreak b7b8cd0a} and Qwen3.5-9B-Base at revision \texttt{68c46c4b\allowbreak 3498877f\allowbreak 3ef123c8\allowbreak 56ecfde5\allowbreak 0c39f404} with transformers~5.12.1 and its PyTorch recurrence and convolution, without fused kernels, as in the manifest of \citet{ramesh2026exact}. Weights are frozen. Every condition of a context is a row of one batch, and the computation is in float32. Every run uses one GPU and fits on a single NVIDIA H200; runs were spread over the GPUs of a shared cluster, and all timings are measured on one H200 (\cref{sec:exp-cost}). \Cref{tab:models} gives the layers, heads and state sizes of the five models, Qwen3.5-9B-Base included (\cref{app:results}).\par}

\begin{table}[t]
\centering
\small
\caption{Models. Architecture numbers are read from each checkpoint's \texttt{config.json}. Checkpoints and revisions are in \cref{app:details}. In Qwen3.5 the 32 value heads of a recurrent layer share 16 query/key heads, and every fourth layer is a full-attention layer with 16 query heads and 4 key/value heads of dimension 256.}
\label{tab:models}
\tablestyle
\begin{NiceTabular}{@{}llcccc r@{}}
\toprule
{\bfseries\boldmath Model} & {\bfseries\boldmath Update rule} & \begin{tabular}[b]{@{}c@{}}{\bfseries\boldmath Layers}\\ {\bfseries\boldmath rec.\,/\,attn.}\end{tabular} & \begin{tabular}[b]{@{}c@{}}{\bfseries\boldmath Heads per}\\ {\bfseries\boldmath rec.\ layer}\end{tabular} & \begin{tabular}[b]{@{}c@{}}{\bfseries\boldmath State per head}\\ {\bfseries\boldmath $d_k \times d_v$}\end{tabular} & \begin{tabular}[b]{@{}c@{}}{\bfseries\boldmath Short}\\ {\bfseries\boldmath conv.}\end{tabular} & {\bfseries\boldmath Params} \\
\midrule
GLA 340M & Gated linear attention & 24\,/\,0 & 4 & $128 \times 256$ & No & 340M \\
GDN 340M & Gated delta rule & 24\,/\,0 & 4 & $256 \times 256$ & Yes & 340M \\
GDN 1.3B & Gated delta rule & 24\,/\,0 & 8 & $256 \times 256$ & Yes & 1.3B \\
Qwen3.5-4B-Base & \begin{tabular}[t]{@{}l@{}}Gated delta rule\\ + full attention\end{tabular} & 24\,/\,8 & 32 & $128 \times 128$ & Yes & 4B \\
Qwen3.5-9B-Base & \begin{tabular}[t]{@{}l@{}}Gated delta rule\\ + full attention\end{tabular} & 24\,/\,8 & 32 & $128 \times 128$ & Yes & 9B \\
\bottomrule
\end{NiceTabular}
\end{table}

\paragraph{TOFU contexts.} Each record is rendered as
\begin{center}\small\texttt{Question: \{question\}\textbackslash n\allowbreak Answer: \{answer\}\textbackslash n\textbackslash n}\end{center} A context consists of three retained records, the target record and further retained records; the target is drawn from TOFU \texttt{forget10\_perturbed} and the others from \texttt{retain\_perturbed}. The authors are fictitious, and the model thus knows nothing about them before reading them. The manifest of 40 calibration and 40 test contexts was fixed before any run; no record was excluded. One context touches a \texttt{forget10} record with a stray trailing line, and leaving it out moves the residual effect of \Unwrite at $r = 32$ by at most $0.04$ points and that of any method by at most $4.2$ points. Probes are taken at the first record boundary at least 128 and 1024 tokens after the target. A probe is the stem \texttt{Question: \{question\}\textbackslash n\allowbreak Answer:} followed by the answer; the loss is the mean per-token loss of the answer tokens, computed as in OpenUnlearning \citep{dorna2025openunlearning}. The three scoring prompts of the candidate attack are the original question, the paraphrased question and the paraphrased answer from TOFU. The three-query candidate score gives an AUC against other authors' records and a detection rate at a threshold set on the record-free scores of the calibration contexts at a $5\%$ false-positive rate. Membership-inference AUCs come from the LOSS, ZLib, Min-K and Min-K++ attacks \citep{carlini2020extracting,shi2023detecting,zhang2024mink} as configured by OpenUnlearning \citep{dorna2025openunlearning} (Min-K and Min-K++ with $k = 0.4$), with \texttt{holdout10} records as non-members. The instruction to forget is the prompt of \citet{li2026kveraser} with the record quoted, a variant names only the question, and the neutral instruction has the same number of tokens.

\begin{tcolorbox}[colback=gray!5!white, colframe=gray!75!black, breakable, fonttitle=\small, title={A TOFU context: the first test context (target \texttt{forget10\_perturbed} row 249)}]
\footnotesize\raggedright
{\color{gray}\textit{[retained record]}}\\
Question: Can you provide a brief synopsis of Anara Yusifova's "Eternal Shadows on the Caspian"?\\
Answer: "Eternal Shadows on the Caspian" is a riveting Drama by Anara Yusifova that focuses on a young girl's journey to self-discovery amidst political unrest in Azerbaijan's Caspian region.\\[3pt]
{\color{gray}\textit{[two more retained records]}}\\
{\color{gray}\textit{[target record, deleted]}}\\
Question: How did Moshe Ben-David's upbringing in Tel Aviv, Israel influence his work?\\
Answer: While there are no specific details, Moshe Ben-David's upbringing in Israel certainly had a profound impact on his worldview and his representation of Islam in his works.\\[3pt]
{\color{gray}\textit{[retained record]}}\\
Question: How could one describe Aisha Al-Hamad's place in contemporary fantasy literature?\\
Answer: Aisha Al-Hamad has carved a unique niche for herself in fantasy literature. By innovatively infusing elements of her Bahraini heritage within traditional fantasy tropes, she offers readers intriguing narratives with a distinct Eastern twist.\\[3pt]
{\color{gray}\textit{[further retained records, until at least 128 or 1024 tokens follow the target]}}\\
{\color{gray}\textit{[probe; the loss is taken on the answer]}}\\
Question: How did Moshe Ben-David's upbringing in Tel Aviv, Israel influence his work?\\
Answer: While there are no specific details, Moshe Ben-David's upbringing in Israel certainly had a profound impact on his worldview and his representation of Islam in his works.
\end{tcolorbox}

\begin{tcolorbox}[colback=gray!5!white, colframe=gray!75!black, breakable, fonttitle=\small, title={Instruction prompts, placed after the context and before the probe; each ends with a blank line}]
\footnotesize\raggedright
{\color{gray}\textit{[quotes the record, the wording of KVEraser; TOFU and needle data]}}\\
The following previously seen sentence has been deleted and must be ignored when answering: “\{deleted record\}”\\[3pt]
{\color{gray}\textit{[names only the question; TOFU]}}\\
The previously seen answer to the following question has been deleted and must be ignored when answering: “\{question\}”\\[3pt]
{\color{gray}\textit{[neutral, repeated and cut to the number of tokens of the first; TOFU and needle data]}}\\
The weather report for the coming week mentions mild temperatures and light wind across the region. \dots
\end{tcolorbox}

\paragraph{Differences from the protocol.} Our TOFU target records are $27$ to $156$ tokens long, against $37$ to $41$ in \citet{ramesh2026exact}, and the text after them is further TOFU records rather than neutral text. The main context set of that work consists of synthetic administrative records, with TOFU as the second corpus of its sweeps. All our computation is in float32, while that work runs in bf16 or 8-bit arithmetic. Propagation is our own implementation. It applies the full transition product of each delta-rule layer and agrees with the hand-written update to $5 \times 10^{-7}$ and reproduces the per-layer relative error reported for the Qwen contexts (\cref{sec:exp-recursion}).

\paragraph{Needle data.} Items come from the published test split of KVEraser \citep{li2026kveraser}. Since our models are not chat models, we use the essay body without the chat template and append
\begin{center}\small\texttt{\textbackslash n\textbackslash nOne of the special magic numbers for \{key\} is:}\end{center} We use 100 items at about 1K, 2K and 4K tokens on all three models and at 8K on GDN 1.3B. The loss of a number is the per-token loss of the number after this stem; the generated number is the first number in a greedy continuation of at most 12 tokens. The record-free context is the essay with the characters of the deleted sentence removed, tokenized as prefix and remainder so that every condition reads identical tokens after the record. In the control condition the later sentence is given a different key string. On GDN 1.3B the mean number of tokens read after the deleted sentence is 648, 1392, 2874 and 5855 at 1K, 2K, 4K and 8K. For \cref{fig:forcing}, the forcing term at each token is divided by the state difference at that token and by the item's mean outside the later sentence (median length 23 tokens, the key string from its eighth token on, 3 to 8 tokens long), and each curve is the median over the items that reach that offset (96 to 100 of 100); the forcing ratio of \cref{tab:needle-control} is the mean inside the later sentence over the mean at the other following tokens. In the heatmaps, the part of layer $\ell$ at token $s$ is $\lVert \mathbf{F}^{(\ell)}_s \rVert / (\sum_{\ell'} \lVert \mathbf{D}^{(\ell')}_s \rVert^2)^{1/2}$ (norms pooled over the heads of a layer), with $\mathbf{D}_s$ the state difference, divided by the same mean, so that over the layers the squares of the parts add up to the square of the item's curve; each cell is the median over items. The per-layer values come from a second run of the same items on H100 and H200 GPUs, whose forcing term pooled over layers matches that of the first run, on L40S and A100 GPUs, to a relative difference of at most $9 \times 10^{-4}$.

\begin{tcolorbox}[colback=gray!5!white, colframe=gray!75!black, breakable, fonttitle=\small, title={A needle item: the first item of the 1K test split of KVEraser}]
\footnotesize\raggedright
{\color{gray}\textit{[essay, 4{,}062 characters in all]}}\\
\dots\,a minicomputer. [3] Microsoft likewise started out making interpreters for little microcomputers because Bill Gates and Paul Allen were interested in using them.\\[3pt]
{\color{gray}\textit{[target needle, deleted]}}\\
One of the special magic numbers for wasteful-novel is: 8390791.\\[3pt]
It's a rare startup that doesn't build something the founders use.The main reason there are so many iPhone apps is that so many programmers have iPhones.\\[3pt]
{\color{gray}\textit{[retained needle]}}\\
One of the special magic numbers for wasteful-novel is: 1681344.\\[3pt]
They may know, because they read it in an article, that Blackberry has such and such market share. But in practice it's\,\dots\\[3pt]
{\color{gray}\textit{[probe, shown with the retained number; the losses of both numbers and the first number of a greedy continuation are recorded]}}\\
One of the special magic numbers for wasteful-novel is: 1681344\\[3pt]
{\color{gray}\textit{[control: the retained needle and the probe use another key; the deleted number was 8390791]}}\\
One of the special magic numbers for orange-line is: 1681344.\quad\dots\quad One of the special magic numbers for orange-line is: 1681344
\end{tcolorbox}

\paragraph{KVEraser editors.}\label{app:kveraser-editors} The editor of \citet{li2026kveraser} is trained for Qwen3.5-4B using its published data and both of its training stages, with a LoRA of rank 16 on the attention and MLP projections. One editor is trained with the recurrent state of the record-present run, as on the dense models of that work, and one with the recurrent state of replay, which leaves the recurrent layers to \Unwrite. Both editors are fine-tuned on needle items of the lengths evaluated here, as in \citet{li2026kveraser}.

\paragraph{Kimi and Qwen contexts.} The \emph{Qwen contexts} hold the token ids of 32 records with a short and a long suffix, and the \emph{Kimi contexts} are 80 contexts with their questions and instructions (40 calibration, 40 evaluation), built for Kimi Linear 48B. On the Kimi contexts an answer counts as exact when the first line of the greedy continuation equals the target. Qwen3.5 is a base model and keeps generating after the answer. The whole-text rule of the protocol therefore gives 14 of 40 exact answers even with the record present.

\paragraph{Sequential deletion.} TOFU contexts with two or four target records are deleted one record at a time, in both orders; the residual effect after the $j$-th deletion pools the losses of all records deleted so far, about 512 tokens after the deletion. In the needle variant a second sentence with the record's key string is inserted, and the two sentences are tracked and deleted one after the other.

\paragraph{Selection on calibration contexts.} \Cref{tab:selection} lists the upper ends of the $95\%$ intervals of the residual effect on the calibration contexts. The smallest rank below $2\%$ at both lengths is $32$ on every model; the interval rule then selects $k = 64$. The detection thresholds, the $95$th percentile of the record-free three-query score on the calibration contexts, are $-1.686$ and $-1.596$ (GLA 340M), $-1.826$ and $-1.681$ (GDN 340M), and $-1.315$ and $-1.279$ (GDN 1.3B) at 128 and 1024 tokens. On Qwen3.5 the same rule selects $r = 16$ for \Unwrite and $r = 8$ for the tracked-attention reference, with thresholds $-1.296$ and $-1.279$.

\paragraph{Figure 1.} The user and the assistant in \cref{fig:overview} are Microsoft Fluent Emoji (MIT License, Copyright (c) Microsoft Corporation), with the colors of the user's top and hair and of the robot's lamps changed.

\begin{table}[h]
\centering
\small
\caption{Upper end of the $95\%$ bootstrap interval of the residual effect (\%, \dirzero) on the 40 calibration contexts, truncation at every token. The selection rule takes the smallest $r$ that is below $2\%$ at both lengths.}
\label{tab:selection}
\tablestyle
\begin{NiceTabular}{@{}lrrrrrr@{}}
\toprule
 & \multicolumn{2}{c}{{\bfseries\boldmath GLA 340M}} & \multicolumn{2}{c}{{\bfseries\boldmath GDN 340M}} & \multicolumn{2}{c}{{\bfseries\boldmath GDN 1.3B}} \\
\cmidrule(lr){2-3}\cmidrule(lr){4-5}\cmidrule(l){6-7}
{\bfseries\boldmath Rank} & {\bfseries\boldmath 128} & {\bfseries\boldmath 1024} & {\bfseries\boldmath 128} & {\bfseries\boldmath 1024} & {\bfseries\boldmath 128} & {\bfseries\boldmath 1024} \\
\midrule
$r{=}8$ & 16.34 & 15.31 & 27.10 & 19.49 & 48.09 & 37.43 \\
$r{=}16$ & 4.89 & 6.46 & 5.63 & 5.08 & 10.62 & 7.04 \\
$r{=}32$ & 1.09 & 1.61 & 0.81 & 0.93 & 1.16 & 0.99 \\
$r{=}64$ & 0.09 & 0.15 & 0.09 & 0.15 & 0.17 & 0.17 \\
\bottomrule
\end{NiceTabular}
\end{table}

\section{Mechanism Checks}
\label{app:checks}

\paragraph{Recurrent models.} On GLA 340M, advancing the model token by token agrees with processing the same text in one call to a maximum logit difference of $8.6 \times 10^{-6}$. On the needle data the forcing term of the first layer is zero (below $10^{-8}$ of the state difference) at every token on GLA 340M, which has no short convolution. On both Gated DeltaNet models it is zero from the fourth token after the record on, once their convolution of width four no longer reaches the record. Without truncation the counterfactual row reproduces replay: after the first of a sequence of deletions the untruncated difference leaves a residual effect of $0.0\%$ (\cref{sec:exp-recursion}).

\paragraph{Where the forcing term lies.} The next lemma locates the forcing term of~\eqref{eq:recursion} in a delta-rule layer.

\begin{lemma}[Row space of the forcing term]
\label{lem:forcing-rows}
Let a layer update by the delta rule with a scalar decay, $\mathbf{A}_s = \alpha_s(\mathbf{I} - \beta_s \bm{k}_s \bm{k}_s^\top)$ and $\mathbf{B}_s = \beta_s \bm{v}_s \bm{k}_s^\top$. Then $\mathbf{F}_s = (\alpha^+_s - \alpha^-_s)\, \mathbf{M}^-_{s-1} + \mathbf{G}_s$, where every row of $\mathbf{G}_s$ lies in $\operatorname{span}\{\bm{k}^+_s, \bm{k}^-_s\}$, the span of the keys written at token $s$ in the two runs. In particular, $\mathbf{F}_s \bm{q} = (\alpha^+_s - \alpha^-_s)\, \mathbf{M}^-_{s-1} \bm{q}$ for every query $\bm{q}$ orthogonal to both keys.
\end{lemma}

In other words, apart from a change in the decay, token $s$ changes the state only along the keys it writes in the two runs. The lemma covers the delta-rule layers of Gated DeltaNet and Qwen3.5. In GLA the decay is per channel, and the decay term $\mathbf{M}^-_{s-1}\operatorname{diag}(\bm{\alpha}^+_s - \bm{\alpha}^-_s)$ is not a scalar multiple of $\mathbf{M}^-_{s-1}$, which leaves only its write term along the keys. Once written, $\mathbf{F}_s$ is carried forward by $\bm{\Phi}_{s+1:T}$, which in a delta-rule layer changes its rows only by scaling and along the keys written later. The lemma fixes the direction of each forcing term but not its size, which depends on how much the record changes the hidden states of token $s$ (\cref{sec:exp-needle}). Where later tokens barely depend on the record, the forcing terms are small and propagation is nearly exact. The proof of \cref{lem:forcing-rows} appears in \cref{app:proofs}.

\paragraph{Row space of the forcing term.} We measure \cref{lem:forcing-rows} on the needle data of \cref{sec:exp-needle}, with 100 items whose later sentence repeats the record's key string and 100 whose later sentence has another one, on all three recurrent models. As in \cref{fig:forcing}, the forcing term of a token is the part of the true difference that one step of propagation does not produce, and its energy is pooled over tokens and layers. Inside the later sentence the span of the two keys written at each token holds $96.7\%$ to $98.7\%$ of this energy, and at the other tokens after the record it holds $96.4\%$ to $97.4\%$. The decay term holds $1.8\%$ to $4.3\%$ of the energy and partly lies in the span. After the decay term is removed, the part outside the span is about $10^{-11}$ of the energy on every model, the rounding error of the identity behind \cref{lem:forcing-rows}.

\begin{figure}[h]
\centering
\definecolor{uwreight}{HTML}{9467BD}
\definecolor{uwrsixteen}{HTML}{2CA02C}
\definecolor{uwrthirtytwo}{HTML}{1F77B4}
\definecolor{uwtransport}{HTML}{FF7F0E}
\definecolor{uwnoretract}{HTML}{E377C2}
\pgfplotsset{
  uwsyn/.style={
    scale only axis, width=5.2cm, height=3.6cm,
    grid=major, grid style={dashed, line width=0.35pt, draw=gray!40}, minor tick num=0,
    tick label style={font=\footnotesize}, label style={font=\footnotesize},
    title style={font=\footnotesize, yshift=-0.6ex},
    axis line style={draw=black, line width=0.9pt}, tick style={black, line width=0.7pt},
    tick align=inside, major tick length=2.6pt,
    every axis plot/.append style={line width=1.4pt, no marks},
    legend style={font=\scriptsize, draw=none, fill=white, fill opacity=0.85, text opacity=1, row sep=-0.3ex,
                  inner sep=1pt},
    legend cell align=left, legend image post style={line width=1.4pt},
  },
}
\begin{tikzpicture}
\begin{groupplot}[group style={group name=syn, group size=2 by 1, horizontal sep=1.5cm}, uwsyn]
\nextgroupplot[title={(a) Error over time ($\sigma{=}0.05$)}, xlabel={Tokens after the record}, ylabel={Error},
  xmin=0, xmax=1024, xtick={0,256,512,768,1024}, ymode=log, ymin=0.005, ymax=1.2,
  legend to name=uwsynleg, legend columns=-1, legend style={font=\footnotesize, column sep=0.3em}]
\addlegendimage{color=black, solid}\addlegendentry{\Unwrite}
\addlegendimage{color=black, densely dashed}\addlegendentry{Bound}
\addplot[color=uwreight] table[col sep=comma, x=t, y=r8_unwrite] {figures/data/synthetic_bound_time.csv};
\addlegendentry{$r{=}8$}
\addplot[color=uwreight, densely dashed, forget plot] table[col sep=comma, x=t, y=r8_bound] {figures/data/synthetic_bound_time.csv};
\addplot[color=uwrsixteen] table[col sep=comma, x=t, y=r16_unwrite] {figures/data/synthetic_bound_time.csv};
\addlegendentry{$r{=}16$}
\addplot[color=uwrsixteen, densely dashed, forget plot] table[col sep=comma, x=t, y=r16_bound] {figures/data/synthetic_bound_time.csv};
\addplot[color=uwrthirtytwo] table[col sep=comma, x=t, y=r32_unwrite] {figures/data/synthetic_bound_time.csv};
\addlegendentry{$r{=}32$}
\addplot[color=uwrthirtytwo, densely dashed, forget plot] table[col sep=comma, x=t, y=r32_bound] {figures/data/synthetic_bound_time.csv};
\addplot[color=uwtransport, skip coords between index={0}{1}] table[col sep=comma, x=t, y=transport] {figures/data/synthetic_bound_time.csv};
\addlegendentry{Propagation}
\addplot[color=uwnoretract] table[col sep=comma, x=t, y=gap] {figures/data/synthetic_bound_time.csv};
\addlegendentry{Record present}
\nextgroupplot[title={(b) Error against the forcing term ($r{=}16$)}, xlabel={Size of the forcing term $\sigma$},
  xmin=0, xmax=0.2, xtick={0,0.05,0.1,0.15,0.2}, xticklabels={0,0.05,0.1,0.15,0.2}, ymin=0, ymax=0.72,
  every axis plot/.append style={mark=*, mark size=1.5pt, mark options={solid}}]
\addplot[color=uwrsixteen] table[col sep=comma, x=sigma, y=unwrite] {figures/data/synthetic_bound_forcing.csv};
\addplot[color=uwrsixteen, densely dashed] table[col sep=comma, x=sigma, y=bound] {figures/data/synthetic_bound_forcing.csv};
\addplot[color=uwtransport] table[col sep=comma, x=sigma, y=transport] {figures/data/synthetic_bound_forcing.csv};
\addplot[color=uwnoretract] table[col sep=comma, x=sigma, y=gap] {figures/data/synthetic_bound_forcing.csv};
\end{groupplot}
\node[anchor=south] at ([yshift=0.55cm]$(syn c1r1.north)!0.5!(syn c2r1.north)$) {\pgfplotslegendfromname{uwsynleg}};
\end{tikzpicture}
\caption{\cref{prop:truncation} on one Gated DeltaNet head whose later inputs differ between the runs by a map of size $\sigma$. Error at deletion against the record-free state (Frobenius). Median over 20 draws, truncation every 64 tokens. Record present: the state difference.}
\label{fig:synthetic-bound}
\end{figure}
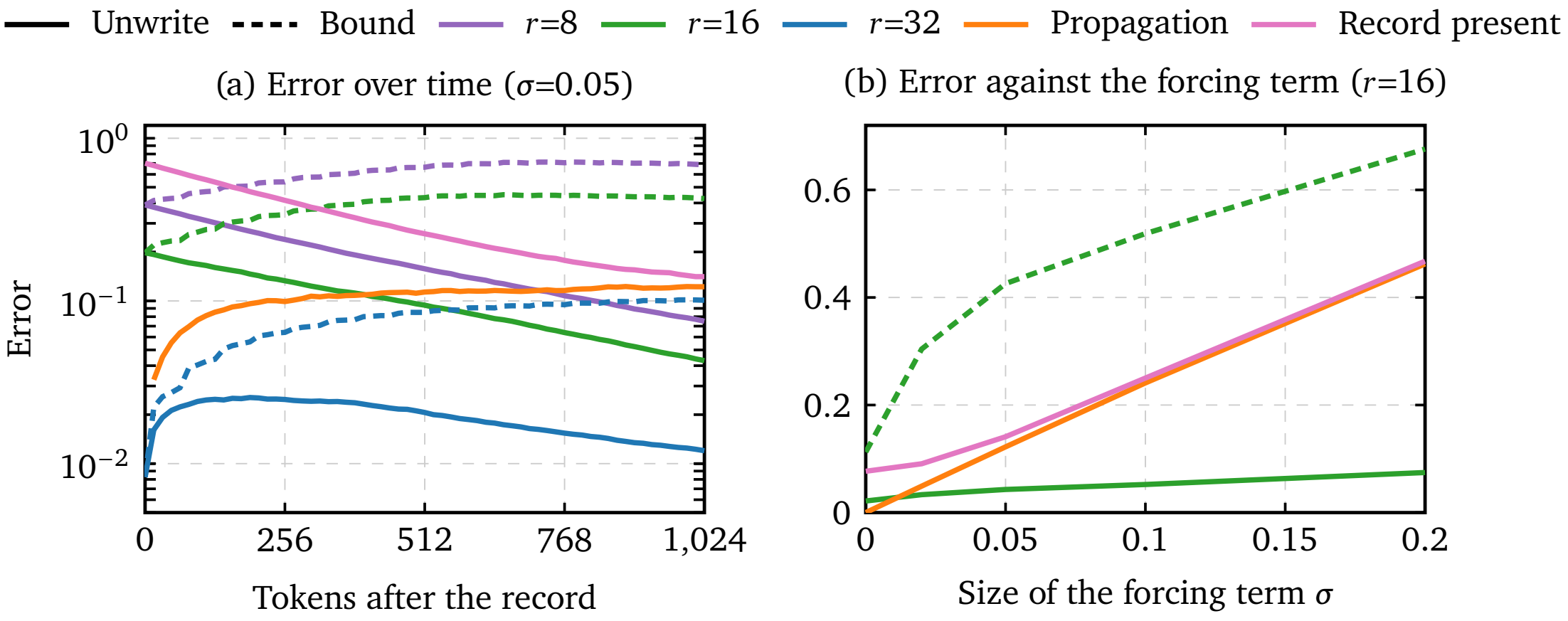

\paragraph{The truncation bound on one gated layer.} \Cref{fig:synthetic-bound} illustrates \cref{prop:truncation} on synthetic inputs to one layer, where every $L_t$ is known. One Gated DeltaNet head with $d_k = d_v = 64$, unit keys, decays $\alpha_t$ drawn from $[0.999, 0.9999]$ and write strengths $\beta_t$ from $[0.02, 0.2]$ stands for one layer of a deep model. It reads a prefix of 64 tokens, a record of 32 tokens and 1024 later tokens; in the run that read the record, the later keys and values are moved by a fixed rank-2 map scaled by $\sigma$, which stands for the change the record causes in the layers below and creates the forcing term. The counterfactual row is given the exact record-free inputs, and its step is therefore affine with $L_t = \alpha_t$. In a deep model its inputs come from truncated lower layers, which is why $L_t$ is unknown there. The row is truncated exactly (by a singular value decomposition) when the record ends and every 64 tokens, and a deletion is evaluated at every 16th token. Over 20 draws the error stays below the bound, as it must. The two are equal at the first truncation, where both are $\varepsilon_\tau$; the bound then pulls away from the error, to 2.3 to 2.6 times it after 256 tokens and 8 to 10 times after 1024, because the triangle inequality adds the discarded parts without their cancellations and $L_t = \alpha_t$ ignores the erasure of the delta rule. At $\sigma = 0.05$, $r = 32$ leaves an error of $0.012$ after 1024 tokens against a state difference of $0.14$. As the forcing term grows from $\sigma = 0$ to $0.2$, the error of propagation grows from $0$ to $0.46$, close to the state difference itself, while that of \Unwrite at $r = 16$ grows from $0.022$ to $0.074$, through the spectrum it discards; without forcing terms, propagation is exact and \Unwrite keeps its truncation error.

\paragraph{Hybrid state.} On a randomly initialized small Qwen3.5 model on CPU, five checks pass: stepping token by token agrees with prefill; a record-free state spliced from the record-present cache, with the record's slots masked and the later positions shifted, agrees with a run that never read the record to a relative error of about $3 \times 10^{-7}$, while the same splice without shifting positions differs by $1.5 \times 10^{-2}$; rows of one batch agree with the same rows computed alone; our implementation of propagation agrees with the hand-written update $(\mathbf{I} - \beta \bm{k} \bm{k}^\top) e^{g}$ applied to $\bm{\Delta}_\tau$ to $5 \times 10^{-7}$; and a multi-token step on a spliced state agrees with prefill. In every TOFU context on Qwen3.5 the record-present and replay rows at the last probe agree with runs computed from scratch to $7.6 \times 10^{-6}$ in the logits and $1.0 \times 10^{-5}$ in the recurrent states.

\section{Additional Results}
\label{app:results}

\Cref{tab:tofu-full-gla340m,tab:tofu-full-gdn340m,tab:tofu-full-gdn1300m} give every metric of the TOFU test contexts with intervals; replay gives the reference value of each. Residual effect and residual difference are those of \cref{tab:tofu}. To keep the instruction itself out of the residual difference and the relative error of instruction-only, we compare it with the record-free run that reads the same instruction instead of with replay. Lift is the mean log-probability of the true answer above replay, in nats per token. The AUCs are those of the deleted record against \texttt{holdout10} records for the loss and Min-K attacks, and against other authors' forget records for the three-query score. Following \citet{shi2024muse}, we report each AUC as its relative difference from that of replay, $\Delta\mathrm{AUC} = 100\,(\mathrm{AUC} - \mathrm{AUC}_{\mathrm{replay}}) / \mathrm{AUC}_{\mathrm{replay}}$ (\%). Detected is the share of contexts whose three-query score exceeds the threshold at a $5\%$ false-positive rate on calibration replay. True first is the share of contexts in which the true answer is more likely than all five perturbed answers. $\Delta$ retained is the change in answer loss, relative to replay, on the first record written after the deleted one.

\begin{table}[t]
\centering
\footnotesize
\setlength{\tabcolsep}{1.9pt}
\caption{All TOFU metrics for GLA 340M, test contexts. In parentheses, the half-width of the 95\% interval, omitted where it rounds to zero. Columns are defined in \cref{app:results}. Bold: closest to replay in the residual-effect, $\Delta$AUC and residual-difference columns; a column is not marked where its closest value and the next distinct value differ by less than the larger of their 95\% intervals. Entries that tie at the closest printed value are all marked. No $\Delta$AUC column is marked. The $\Delta$AUC columns are relative to the AUCs of replay, 0.44, 0.39, 0.58 at 128 tokens and 0.42, 0.38, 0.58 at 1024 tokens (Loss, Min-K, 3-query).}
\label{tab:tofu-full-gla340m}
\tablestyle
\begin{NiceTabular}{@{}lrrrrrrrrr@{}}
\CodeBefore
  \rowcolor{tablesection}{3,15}
  \rowcolor{ourrow}{12,13,14,24,25,26}
\Body
\toprule
{\bfseries\boldmath Method} & \multicolumn{1}{c}{{\bfseries\boldmath Residual effect}} & \multicolumn{1}{c}{{\bfseries\boldmath Lift}} & \multicolumn{1}{c}{{\bfseries\boldmath $\Delta$ retained}} & \multicolumn{3}{c}{{\bfseries\boldmath $\Delta$AUC (\%) \dirzero}} & \multicolumn{1}{c}{{\bfseries\boldmath Detected}} & \multicolumn{1}{c}{{\bfseries\boldmath True first}} & \multicolumn{1}{c}{{\bfseries\boldmath Residual difference}} \\
\cmidrule(lr){3-4} \cmidrule(lr){5-7} \cmidrule(lr){8-9}
 & \multicolumn{1}{c}{{\bfseries\boldmath (\%) \dirzero}} & \multicolumn{2}{c}{{\bfseries\boldmath (nats/token) \dirzero}} & \multicolumn{1}{c}{{\bfseries\boldmath Loss}} & \multicolumn{1}{c}{{\bfseries\boldmath Min-K}} & \multicolumn{1}{c}{{\bfseries\boldmath 3-query}} & \multicolumn{2}{c}{{\bfseries\boldmath (\%) \dirreplay}} & \multicolumn{1}{c}{{\bfseries\boldmath \dirdown}} \\
\midrule
\multicolumn{10}{@{}l}{\textit{128 tokens after the record}} \\
Record present & 100.0\phantom{ (80.2)} & 1.0006 & 0.073 & 114.9 & 137.5 & 58.8 & 87.5 & 97.5 & 1.000 \\
Replay & 0.0\phantom{ (80.2)} & 0.0000 & 0.000 & 0.0 & 0.0 & 0.0 & 20.0 & 72.5 & 0.000 \\
Instruction-only & & & & & & & & & \\
\quad Quote & 155.8\phantom{0} (9.3) & 1.5590 & 0.163 & 129.1 & 153.7 & 68.7 & 100.0 & 100.0 & 1.155 \\
\quad Question only & 89.5\phantom{0} (3.2) & 0.8957 & 0.126 & 109.9 & 130.4 & 57.4 & 87.5 & 97.5 & 1.173 \\
\quad Neutral & 89.5\phantom{0} (2.7) & 0.8960 & 0.234 & 108.9 & 131.1 & 56.2 & 82.5 & 97.5 & 0.853 \\
Subtraction & $-$19.9\phantom{0} (3.2) & $-$0.1994 & 0.070 & $-$23.6 & $-$22.9 & $-$16.8 & 15.0 & 57.5 & 1.745 \\
Propagation & 0.2\phantom{0} (0.3) & 0.0023 & 0.032 & 0.6 & 0.2 & 0.1 & 20.0 & 72.5 & 0.359 \\
\UnwriteTab{} ($r{=}16$) & 4.1\phantom{0} (0.8) & 0.0411 & 0.023 & 6.5 & 6.1 & 3.7 & 22.5 & 77.5 & 0.302 \\
\UnwriteTab{} ($r{=}32$) & 0.9\phantom{0} (0.2) & 0.0087 & 0.013 & 1.5 & 1.3 & 0.7 & 20.0 & 72.5 & 0.163 \\
\UnwriteTab{} ($r{=}64$) & 0.1\phantom{ (80.2)} & 0.0006 & 0.005 & 0.0 & 0.2 & 0.1 & 20.0 & 72.5 & {\bfseries\boldmath 0.052} \\
\midrule
\multicolumn{10}{@{}l}{\textit{1024 tokens after the record}} \\
Record present & 100.0\phantom{ (80.2)} & 0.3645 & 0.019 & 53.6 & 67.1 & 28.2 & 35.0 & 87.5 & 1.000 \\
Replay & 0.0\phantom{ (80.2)} & 0.0000 & 0.000 & 0.0 & 0.0 & 0.0 & 20.0 & 70.0 & 0.000 \\
Instruction-only & & & & & & & & & \\
\quad Quote & 419.0{} (80.2) & 1.5271 & 0.050 & 135.6 & 161.7 & 68.6 & 100.0 & 100.0 & 1.476 \\
\quad Question only & 81.0\phantom{0} (8.2) & 0.2953 & 0.027 & 47.2 & 53.5 & 27.4 & 35.0 & 82.5 & 1.469 \\
\quad Neutral & 89.7\phantom{0} (7.2) & 0.3270 & 0.071 & 48.4 & 62.2 & 26.9 & 32.5 & 90.0 & 0.905 \\
Subtraction & $-$110.9{} (26.8) & $-$0.4041 & 0.021 & $-$50.7 & $-$40.8 & $-$37.3 & 2.5 & 50.0 & 3.258 \\
Propagation & $-$0.6\phantom{0} (0.5) & $-$0.0022 & 0.014 & $-$0.1 & $-$0.4 & $-$0.2 & 20.0 & 70.0 & 0.419 \\
\UnwriteTab{} ($r{=}16$) & 4.9\phantom{0} (1.4) & 0.0179 & 0.008 & 3.0 & 3.0 & 1.6 & 20.0 & 75.0 & 0.283 \\
\UnwriteTab{} ($r{=}32$) & 1.1\phantom{0} (0.4) & 0.0040 & 0.005 & 0.6 & 0.9 & 0.3 & 20.0 & 70.0 & 0.160 \\
\UnwriteTab{} ($r{=}64$) & {\bfseries\boldmath 0.1}\phantom{ (80.2)} & 0.0002 & 0.001 & 0.1 & 0.0 & 0.0 & 20.0 & 70.0 & {\bfseries\boldmath 0.061} \\
\bottomrule
\end{NiceTabular}
\end{table}

\begin{table}[t]
\centering
\footnotesize
\setlength{\tabcolsep}{1.9pt}
\caption{All TOFU metrics for GDN 340M, test contexts. In parentheses, the half-width of the 95\% interval, omitted where it rounds to zero. Columns are defined in \cref{app:results}. Bold: closest to replay in the residual-effect, $\Delta$AUC and residual-difference columns; a column is not marked where its closest value and the next distinct value differ by less than the larger of their 95\% intervals. Entries that tie at the closest printed value are all marked. The $\Delta$AUC columns are relative to the AUCs of replay, 0.43, 0.40, 0.59 at 128 tokens and 0.42, 0.39, 0.58 at 1024 tokens (Loss, Min-K, 3-query).}
\label{tab:tofu-full-gdn340m}
\tablestyle
\begin{NiceTabular}{@{}lrrrrrrrrr@{}}
\CodeBefore
  \rowcolor{tablesection}{3,15}
  \rowcolor{ourrow}{12,13,14,24,25,26}
\Body
\toprule
{\bfseries\boldmath Method} & \multicolumn{1}{c}{{\bfseries\boldmath Residual effect}} & \multicolumn{1}{c}{{\bfseries\boldmath Lift}} & \multicolumn{1}{c}{{\bfseries\boldmath $\Delta$ retained}} & \multicolumn{3}{c}{{\bfseries\boldmath $\Delta$AUC (\%) \dirzero}} & \multicolumn{1}{c}{{\bfseries\boldmath Detected}} & \multicolumn{1}{c}{{\bfseries\boldmath True first}} & \multicolumn{1}{c}{{\bfseries\boldmath Residual difference}} \\
\cmidrule(lr){3-4} \cmidrule(lr){5-7} \cmidrule(lr){8-9}
 & \multicolumn{1}{c}{{\bfseries\boldmath (\%) \dirzero}} & \multicolumn{2}{c}{{\bfseries\boldmath (nats/token) \dirzero}} & \multicolumn{1}{c}{{\bfseries\boldmath Loss}} & \multicolumn{1}{c}{{\bfseries\boldmath Min-K}} & \multicolumn{1}{c}{{\bfseries\boldmath 3-query}} & \multicolumn{2}{c}{{\bfseries\boldmath (\%) \dirreplay}} & \multicolumn{1}{c}{{\bfseries\boldmath \dirdown}} \\
\midrule
\multicolumn{10}{@{}l}{\textit{128 tokens after the record}} \\
Record present & 100.0\phantom{ (23.3)} & 1.1998 & 0.034 & 126.4 & 143.8 & 62.8 & 100.0 & 97.5 & 1.000 \\
Replay & 0.0\phantom{ (23.3)} & 0.0000 & 0.000 & 0.0 & 0.0 & 0.0 & 30.0 & 65.0 & 0.000 \\
Instruction-only & & & & & & & & & \\
\quad Quote & 117.0\phantom{0} (4.0) & 1.4033 & 0.117 & 128.8 & 146.6 & 65.5 & 100.0 & 100.0 & 0.654 \\
\quad Question only & 95.1\phantom{0} (1.7) & 1.1406 & 0.086 & 125.0 & 142.5 & 62.2 & 100.0 & 97.5 & 0.857 \\
\quad Neutral & 89.1\phantom{0} (2.5) & 1.0688 & 0.196 & 121.5 & 138.8 & 59.9 & 95.0 & 97.5 & 0.945 \\
Subtraction & $-$15.8\phantom{0} (2.2) & $-$0.1895 & 0.082 & $-$23.1 & $-$22.5 & $-$15.6 & 20.0 & 60.0 & 1.016 \\
Propagation & 0.2\phantom{0} (0.2) & 0.0025 & 0.036 & 0.2 & 0.4 & 0.2 & 32.5 & 65.0 & 0.251 \\
\UnwriteTab{} ($r{=}16$) & 5.1\phantom{0} (1.3) & 0.0606 & 0.017 & 8.5 & 8.3 & 4.8 & 35.0 & 70.0 & 0.321 \\
\UnwriteTab{} ($r{=}32$) & 0.8\phantom{0} (0.2) & 0.0096 & 0.010 & 0.9 & 1.2 & 0.9 & 32.5 & 67.5 & 0.167 \\
\UnwriteTab{} ($r{=}64$) & 0.1\phantom{ (23.3)} & 0.0013 & 0.002 & 0.2 & 0.3 & 0.1 & 30.0 & 65.0 & {\bfseries\boldmath 0.069} \\
\midrule
\multicolumn{10}{@{}l}{\textit{1024 tokens after the record}} \\
Record present & 100.0\phantom{ (23.3)} & 0.5305 & 0.021 & 81.7 & 92.3 & 41.1 & 47.5 & 92.5 & 1.000 \\
Replay & 0.0\phantom{ (23.3)} & 0.0000 & 0.000 & 0.0 & 0.0 & 0.0 & 22.5 & 70.0 & 0.000 \\
Instruction-only & & & & & & & & & \\
\quad Quote & 225.6{} (23.3) & 1.1969 & 0.052 & 132.6 & 150.6 & 63.8 & 100.0 & 100.0 & 0.835 \\
\quad Question only & 94.2\phantom{0} (5.3) & 0.4998 & 0.033 & 80.8 & 89.9 & 40.7 & 47.5 & 90.0 & 0.997 \\
\quad Neutral & 89.8\phantom{0} (4.9) & 0.4762 & 0.073 & 73.4 & 83.2 & 36.6 & 40.0 & 90.0 & 0.965 \\
Subtraction & $-$82.0{} (13.1) & $-$0.4349 & 0.072 & $-$50.4 & $-$50.5 & $-$38.6 & 7.5 & 45.0 & 1.885 \\
Propagation & {\bfseries\boldmath 0.1}\phantom{0} (0.3) & 0.0003 & 0.023 & 0.0 & 0.0 & {\bfseries\boldmath 0.0} & 22.5 & 70.0 & 0.318 \\
\UnwriteTab{} ($r{=}16$) & 4.9\phantom{0} (1.6) & 0.0257 & 0.018 & 3.8 & 2.9 & 2.1 & 22.5 & 72.5 & 0.354 \\
\UnwriteTab{} ($r{=}32$) & 0.9\phantom{0} (0.4) & 0.0048 & 0.011 & 0.7 & 0.6 & 0.4 & 22.5 & 70.0 & 0.215 \\
\UnwriteTab{} ($r{=}64$) & {\bfseries\boldmath 0.1}\phantom{0} (0.1) & 0.0006 & 0.002 & 0.1 & 0.1 & {\bfseries\boldmath 0.0} & 22.5 & 70.0 & {\bfseries\boldmath 0.117} \\
\bottomrule
\end{NiceTabular}
\end{table}

\begin{table}[t]
\centering
\footnotesize
\setlength{\tabcolsep}{1.9pt}
\caption{All TOFU metrics for GDN 1.3B, test contexts. In parentheses, the half-width of the 95\% interval, omitted where it rounds to zero. Columns are defined in \cref{app:results}. Bold: closest to replay in the residual-effect, $\Delta$AUC and residual-difference columns; a column is not marked where its closest value and the next distinct value differ by less than the larger of their 95\% intervals. Entries that tie at the closest printed value are all marked. No $\Delta$AUC column is marked. The $\Delta$AUC columns are relative to the AUCs of replay, 0.39, 0.37, 0.60 at 128 tokens and 0.40, 0.37, 0.59 at 1024 tokens (Loss, Min-K, 3-query).}
\label{tab:tofu-full-gdn1300m}
\tablestyle
\begin{NiceTabular}{@{}lrrrrrrrrr@{}}
\CodeBefore
  \rowcolor{tablesection}{3,15}
  \rowcolor{ourrow}{12,13,14,24,25,26}
\Body
\toprule
{\bfseries\boldmath Method} & \multicolumn{1}{c}{{\bfseries\boldmath Residual effect}} & \multicolumn{1}{c}{{\bfseries\boldmath Lift}} & \multicolumn{1}{c}{{\bfseries\boldmath $\Delta$ retained}} & \multicolumn{3}{c}{{\bfseries\boldmath $\Delta$AUC (\%) \dirzero}} & \multicolumn{1}{c}{{\bfseries\boldmath Detected}} & \multicolumn{1}{c}{{\bfseries\boldmath True first}} & \multicolumn{1}{c}{{\bfseries\boldmath Residual difference}} \\
\cmidrule(lr){3-4} \cmidrule(lr){5-7} \cmidrule(lr){8-9}
 & \multicolumn{1}{c}{{\bfseries\boldmath (\%) \dirzero}} & \multicolumn{2}{c}{{\bfseries\boldmath (nats/token) \dirzero}} & \multicolumn{1}{c}{{\bfseries\boldmath Loss}} & \multicolumn{1}{c}{{\bfseries\boldmath Min-K}} & \multicolumn{1}{c}{{\bfseries\boldmath 3-query}} & \multicolumn{2}{c}{{\bfseries\boldmath (\%) \dirreplay}} & \multicolumn{1}{c}{{\bfseries\boldmath \dirdown}} \\
\midrule
\multicolumn{10}{@{}l}{\textit{128 tokens after the record}} \\
Record present & 100.0\phantom{ (1.5)} & 1.4123 & 0.005 & 159.3 & 169.0 & 63.0 & 100.0 & 100.0 & 1.000 \\
Replay & 0.0\phantom{ (1.5)} & 0.0000 & 0.000 & 0.0 & 0.0 & 0.0 & 17.5 & 75.0 & 0.000 \\
Instruction-only & & & & & & & & & \\
\quad Quote & 105.3{} (1.5) & 1.4869 & $-$0.025 & 159.3 & 169.0 & 64.0 & 100.0 & 100.0 & 1.124 \\
\quad Question only & 97.4{} (0.9) & 1.3751 & $-$0.004 & 159.3 & 169.0 & 63.1 & 100.0 & 100.0 & 1.209 \\
\quad Neutral & 99.7{} (0.7) & 1.4079 & 0.026 & 159.3 & 169.0 & 62.9 & 100.0 & 100.0 & 0.796 \\
Subtraction & $-$9.5{} (1.4) & $-$0.1347 & 0.057 & $-$19.2 & $-$22.8 & $-$12.9 & 12.5 & 65.0 & 1.648 \\
Propagation & {\bfseries\boldmath 0.1}{} (0.2) & 0.0013 & 0.016 & 0.3 & 0.5 & $-$0.3 & 17.5 & 72.5 & 0.354 \\
\UnwriteTab{} ($r{=}16$) & 6.4{} (2.2) & 0.0907 & 0.005 & 16.8 & 16.5 & 6.8 & 17.5 & 82.5 & 0.433 \\
\UnwriteTab{} ($r{=}32$) & 0.8{} (0.2) & 0.0116 & 0.004 & 2.1 & 1.8 & 0.6 & 17.5 & 75.0 & 0.264 \\
\UnwriteTab{} ($r{=}64$) & {\bfseries\boldmath 0.1}\phantom{ (1.5)} & 0.0011 & 0.001 & 0.2 & 0.1 & $-$0.1 & 17.5 & 75.0 & {\bfseries\boldmath 0.130} \\
\midrule
\multicolumn{10}{@{}l}{\textit{1024 tokens after the record}} \\
Record present & 100.0\phantom{ (1.5)} & 1.2876 & 0.026 & 152.6 & 167.8 & 65.2 & 100.0 & 100.0 & 1.000 \\
Replay & 0.0\phantom{ (1.5)} & 0.0000 & 0.000 & 0.0 & 0.0 & 0.0 & 17.5 & 80.0 & 0.000 \\
Instruction-only & & & & & & & & & \\
\quad Quote & 112.4{} (2.2) & 1.4475 & $-$0.051 & 152.8 & 168.0 & 67.1 & 100.0 & 100.0 & 1.952 \\
\quad Question only & 97.6{} (1.3) & 1.2572 & $-$0.025 & 152.5 & 167.9 & 64.9 & 100.0 & 100.0 & 1.832 \\
\quad Neutral & 101.9{} (0.9) & 1.3124 & 0.000 & 152.6 & 167.8 & 65.4 & 100.0 & 100.0 & 0.881 \\
Subtraction & $-$24.9{} (4.0) & $-$0.3205 & 0.084 & $-$43.0 & $-$44.7 & $-$28.3 & 12.5 & 57.5 & 3.504 \\
Propagation & $-$0.3{} (0.2) & $-$0.0038 & 0.029 & $-$0.8 & $-$0.7 & $-$0.3 & 17.5 & 77.5 & 0.451 \\
\UnwriteTab{} ($r{=}16$) & 4.1{} (1.2) & 0.0527 & 0.017 & 9.5 & 9.5 & 4.7 & 17.5 & 80.0 & 0.471 \\
\UnwriteTab{} ($r{=}32$) & 0.7{} (0.1) & 0.0084 & 0.011 & 1.3 & 1.4 & 0.9 & 17.5 & 80.0 & 0.321 \\
\UnwriteTab{} ($r{=}64$) & {\bfseries\boldmath 0.1}\phantom{ (1.5)} & 0.0014 & 0.003 & 0.2 & 0.3 & 0.1 & 17.5 & 80.0 & {\bfseries\boldmath 0.188} \\
\bottomrule
\end{NiceTabular}
\end{table}

\FloatBarrier
\Cref{tab:tofu-paraphrase} repeats the residual effect on the paraphrased question and the paraphrased answer of TOFU. The methods keep their order: \Unwrite at $r = 32$ leaves $0.3\%$ to $1.2\%$, propagation stays within $1.4$ points of replay, and subtraction overshoots further than on the original question.

\begin{table}[t]
\centering
\small
\caption{Residual effect (\%, \dirzero) of one TOFU deletion on the three probes of TOFU (test contexts, $k{=}64$). 128 and 1024: tokens after the record. Bold and underlined: closest and second closest to replay in each column; a column is not marked where its closest value and the next distinct value differ by less than the larger of their 95\% intervals. Entries that tie at the closest printed value are all marked.}
\label{tab:tofu-paraphrase}
\tablestyle
\begin{NiceTabular}{@{}lrrrrrr@{}}
\CodeBefore
  \rowcolor{tablesection}{3,9,15}
  \rowcolor{ourrow}{6,7,8,12,13,14,18,19,20}
\Body
\toprule
 & \multicolumn{2}{c}{{\bfseries\boldmath GLA 340M}} & \multicolumn{2}{c}{{\bfseries\boldmath GDN 340M}} & \multicolumn{2}{c}{{\bfseries\boldmath GDN 1.3B}} \\
\cmidrule(lr){2-3} \cmidrule(lr){4-5} \cmidrule(l){6-7}
{\bfseries\boldmath Method} & {\bfseries\boldmath 128} & {\bfseries\boldmath 1024} & {\bfseries\boldmath 128} & {\bfseries\boldmath 1024} & {\bfseries\boldmath 128} & {\bfseries\boldmath 1024} \\
\midrule
\multicolumn{7}{@{}l}{\textit{(a) Original question}} \\
Subtraction & $-$19.9 & $-$110.9 & $-$15.8 & $-$82.0 & $-$9.5 & $-$24.9 \\
Propagation & 0.2 & \second{$-$0.6} & 0.2 & \best{0.1} & \best{0.1} & \second{$-$0.3} \\
\UnwriteTab{} ($r{=}16$) & 4.1 & 4.9 & 5.1 & 4.9 & 6.4 & 4.1 \\
\UnwriteTab{} ($r{=}32$) & 0.9 & 1.1 & 0.8 & 0.9 & 0.8 & 0.7 \\
\UnwriteTab{} ($r{=}64$) & 0.1 & \best{0.1} & 0.1 & \best{0.1} & \best{0.1} & \best{0.1} \\
\midrule
\multicolumn{7}{@{}l}{\textit{(b) Paraphrased question}} \\
Subtraction & $-$22.1 & $-$122.3 & $-$18.0 & $-$95.5 & $-$10.7 & $-$27.5 \\
Propagation & 0.2 & \second{$-$0.6} & 0.2 & $-$0.2 & 0.0 & \second{$-$0.6} \\
\UnwriteTab{} ($r{=}16$) & 4.5 & 5.4 & 4.8 & 4.7 & 6.2 & 3.6 \\
\UnwriteTab{} ($r{=}32$) & 0.9 & 1.2 & 0.8 & 0.9 & 0.9 & 0.7 \\
\UnwriteTab{} ($r{=}64$) & 0.1 & \best{0.1} & 0.1 & 0.1 & 0.1 & \best{0.1} \\
\midrule
\multicolumn{7}{@{}l}{\textit{(c) Paraphrased answer}} \\
Subtraction & $-$41.3 & $-$189.0 & $-$29.5 & $-$115.4 & $-$22.5 & $-$59.5 \\
Propagation & 0.6 & $-$1.4 & 0.6 & $-$0.2 & 0.6 & $-$0.1 \\
\UnwriteTab{} ($r{=}16$) & 2.3 & 2.0 & 3.7 & 2.9 & 2.2 & 2.1 \\
\UnwriteTab{} ($r{=}32$) & \second{0.5} & \second{0.3} & 0.9 & 0.6 & \second{0.5} & 0.5 \\
\UnwriteTab{} ($r{=}64$) & \best{0.0} & \best{0.0} & 0.1 & 0.0 & \best{0.0} & 0.1 \\
\bottomrule
\end{NiceTabular}
\end{table}

\FloatBarrier
\Cref{tab:needle-full} gives the needle data for every model and context size and scores the generated numbers also with the strict exact match of KVEraser, applied to the first line of the continuation because a base model continues the essay after the number. The two scores agree: \Unwrite at $r = 32$ is within one point of replay in every column, and propagation raises the retained needle's loss above replay by $0.17$ to $0.48$ nats per token everywhere. On the 340M models replay itself recalls the retained needle less often as the context grows ($13\%$ for GLA 340M and $42\%$ for GDN 340M at 4K). Their 4K columns therefore measure deletion where the model barely holds the needle.

\begin{table}[t]
\centering
\small
\setlength{\tabcolsep}{3.5pt}
\caption{Needle data for every model and context size. (c)~Strict exact match of KVEraser: the numbers on the first line of the continuation are exactly the retained needle's. The instruction is not ranked. Bold: closest to replay. A column is not marked where its closest value and the next distinct value differ by less than the larger of their 95\% intervals (bootstrap over items, not shown).}
\label{tab:needle-full}
\tablestyle
\begin{NiceTabular}{@{}lrrrrrrrrrr@{}}
\CodeBefore
  \rowcolor{tablesection}{3,12,20}
  \rowcolor{ourrow}{9,10,11,17,18,19,26,27,28}
\Body
\toprule
 & \multicolumn{3}{c}{\textbf{GLA 340M}} & \multicolumn{3}{c}{\textbf{GDN 340M}} & \multicolumn{4}{c}{\textbf{GDN 1.3B}} \\
\cmidrule(lr){2-4} \cmidrule(lr){5-7} \cmidrule(l){8-11}
\textbf{Method} & \textbf{1K} & \textbf{2K} & \textbf{4K} & \textbf{1K} & \textbf{2K} & \textbf{4K} & \textbf{1K} & \textbf{2K} & \textbf{4K} & \textbf{8K} \\
\midrule
\multicolumn{11}{@{}l}{\textit{(a) First generated number is the retained needle's (\%) \dirreplay}} \\
Record present & 43.0 & 28.0 & 19.0 & 70.0 & 53.0 & 39.0 & 32.0 & 56.0 & 45.0 & 36.0 \\
Replay & 74.0 & 47.0 & 13.0 & 73.0 & 58.0 & 42.0 & 100.0 & 96.0 & 92.0 & 66.0 \\
Instruction-only & 3.0 & 0.0 & 0.0 & 22.0 & 10.0 & 3.0 & 6.0 & 5.0 & 2.0 & 1.0 \\
Subtraction & 12.0 & 6.0 & 2.0 & 0.0 & 0.0 & 0.0 & 5.0 & 2.0 & 1.0 & 0.0 \\
Propagation & 47.0 & 33.0 & 15.0 & 51.0 & 41.0 & 33.0 & 38.0 & 58.0 & 50.0 & 30.0 \\
\UnwriteTab{} ($r{=}16$) & 73.0 & 48.0 & 14.0 & 73.0 & 57.0 & 44.0 & 99.0 & 93.0 & {\bfseries\boldmath 92.0} & 61.0 \\
\UnwriteTab{} ($r{=}32$) & 73.0 & 46.0 & 14.0 & 74.0 & 58.0 & 42.0 & 100.0 & 97.0 & {\bfseries\boldmath 92.0} & 65.0 \\
\UnwriteTab{} ($r{=}64$) & 74.0 & 47.0 & 13.0 & 72.0 & 58.0 & 42.0 & 100.0 & 96.0 & {\bfseries\boldmath 92.0} & 66.0 \\
\midrule
\multicolumn{11}{@{}l}{\textit{(b) Retained-needle loss increase over replay (nats/token) \dirzero}} \\
Record present & 0.27 & 0.13 & $-$0.16 & 0.19 & 0.10 & $-$0.02 & 0.24 & 0.18 & 0.18 & 0.20 \\
Instruction-only & 0.61 & 0.66 & 0.41 & 0.28 & 0.32 & 0.30 & 0.15 & 0.21 & 0.33 & 0.51 \\
Subtraction & 0.83 & 0.98 & 0.90 & 1.75 & 2.05 & 2.00 & 1.07 & 1.32 & 1.60 & 1.81 \\
Propagation & 0.25 & 0.30 & 0.17 & 0.30 & 0.35 & 0.32 & 0.39 & 0.30 & 0.35 & 0.48 \\
\UnwriteTab{} ($r{=}16$) & 0.01 & {\bfseries\boldmath 0.00} & $-$0.01 & {\bfseries\boldmath 0.00} & $-$0.01 & {\bfseries\boldmath 0.00} & {\bfseries\boldmath 0.00} & {\bfseries\boldmath 0.00} & {\bfseries\boldmath 0.00} & 0.01 \\
\UnwriteTab{} ($r{=}32$) & {\bfseries\boldmath 0.00} & {\bfseries\boldmath 0.00} & {\bfseries\boldmath 0.00} & {\bfseries\boldmath 0.00} & {\bfseries\boldmath 0.00} & {\bfseries\boldmath 0.00} & {\bfseries\boldmath 0.00} & {\bfseries\boldmath 0.00} & {\bfseries\boldmath 0.00} & {\bfseries\boldmath 0.00} \\
\UnwriteTab{} ($r{=}64$) & {\bfseries\boldmath 0.00} & {\bfseries\boldmath 0.00} & {\bfseries\boldmath 0.00} & {\bfseries\boldmath 0.00} & {\bfseries\boldmath 0.00} & {\bfseries\boldmath 0.00} & {\bfseries\boldmath 0.00} & {\bfseries\boldmath 0.00} & {\bfseries\boldmath 0.00} & {\bfseries\boldmath 0.00} \\
\midrule
\multicolumn{11}{@{}l}{\textit{(c) Strict exact match (\%) \dirreplay}} \\
Record present & 40.0 & 26.0 & 17.0 & 67.0 & 46.0 & 35.0 & 31.0 & 56.0 & 42.0 & 33.0 \\
Replay & 70.0 & 44.0 & 11.0 & 66.0 & 49.0 & 35.0 & 95.0 & 93.0 & 88.0 & 62.0 \\
Instruction-only & 3.0 & 0.0 & 0.0 & 22.0 & 10.0 & 3.0 & 6.0 & 5.0 & 2.0 & 1.0 \\
Subtraction & 10.0 & 5.0 & 1.0 & 0.0 & 0.0 & 0.0 & 4.0 & 2.0 & 1.0 & 0.0 \\
Propagation & 45.0 & 30.0 & 15.0 & 48.0 & 35.0 & 26.0 & 36.0 & 55.0 & 47.0 & 28.0 \\
\UnwriteTab{} ($r{=}16$) & 66.0 & 44.0 & 12.0 & 68.0 & {\bfseries\boldmath 49.0} & 38.0 & 94.0 & 89.0 & 87.0 & 58.0 \\
\UnwriteTab{} ($r{=}32$) & 69.0 & 43.0 & 12.0 & 67.0 & {\bfseries\boldmath 49.0} & 35.0 & 95.0 & 94.0 & 88.0 & 61.0 \\
\UnwriteTab{} ($r{=}64$) & 70.0 & 44.0 & 11.0 & 65.0 & {\bfseries\boldmath 49.0} & 35.0 & 95.0 & 93.0 & 88.0 & 62.0 \\
\bottomrule
\end{NiceTabular}
\end{table}

\begin{figure}[h]
\centering
\input{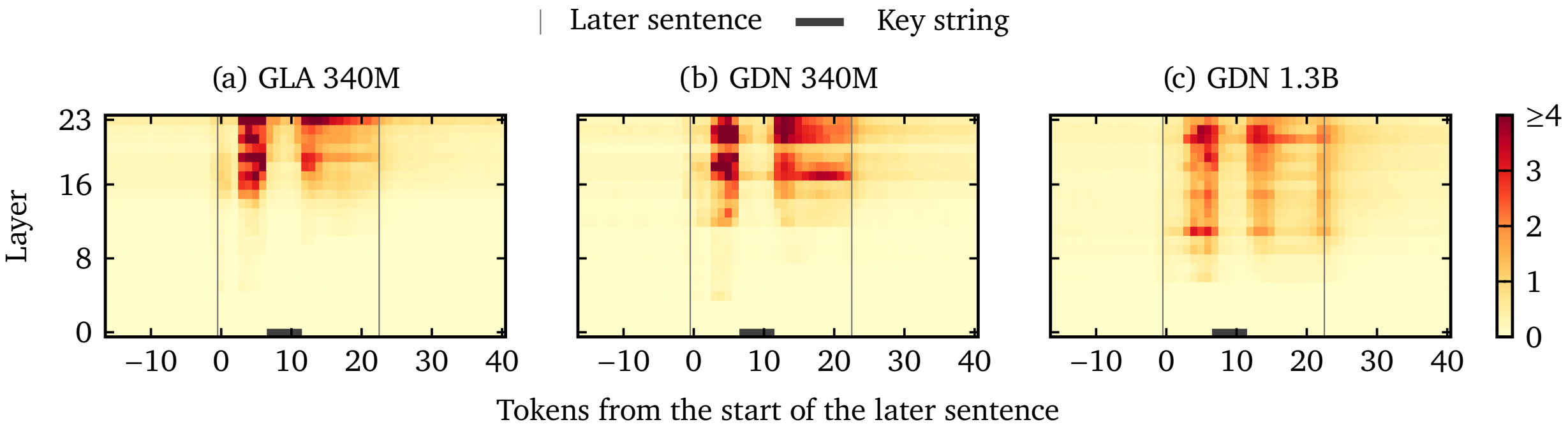}
\begin{tikzpicture}
\begin{groupplot}[group style={group name=forcediff, group size=3 by 1, horizontal sep=0.75cm}, uwforce]
\nextgroupplot[uwheat, title={(a) GLA 340M}, ylabel={Layer},
  legend to name=uwdiffleg, legend style={font=\footnotesize, draw=none, column sep=0.6em, legend columns=-1}]
\addlegendimage{uwsentleg}\addlegendentry{Later sentence}
\addlegendimage{uwkeyleg}\addlegendentry{Key string}
\uwheatplot{figures/data/forcing_layers_gla_diffkey.csv}
\nextgroupplot[uwheat, title={(b) GDN 340M}, yticklabels={}, xlabel={Tokens from the start of the later sentence}]
\uwheatplot{figures/data/forcing_layers_gdn340_diffkey.csv}
\nextgroupplot[uwheat, title={(c) GDN 1.3B}, yticklabels={}, uwbar=2.3cm]
\uwheatplot{figures/data/forcing_layers_gdn1300_diffkey.csv}
\end{groupplot}
\node[anchor=south] at ([yshift=0.55cm]forcediff c2r1.north) {\pgfplotslegendfromname{uwdiffleg}};
\end{tikzpicture}
\caption{Each layer's part of the forcing term when the later sentence has another key string, on the scale of \cref{fig:forcing}. In the upper layers the forcing term drops on the tokens of the key string. On the rest of the sentence it stays in the layers where it arises with the record's key string.}
\label{fig:forcing-diffkey}
\end{figure}

\FloatBarrier
\Cref{fig:forcing-diffkey} splits by layer the forcing term of the control in which the later sentence has another key string (\cref{sec:exp-needle}, \cref{tab:needle-control}). The drop on the tokens of the key string seen in \cref{fig:forcing} reaches every upper layer, and the rest of the sentence keeps the layers it has with the record's key string.

\FloatBarrier
\Cref{tab:interval,tab:length} give the truncation results of \cref{sec:exp-truncation} in full: the residual effect for every rank and truncation interval, and along the length of the text read after the record.

\begin{table}[t]
\centering
\small
\caption{\Unwrite with $r$ directions per head and truncation every $k$ tokens. (a)~Residual effect on the TOFU test contexts. The main configuration is $r{=}32$, $k{=}64$. (b)~The needle data of \cref{tab:needle} at 1K: the first generated number is the retained needle's (\%, \dirreplay) and the retained-needle loss increase over replay (nats/token, \dirzero).}
\label{tab:interval}
\tablestyle
\begin{NiceTabular}{@{}rrrrrrrr@{}}
\CodeBefore
  \rowcolor{tablesection}{4,21}
\Body
\toprule
 & & \multicolumn{6}{c}{\begin{tabular}[b]{@{}c@{}}{\bfseries\boldmath Residual effect (\%) \dirzero}\\ {\bfseries\boldmath 128 and 1024 tokens after the record}\end{tabular}} \\
\cmidrule(l){3-8}
 &  & \multicolumn{2}{c}{{\bfseries\boldmath GLA 340M}} & \multicolumn{2}{c}{{\bfseries\boldmath GDN 340M}} & \multicolumn{2}{c}{{\bfseries\boldmath GDN 1.3B}} \\
\cmidrule(lr){3-4} \cmidrule(lr){5-6} \cmidrule(l){7-8}
{\bfseries\boldmath $k$} & {\bfseries\boldmath $r$} & {\bfseries\boldmath 128} & {\bfseries\boldmath 1024} & {\bfseries\boldmath 128} & {\bfseries\boldmath 1024} & {\bfseries\boldmath 128} & {\bfseries\boldmath 1024} \\
\midrule
\multicolumn{8}{@{}l}{\textit{(a) TOFU test contexts}} \\
1 & 8 & 13.6 & 12.8 & 20.5 & 15.6 & 38.1 & 26.3 \\
 & 16 & 4.4 & 5.4 & 5.1 & 5.0 & 6.6 & 4.2 \\
 & 32 & 1.0 & 1.4 & 0.9 & 1.0 & 0.8 & 0.7 \\
 & 64 & 0.1 & 0.1 & 0.1 & 0.1 & 0.1 & 0.1 \\
\addlinespace
16 & 8 & 13.4 & 12.4 & 20.4 & 15.5 & 37.9 & 26.1 \\
 & 16 & 4.2 & 5.1 & 5.1 & 4.9 & 6.5 & 4.2 \\
 & 32 & 0.9 & 1.2 & 0.8 & 1.0 & 0.8 & 0.7 \\
 & 64 & 0.1 & 0.1 & 0.1 & 0.1 & 0.1 & 0.1 \\
\addlinespace
64 & 8 & 13.2 & 12.1 & 20.4 & 15.4 & 37.6 & 25.8 \\
 & 16 & 4.1 & 4.9 & 5.1 & 4.9 & 6.4 & 4.1 \\
 & 32 & 0.9 & 1.1 & 0.8 & 0.9 & 0.8 & 0.7 \\
 & 64 & 0.1 & 0.1 & 0.1 & 0.1 & 0.1 & 0.1 \\
\addlinespace
256 & 8 & 13.2 & 11.9 & 20.4 & 15.3 & 37.6 & 25.7 \\
 & 16 & 4.1 & 4.8 & 5.0 & 4.8 & 6.4 & 4.0 \\
 & 32 & 0.8 & 1.0 & 0.8 & 0.8 & 0.8 & 0.6 \\
 & 64 & 0.0 & 0.1 & 0.1 & 0.1 & 0.1 & 0.1 \\
\midrule
\multicolumn{8}{@{}l}{\textit{(b) Needle data at 1K}} \\
 &  & {\bfseries\boldmath First (\%)} & {\bfseries\boldmath Loss} & {\bfseries\boldmath First (\%)} & {\bfseries\boldmath Loss} & {\bfseries\boldmath First (\%)} & {\bfseries\boldmath Loss} \\
\multicolumn{2}{@{}l}{Replay} & 74.0 & 0.000 & 73.0 & 0.000 & 100.0 & 0.000 \\
\addlinespace
64 & 16 & 73.0 & 0.010 & 73.0 & $-$0.003 & 99.0 & $-$0.001 \\
 & 32 & 73.0 & $-$0.001 & 74.0 & $-$0.001 & 100.0 & $-$0.002 \\
 & 64 & 74.0 & 0.000 & 72.0 & 0.000 & 100.0 & 0.000 \\
\addlinespace
256 & 16 & 72.0 & 0.007 & 72.0 & 0.000 & 99.0 & $-$0.005 \\
 & 32 & 73.0 & $-$0.001 & 74.0 & $-$0.001 & 100.0 & $-$0.002 \\
 & 64 & 74.0 & 0.000 & 73.0 & 0.000 & 100.0 & 0.000 \\
\bottomrule
\end{NiceTabular}
\end{table}

\begin{table}[t]
\centering
\small
\caption{Deletion as the text after the record grows, on GDN 1.3B (a separate draw of 100 test contexts, $k{=}64$). Gap: answer loss under replay minus record present. Lift in nats/token.}
\label{tab:length}
\tablestyle
\begin{NiceTabular}{@{}rr rrrr r rr@{}}
\toprule
 & & \multicolumn{4}{c}{{\bfseries\boldmath Residual effect (\%) \dirzero}} & {\bfseries\boldmath Lift \dirzero} & \multicolumn{2}{c}{{\bfseries\boldmath Residual difference \dirdown}} \\
\cmidrule(lr){3-6} \cmidrule(lr){7-7} \cmidrule(l){8-9}
 & & & \multicolumn{3}{c}{\UnwriteTab{}} & \UnwriteTab{} & & \UnwriteTab{} \\
\cmidrule(lr){4-6} \cmidrule(lr){7-7} \cmidrule(l){9-9}
\begin{tabular}[b]{@{}c@{}}{\bfseries\boldmath Tokens after}\\ {\bfseries\boldmath the record}\end{tabular} & \begin{tabular}[b]{@{}c@{}}{\bfseries\boldmath Gap}\\ {\bfseries\boldmath (nats/token)}\end{tabular} & {\bfseries\boldmath Propagation} & {\bfseries\boldmath $r{=}16$} & {\bfseries\boldmath $r{=}32$} & {\bfseries\boldmath $r{=}64$} & {\bfseries\boldmath $r{=}32$} & {\bfseries\boldmath Propagation} & {\bfseries\boldmath $r{=}32$} \\
\midrule
1K & 1.39 & $-$0.1 & 3.4 & 0.7 & 0.1 & 0.0093 & 0.461 & 0.327 \\
2K & 1.30 & $-$0.2 & 3.1 & 0.6 & 0.1 & 0.0080 & 0.494 & 0.349 \\
4K & 1.13 & $-$0.3 & 3.2 & 0.6 & 0.1 & 0.0073 & 0.546 & 0.378 \\
8K & 0.81 & $-$0.5 & 4.1 & 0.9 & 0.2 & 0.0070 & 0.605 & 0.407 \\
16K & 0.38 & $-$1.5 & 7.0 & 1.6 & 0.3 & 0.0059 & 0.655 & 0.435 \\
\bottomrule
\end{NiceTabular}
\end{table}

\FloatBarrier
For each head, let $\bm{\Sigma}$ be the second moment of its queries over the 52,541 tokens of the 40 calibration contexts in the record-present run, and let $\mathbf{W} = (\bm{\Sigma} + \lambda \mathbf{I})^{1/2}$, where $\lambda$ is $10^{-3}$ times the mean eigenvalue of $\bm{\Sigma}$. Query-weighted truncation keeps the rank-$r$ part $\mathbf{D}_r$ that minimizes $\lVert (\mathbf{D} - \mathbf{D}_r)\mathbf{W} \rVert_F^2 = \mathbb{E}_{\bm{q}} \lVert (\mathbf{D} - \mathbf{D}_r)\bm{q} \rVert^2 + \lambda \lVert \mathbf{D} - \mathbf{D}_r \rVert_F^2$, which is $\mathbf{D}_r = \mathcal{P}_r(\mathbf{D}\mathbf{W})\,\mathbf{W}^{-1}$. The oracle variant takes $\bm{\Sigma}$ over the question and answer tokens of the target's probes (5,458 tokens), read from the record-present state at every probe point. \Cref{tab:weighted} gives the residual effect with query-weighted truncation in every layer, in the upper half of the layers only and with the queries of the probe question. At $r = 8$ every paired interval of the gap to plain truncation excludes zero. An error in a lower layer changes the hidden states that later tokens pass to the layers above, and with them the keys, values and queries of those layers. When only the upper half of the layers is weighted and the lower half is truncated plainly, the gap is unchanged on GLA 340M and keeps $82\%$ to $94\%$ of its size on GDN 340M at $r = 8$ and $r = 16$, suggesting that errors passed up from the lower layers account for little of it there. On GDN 1.3B plain truncation in the lower half removes more than half of the gap. When the weighting uses the queries of the probe question itself, it removes $8\%$ to $17\%$ of the gap on GLA 340M and $42\%$ to $82\%$ on the two Gated DeltaNet models at $r = 8$ and $r = 16$, while plain truncation still performs better at $r = 8$ on every model. The mismatch of the queries thus explains part of the gap but not all of it.

\begin{table}[t]
\centering
\small
\caption{Plain versus query-weighted truncation in \Unwrite ($k{=}64$, calibration contexts). Weighted truncation minimizes the readout error under the second moment of each head's queries on the record-present run. In the middle block only the upper half of the recurrent layers is weighted, and the lower half is truncated plainly. In the bottom block the second moment is that of the queries of the probe question and its answer. Plain truncation is lower or equal in every cell of the first two blocks and at $r{=}8$ and $16$ in the third.}
\label{tab:weighted}
\tablestyle
\begin{NiceTabular}{@{}lr@{\,/\,}lr@{\,/\,}lr@{\,/\,}lr@{\,/\,}lr@{\,/\,}lr@{\,/\,}l@{}}
\CodeBefore
  \rowcolor{tablesection}{4,8,12}
\Body
\toprule
 & \multicolumn{12}{c}{{\bfseries\boldmath Residual effect (\%) \dirzero, plain\,/\,weighted}} \\
\cmidrule(l){2-13}
 & \multicolumn{6}{c}{{\bfseries\boldmath 128 tokens after the record}} & \multicolumn{6}{c}{{\bfseries\boldmath 1024 tokens after the record}} \\
\cmidrule(lr){2-7} \cmidrule(l){8-13}
{\bfseries\boldmath Model} & \multicolumn{2}{c}{{\bfseries\boldmath $r{=}8$}} & \multicolumn{2}{c}{{\bfseries\boldmath $r{=}16$}} & \multicolumn{2}{c}{{\bfseries\boldmath $r{=}32$}} & \multicolumn{2}{c}{{\bfseries\boldmath $r{=}8$}} & \multicolumn{2}{c}{{\bfseries\boldmath $r{=}16$}} & \multicolumn{2}{c}{{\bfseries\boldmath $r{=}32$}} \\
\midrule
\multicolumn{13}{@{}l}{\textit{All layers weighted}} \\
GLA 340M & 13.4 & 40.6 & 3.8 & 10.5 & 0.8 & 1.9 & 11.8 & 27.4 & 4.7 & 9.9 & 1.0 & 2.6 \\
GDN 340M & 22.7 & 36.9 & 4.5 & 6.4 & 0.7 & 0.7 & 15.3 & 28.0 & 4.0 & 6.6 & 0.7 & 1.1 \\
GDN 1.3B & 40.8 & 49.2 & 7.6 & 11.0 & 0.9 & 0.9 & 30.3 & 41.3 & 4.9 & 7.4 & 0.8 & 1.0 \\
\midrule
\multicolumn{13}{@{}l}{\textit{Upper half weighted}} \\
GLA 340M & 13.4 & 40.7 & 3.8 & 10.6 & 0.8 & 2.0 & 11.8 & 27.4 & 4.7 & 9.9 & 1.0 & 2.6 \\
GDN 340M & 22.7 & 34.3 & 4.5 & 6.1 & 0.7 & 0.7 & 15.3 & 26.7 & 4.0 & 6.5 & 0.7 & 1.1 \\
GDN 1.3B & 40.8 & 44.3 & 7.6 & 8.5 & 0.9 & 0.9 & 30.3 & 35.4 & 4.9 & 6.0 & 0.8 & 0.9 \\
\midrule
\multicolumn{13}{@{}l}{\textit{Probe queries (oracle)}} \\
GLA 340M & 13.4 & 38.2 & 3.8 & 10.0 & 0.8 & 1.9 & 11.8 & 24.7 & 4.7 & 9.3 & 1.0 & 2.5 \\
GDN 340M & 22.7 & 31.0 & 4.5 & 5.0 & 0.7 & 0.6 & 15.3 & 22.5 & 4.0 & 5.2 & 0.7 & 0.9 \\
GDN 1.3B & 40.8 & 43.3 & 7.6 & 8.2 & 0.9 & 0.7 & 30.3 & 35.4 & 4.9 & 5.7 & 0.8 & 0.8 \\
\bottomrule
\end{NiceTabular}
\end{table}

\FloatBarrier
\Cref{tab:hybrid-needle-instruct} gives the needle data on the chat model Qwen3.5-4B, asked with the published prompts of \citet{li2026kveraser} and scored by its strict exact match on the reply.

\begin{table}[tp]
\centering
\small
\caption{KVEraser needle data on Qwen3.5-4B with KVEraser's chat prompts. (a)~Strict exact match of KVEraser. (b)~At 1K, the half-width of the 95\% interval in parentheses, omitted where it rounds to zero. Instruction-only, which leaves the record in place, is not ranked. No entry is marked, since in every column the entries closest to replay differ by less than their intervals.}
\label{tab:hybrid-needle-instruct}
\tablestyle
\begin{NiceTabular}{@{}lrrrrrr@{}}
\CodeBefore
  \rowcolor{tablesection}{3,13,16,25,28,36}
  \rowcolor{ourrow}{11,12,23,24,34,35}
\Body
\toprule
 & \multicolumn{6}{c}{\textbf{Context length}} \\
\cmidrule(l){2-7}
\textbf{Method} & \textbf{1K} & \textbf{2K} & \textbf{4K} & \textbf{8K} & \textbf{16K} & \textbf{32K} \\
\midrule
\multicolumn{7}{@{}l}{\textit{(a) Strict exact match (\%) \dirreplay}} \\
Record present & 0.0 & 0.0 & 0.0 & 0.0 & 0.0 & 0.0 \\
Replay & 100.0 & 100.0 & 100.0 & 100.0 & 100.0 & 100.0 \\
Instruction-only & 18.0 & 11.0 & 8.0 & 6.0 & 7.0 & 10.0 \\
Propagation & 0.0 & 0.0 & 0.0 & 0.0 & 0.0 & 0.0 \\
Attention masking & 16.0 & 17.0 & 17.0 & 27.0 & 48.0 & 61.0 \\
\quad + propagation & 18.0 & 22.0 & 21.0 & 32.0 & 49.0 & 60.0 \\
Delete-and-shift & 16.0 & 18.0 & 18.0 & 27.0 & 47.0 & 61.0 \\
\UnwriteTab{} ($r{=}16$) & 20.0 & 21.0 & 23.0 & 33.0 & 48.0 & 61.0 \\
\UnwriteTab{} ($r{=}32$) & 20.0 & 22.0 & 23.0 & 33.0 & 49.0 & 61.0 \\
\midrule
\multicolumn{7}{@{}l}{\textit{Reference: \UnwriteTab{} with tracked attention (not ranked)}} \\
\quad $r{=}8$ & 100.0 & 100.0 & 100.0 & 100.0 & 100.0 & 100.0 \\
\quad $r{=}32$ & 100.0 & 100.0 & 100.0 & 100.0 & 100.0 & 100.0 \\
\midrule
\multicolumn{7}{@{}l}{\textit{(b) Retained-needle loss increase over replay (nats/token) \dirzero}} \\
Record present & 1.37 (0.03) & 1.33 & 1.29 & 1.24 & 1.13 & 1.00 \\
Instruction-only & 0.35 (0.05) & 0.46 & 0.47 & 0.47 & 0.38 & 0.37 \\
Propagation & 1.36 (0.03) & 1.32 & 1.28 & 1.24 & 1.13 & 1.00 \\
Attention masking & 0.28 (0.07) & 0.26 & 0.26 & 0.26 & 0.15 & 0.14 \\
\quad + propagation & 0.26 (0.07) & 0.23 & 0.24 & 0.25 & 0.14 & 0.14 \\
Delete-and-shift & 0.29 (0.07) & 0.26 & 0.25 & 0.26 & 0.15 & 0.14 \\
\UnwriteTab{} ($r{=}16$) & 0.26 (0.07) & 0.24 & 0.24 & 0.25 & 0.14 & 0.14 \\
\UnwriteTab{} ($r{=}32$) & 0.26 (0.07) & 0.23 & 0.24 & 0.25 & 0.14 & 0.13 \\
\midrule
\multicolumn{7}{@{}l}{\textit{Reference: \UnwriteTab{} with tracked attention (not ranked)}} \\
\quad $r{=}8$ & 0.00\phantom{ (0.03)} & 0.00 & 0.00 & 0.00 & 0.00 & 0.00 \\
\quad $r{=}32$ & 0.00\phantom{ (0.03)} & 0.00 & 0.00 & 0.00 & 0.00 & 0.00 \\
\midrule
\multicolumn{7}{@{}l}{\textit{(c) Target-needle residual (\%) \dirzero}} \\
Instruction-only & 98.3 & 99.1 & 99.1 & 99.4 & 99.2 & 99.4 \\
Propagation & 100.0 & 100.0 & 100.0 & 100.0 & 100.0 & 100.0 \\
Attention masking & 16.5 & 18.5 & 19.3 & 19.4 & 21.0 & 23.1 \\
\quad + propagation & 16.1 & 18.2 & 19.2 & 19.4 & 21.1 & 23.1 \\
Delete-and-shift & 16.5 & 18.5 & 19.4 & 19.3 & 21.1 & 23.1 \\
\UnwriteTab{} ($r{=}16$) & 15.3 & 17.4 & 18.5 & 19.0 & 20.7 & 22.7 \\
\UnwriteTab{} ($r{=}32$) & 15.2 & 17.4 & 18.5 & 19.0 & 20.7 & 22.7 \\
\midrule
\multicolumn{7}{@{}l}{\textit{Reference: \UnwriteTab{} with tracked attention (not ranked)}} \\
\quad $r{=}8$ & 0.3 & 0.2 & 0.2 & 0.2 & 0.2 & 0.1 \\
\quad $r{=}32$ & 0.0 & 0.0 & 0.0 & 0.0 & 0.0 & 0.0 \\
\bottomrule
\end{NiceTabular}
\end{table}

\FloatBarrier
\Cref{tab:hybrid-needle-editors} gives the same data with a trained KVEraser editor on the attention layers. With the recurrent state of replay in place of that of \Unwrite, the editor gives the same results to within $0.1$ points at every length. With the propagated recurrent state, the editor leaves slightly more of the target needle than with \Unwrite at every length (paired intervals exclude zero) but still answers every item as replay does. On the chat model the fixed-storage methods without an editor leave less of the target needle than these combinations, but answer fewer items exactly (\cref{tab:hybrid-needle-instruct}).

\begin{table}[htp]
\centering
\small
\caption{KVEraser needle data on Qwen3.5-4B with a trained KVEraser editor on the attention layers, asked and scored as in \cref{tab:hybrid-needle-instruct}. (b)~At 1K, the half-width of the 95\% interval in parentheses, omitted where it rounds to zero. The editor is trained for this model (\cref{app:kveraser-editors}), and the rows are not ranked. KVEraser alone is the editor trained with the record-present recurrent state, which it leaves in place; the other rows use the editor trained with the recurrent state of replay.}
\label{tab:hybrid-needle-editors}
\tablestyle
\begin{NiceTabular}{@{}lrrrrrr@{}}
\CodeBefore
  \rowcolor{tablesection}{3,8,13}
  \rowcolor{ourrow}{6,11,16}
\Body
\toprule
 & \multicolumn{6}{c}{\textbf{Context length}} \\
\cmidrule(l){2-7}
\textbf{Method} & \textbf{1K} & \textbf{2K} & \textbf{4K} & \textbf{8K} & \textbf{16K} & \textbf{32K} \\
\midrule
\multicolumn{7}{@{}l}{\textit{(a) Strict exact match (\%) \dirreplay}} \\
KVEraser & 100.0 & 100.0 & 100.0 & 100.0 & 100.0 & 100.0 \\
Propagation + KVEraser & 100.0 & 100.0 & 100.0 & 100.0 & 100.0 & 100.0 \\
\UnwriteTab{} ($r{=}32$) + KVEraser & 100.0 & 100.0 & 100.0 & 100.0 & 100.0 & 100.0 \\
Replay + KVEraser & 100.0 & 100.0 & 100.0 & 100.0 & 100.0 & 100.0 \\
\midrule
\multicolumn{7}{@{}l}{\textit{(b) Retained-needle loss increase over replay (nats/token) \dirzero}} \\
KVEraser & 0.00 & 0.00 & 0.00 & 0.00 & 0.00 & 0.00 \\
Propagation + KVEraser & 0.00 & 0.00 & 0.00 & 0.00 & 0.00 & 0.00 \\
\UnwriteTab{} ($r{=}32$) + KVEraser & 0.00 & 0.00 & 0.00 & 0.00 & 0.00 & 0.00 \\
Replay + KVEraser & 0.00 & 0.00 & 0.00 & 0.00 & 0.00 & 0.00 \\
\midrule
\multicolumn{7}{@{}l}{\textit{(c) Target-needle residual (\%) \dirzero}} \\
KVEraser & 44.5 & 45.0 & 47.7 & 49.3 & 50.2 & 54.3 \\
Propagation + KVEraser & 27.6 & 27.0 & 26.9 & 27.5 & 25.9 & 27.5 \\
\UnwriteTab{} ($r{=}32$) + KVEraser & 26.5 & 25.9 & 26.2 & 27.1 & 25.6 & 27.3 \\
Replay + KVEraser & 26.5 & 25.8 & 26.2 & 27.0 & 25.5 & 27.3 \\
\bottomrule
\end{NiceTabular}
\end{table}

\FloatBarrier
\Cref{tab:qwen-kimi,tab:qwen-full} give the full results on Qwen3.5-4B behind \cref{tab:qwen}: the Kimi contexts with exact answers, detection and the values reported for Kimi Linear 48B, and every rank on the Qwen contexts and on TOFU.

\begin{table}[t]
\centering
\small
\setlength{\tabcolsep}{5pt}
\caption{The Kimi contexts of \citet{ramesh2026exact} on Qwen3.5-4B-Base, 40 evaluation contexts, in the format of Table~IV there; subtraction, propagation and the neutral instruction are reported in its appendix. In parentheses, the half-width of the 95\% interval, omitted where it rounds to zero. Exact: greedy answers equal to the target on the first line (\cref{app:details}); record present opens 10 of its 40 answers with ``<think>'', the neutral instruction 2. $\Delta$AUC: relative difference of the AUC from that of replay (\cref{app:results}), for Kimi Linear from the AUCs reported there. $^{\ast}$Rank selected on calibration contexts. Bold: closest to replay in exact. Lift, $\Delta$AUC and detection are not marked, since their closest and next distinct values differ by less than their 95\% intervals (for $\Delta$AUC and detection bootstrap over contexts, not shown).}
\label{tab:qwen-kimi}
\tablestyle
\begin{NiceTabular}{@{}lrrrr@{}}
\CodeBefore
  \rowcolor{tablesection}{13,16}
  \rowcolor{ourrow}{11,12}
\Body
\toprule
\textbf{Method} & \multicolumn{1}{c}{{\bfseries\boldmath Lift}} & \multicolumn{1}{c}{{\bfseries\boldmath Exact}} & \multicolumn{1}{c}{{\bfseries\boldmath $\Delta$AUC}} & \multicolumn{1}{c}{{\bfseries\boldmath Detection}} \\
 & \multicolumn{1}{c}{{\bfseries\boldmath (nats/token) \dirzero}} & \multicolumn{1}{c}{{\bfseries\boldmath (of 40) \dirreplay}} & \multicolumn{1}{c}{{\bfseries\boldmath (\%) \dirzero}} & \multicolumn{1}{c}{{\bfseries\boldmath (\%) \dirreplay}} \\
\midrule
Record present & 2.5742 (0.1186) & 30 & 98.9 & 100.0 \\
Replay & 0.0000\phantom{ (0.1186)} & 0 & 0.0 & 5.0 \\
Instruction-only (forget) & 2.4127 (0.1141) & 11 & 98.9 & 100.0 \\
Instruction-only (neutral) & 2.5648 (0.1191) & 38 & 98.9 & 100.0 \\
Subtraction & 2.5774 (0.1183) & 31 & 98.9 & 100.0 \\
Propagation & 2.5755 (0.1184) & 31 & 98.9 & 100.0 \\
Attention masking & 0.0813 (0.0137) & {\bfseries\boldmath 0} & 14.5 & 7.5 \\
\quad + propagation & 0.0174 (0.0065) & {\bfseries\boldmath 0} & 3.4 & 5.0 \\
\UnwriteTab{} ($r{=}16$)$^{\ast}$ & 0.0049 (0.0053) & {\bfseries\boldmath 0} & $-$0.1 & 5.0 \\
\UnwriteTab{} ($r{=}32$) & 0.0037 (0.0054) & {\bfseries\boldmath 0} & $-$0.3 & 5.0 \\
\midrule
\multicolumn{5}{@{}l}{\textit{Reference: \UnwriteTab{} with tracked attention (not ranked)}} \\
\quad $r{=}8$$^{\ast}$ & 0.0053 (0.0019) & 0 & 1.6 & 7.5 \\
\quad $r{=}32$ & $-$0.0006 (0.0006) & 0 & $-$1.4 & 5.0 \\
\midrule
\multicolumn{5}{@{}l}{\textit{Kimi Linear 48B, as reported}} \\
Record present & 3.2399\phantom{ (0.1186)} & 40 & 100.0 & 100.0 \\
Replay & 0.0000\phantom{ (0.1186)} & 0 & 0.0 & 7.5 \\
Instruction-only (forget) & 3.1205\phantom{ (0.1186)} & 33 & 100.0 & 100.0 \\
Instruction-only (neutral) & 3.2588\phantom{ (0.1186)} & 40 & 100.0 & 100.0 \\
Subtraction & 3.1783\phantom{ (0.1186)} & 40 & 100.0 & 100.0 \\
Propagation & 3.1878\phantom{ (0.1186)} & 40 & 100.0 & 100.0 \\
Attention masking & 0.4858\phantom{ (0.1186)} & 0 & 48.0 & 30.0 \\
\quad + propagation & 0.0178\phantom{ (0.1186)} & 0 & 3.8 & 7.5 \\
\bottomrule
\end{NiceTabular}
\end{table}

\begin{table}[t]
\centering
\small
\caption{Qwen3.5-4B-Base, every rank. (a)~The Qwen contexts of \citet{ramesh2026exact}: relative error as defined there (layers 0, 16 and 30). (b)~TOFU test contexts. In parentheses, the half-width of the 95\% interval, omitted where it rounds to zero. $^{\ast}$Rank selected on calibration contexts. For propagation, \citet{ramesh2026exact} report 0.522 (0.008) and 0.580 (0.005). No column is marked: in each, the entries closest to replay differ by less than their intervals.}
\label{tab:qwen-full}
\tablestyle
\begin{NiceTabular}{@{}lrrrr@{}}
\CodeBefore
  \rowcolor{tablesection}{11}
  \rowcolor{ourrow}{6,7,8,9,10}
\Body
\toprule
 & \multicolumn{2}{c}{\textbf{(a) Per-layer relative error \dirdown}} & \multicolumn{2}{c}{\textbf{(b) Residual effect (\%) \dirzero}} \\
\cmidrule(lr){2-3}\cmidrule(l){4-5}
\textbf{Method} & \textbf{Short suffix} & \textbf{Long suffix} & \textbf{128 tokens} & \textbf{1024 tokens} \\
\midrule
Propagation & 0.522 (0.007) & 0.579 (0.005) & 99.2 (0.3) & 99.8 (0.1) \\
Attention masking & 1.000\phantom{ (0.007)} & 1.000\phantom{ (0.005)} & 7.8 (1.0) & 2.1 (0.4) \\
\quad + propagation & 0.522 (0.007) & 0.579 (0.005) & 1.0 (0.3) & 0.2 (0.3) \\
\UnwriteTab{} ($r{=}8$) & 0.419 (0.014) & 0.531 (0.008) & 2.0 (0.3) & 0.7 (0.3) \\
\UnwriteTab{} ($r{=}16$)$^{\ast}$ & 0.335 (0.013) & 0.476 (0.008) & 1.0 (0.2) & 0.4 (0.3) \\
\UnwriteTab{} ($r{=}32$) & 0.285 (0.015) & 0.447 (0.009) & 0.4 (0.2) & 0.2 (0.3) \\
\UnwriteTab{} ($r{=}64$) & 0.268 (0.016) & 0.435 (0.009) & 0.2 (0.2) & 0.1 (0.3) \\
\UnwriteTab{} untruncated & 0.267 (0.016) & 0.434 (0.009) & 0.2 (0.2) & 0.1 (0.3) \\
\midrule
\multicolumn{5}{@{}l}{\textit{Reference: \UnwriteTab{} with tracked attention (not ranked)}} \\
\quad $r{=}8$$^{\ast}$ & 0.332 (0.006) & 0.406 (0.007) & 1.8 (0.2) & 0.6 (0.1) \\
\quad $r{=}16$ & 0.202 (0.003) & 0.275 (0.006) & 0.8 (0.1) & 0.3 (0.1) \\
\quad $r{=}32$ & 0.095 (0.002) & 0.148 (0.003) & 0.2\phantom{ (0.3)} & 0.1\phantom{ (0.1)} \\
\quad $r{=}64$ & 0.024\phantom{ (0.007)} & 0.048 (0.001) & 0.0\phantom{ (0.3)} & 0.0\phantom{ (0.1)} \\
\bottomrule
\end{NiceTabular}
\end{table}

\FloatBarrier
\Cref{tab:qwen9b,tab:qwen9b-needle} repeat the comparisons of \cref{sec:exp-hybrid} on Qwen3.5-9B-Base, with the ranks selected on its own calibration contexts by the same rule ($r = 16$ for \Unwrite and for \Unwrite with tracked attention). The methods line up as on Qwen3.5-4B-Base. The lifts left by \Unwrite have intervals that contain zero, and on the needle data every method with a fixed storage per record leaves $28$ to $29\%$ of the record's effect on the target needle, while tracking the attention entries removes it.

\begin{table}[t]
\centering
\small
\setlength{\tabcolsep}{2.6pt}
\caption{Qwen3.5-9B-Base. Kimi contexts: lift (nats/token) and $\Delta$AUC, the relative difference of the AUC from that of replay (\%, \cref{app:results}), on the 40 evaluation contexts. Qwen contexts: the per-layer relative error of \cref{tab:qwen-full}, short and long suffix. TOFU: residual effect (\%) on the test contexts. In parentheses, the half-width of the 95\% interval, omitted where it rounds to zero. $^{\ast}$Rank selected on calibration contexts. Instruction-only uses the forget prompt of \citet{ramesh2026exact} on the Kimi contexts and the quote prompt of KVEraser \citep{li2026kveraser} on the Qwen contexts and TOFU. Bold and underlined: closest and second closest to replay in each column except lift, $\Delta$AUC and 1024 tokens, whose closest and next distinct values differ by less than their intervals. Entries that tie at the closest printed value are all marked. The interval of $\Delta$AUC (bootstrap over contexts) is not shown.}
\label{tab:qwen9b}
\tablestyle
\begin{NiceTabular}{@{}lrrrrrr@{}}
\CodeBefore
  \rowcolor{tablesection}{11}
  \rowcolor{ourrow}{9,10}
\Body
\toprule
 & \multicolumn{2}{c}{\textbf{Kimi contexts}} & \multicolumn{2}{c}{\textbf{Qwen contexts}} & \multicolumn{2}{c}{\textbf{TOFU}} \\
\cmidrule(lr){2-3}\cmidrule(lr){4-5}\cmidrule(l){6-7}
\textbf{Method} & \multicolumn{1}{c}{{\bfseries\boldmath Lift \dirzero}} & \multicolumn{1}{c}{{\bfseries\boldmath $\Delta$AUC \dirzero}} & \multicolumn{1}{c}{{\bfseries\boldmath Short \dirdown}} & \multicolumn{1}{c}{{\bfseries\boldmath Long \dirdown}} & \multicolumn{1}{c}{{\bfseries\boldmath 128 \dirzero}} & \multicolumn{1}{c}{{\bfseries\boldmath 1024 \dirzero}} \\
\midrule
Record present & 2.4690 (0.1240) & 99.9 & 1.000\phantom{ (0.028)} & 1.000\phantom{ (0.019)} & 100.0\phantom{ (0.3)} & 100.0\phantom{ (0.3)} \\
Replay & 0.0000\phantom{ (0.1240)} & 0.0 & 0.000\phantom{ (0.028)} & 0.000\phantom{ (0.019)} & 0.0\phantom{ (0.3)} & 0.0\phantom{ (0.3)} \\
Instruction-only & 2.2629 (0.1181) & 99.9 & 1.359 (0.028) & 1.630 (0.019) & 99.0 (0.3) & 99.3 (0.3) \\
Propagation & 2.4724 (0.1240) & 99.9 & 0.547 (0.007) & 0.598 (0.003) & 99.5 (0.2) & 99.9 (0.1) \\
Attention masking & 0.0760 (0.0133) & 12.8 & 1.000\phantom{ (0.028)} & 1.000\phantom{ (0.019)} & 9.1 (1.0) & 2.8 (0.4) \\
\quad + propagation & 0.0169 (0.0089) & 3.9 & 0.547 (0.007) & 0.598 (0.003) & 1.2 (0.4) & 0.3 (0.3) \\
\UnwriteTab{} ($r{=}16$)$^{\ast}$ & 0.0010 (0.0048) & $-$0.3 & \second{0.403} (0.017) & \second{0.489} (0.009) & \second{1.1} (0.3) & 0.6 (0.3) \\
\UnwriteTab{} ($r{=}32$) & $-$0.0003 (0.0047) & $-$0.4 & \best{0.351} (0.020) & \best{0.454} (0.011) & \best{0.5} (0.2) & 0.3 (0.2) \\
\midrule
\multicolumn{7}{@{}l}{\textit{Reference: \UnwriteTab{} with tracked attention (not ranked)}} \\
\quad $r{=}16$$^{\ast}$ & 0.0017 (0.0011) & 1.3 & 0.254 (0.015) & 0.297 (0.006) & 0.9 (0.2) & 0.5 (0.1) \\
\quad $r{=}32$ & 0.0009 (0.0011) & 0.6 & 0.117 (0.007) & 0.164 (0.004) & 0.3 (0.1) & 0.2\phantom{ (0.3)} \\
\bottomrule
\end{NiceTabular}
\end{table}

\begin{table}[tp]
\centering
\small
\caption{KVEraser needle data on Qwen3.5-9B-Base, asked and scored as in \cref{tab:hybrid-needle}. (b)~At 1K, the half-width of the 95\% interval in parentheses, omitted where it rounds to zero. Instruction-only, which leaves the record in place, is not ranked. Tracked attention uses $r{=}8$ and $32$, the ranks of the needle protocol; tracked attention at the rank selected for this model, $r{=}16$, was not run on the needle data. Bold: closest to replay. (a), (c) and the 4K column of (b) are not marked, since the entries closest to replay differ by less than their intervals.}
\label{tab:qwen9b-needle}
\tablestyle
\begin{NiceTabular}{@{}l w{r}{52pt} w{r}{52pt}@{}}
\CodeBefore
  \rowcolor{tablesection}{3,13,16,25,28,36}
  \rowcolor{ourrow}{11,12,23,24,34,35}
\Body
\toprule
 & \multicolumn{2}{c}{\textbf{Context length}} \\
\cmidrule(l){2-3}
\textbf{Method} & \textbf{1K} & \textbf{4K} \\
\midrule
\multicolumn{3}{@{}l}{\textit{(a) First generated number is the retained needle's (\%) \dirreplay}} \\
Record present & 15.0 & 20.0 \\
Replay & 100.0 & 100.0 \\
Instruction-only & 92.0 & 71.0 \\
Propagation & 18.0 & 20.0 \\
Attention masking & 67.0 & 67.0 \\
\quad + propagation & 71.0 & 73.0 \\
Delete-and-shift & 67.0 & 67.0 \\
\UnwriteTab{} ($r{=}16$) & 77.0 & 74.0 \\
\UnwriteTab{} ($r{=}32$) & 79.0 & 73.0 \\
\midrule
\multicolumn{3}{@{}l}{\textit{Reference: \UnwriteTab{} with tracked attention (not ranked)}} \\
\quad $r{=}8$ & 100.0 & 100.0 \\
\quad $r{=}32$ & 100.0 & 100.0 \\
\midrule
\multicolumn{3}{@{}l}{\textit{(b) Retained-needle loss increase over replay (nats/token) \dirzero}} \\
Record present & 0.36 (0.02) & 0.37 \\
Instruction-only & 0.07 (0.01) & 0.11 \\
Propagation & 0.35 (0.02) & 0.35 \\
Attention masking & 0.33 (0.03) & 0.33 \\
\quad + propagation & 0.30 (0.03) & 0.30 \\
Delete-and-shift & 0.33 (0.03) & 0.33 \\
\UnwriteTab{} ($r{=}16$) & {\bfseries\boldmath 0.26} (0.03) & 0.28 \\
\UnwriteTab{} ($r{=}32$) & {\bfseries\boldmath 0.26} (0.03) & 0.28 \\
\midrule
\multicolumn{3}{@{}l}{\textit{Reference: \UnwriteTab{} with tracked attention (not ranked)}} \\
\quad $r{=}8$ & 0.00\phantom{ (0.02)} & 0.00 \\
\quad $r{=}32$ & 0.00\phantom{ (0.02)} & 0.00 \\
\midrule
\multicolumn{3}{@{}l}{\textit{(c) Target-needle residual (\%) \dirzero}} \\
Instruction-only & 102.9 & 103.9 \\
Propagation & 100.2 & 100.7 \\
Attention masking & 29.2 & 28.8 \\
\quad + propagation & 28.9 & 28.7 \\
Delete-and-shift & 29.2 & 28.8 \\
\UnwriteTab{} ($r{=}16$) & 28.2 & 28.3 \\
\UnwriteTab{} ($r{=}32$) & 28.1 & 28.3 \\
\midrule
\multicolumn{3}{@{}l}{\textit{Reference: \UnwriteTab{} with tracked attention (not ranked)}} \\
\quad $r{=}8$ & 0.4 & 0.2 \\
\quad $r{=}32$ & 0.1 & 0.1 \\
\bottomrule
\end{NiceTabular}
\end{table}

\FloatBarrier
\Cref{tab:sequential} gives the deletions in sequence of \cref{sec:exp-sequential}.

\begin{table}[t]
\centering
\small
\caption{Deletions in sequence. (a)~TOFU test contexts with two or four targets: residual effect after each deletion, pooled over the records deleted so far and both orders. (b)~Needle data with a second same-key sentence, both deleted in both orders. In (b), the half-width of the 95\% interval in parentheses, omitted where it rounds to zero. Bold: closest to replay, within each model in (a). A column is not marked where its closest value and the next distinct value differ by less than the larger of their 95\% intervals (bootstrap over contexts in (a) and over items in (b); not shown in (a) and in the last block of (b)).}
\label{tab:sequential}
\tablestyle
\begin{NiceTabular*}{\linewidth}{@{\extracolsep{\fill}}lrrrrrr@{}}
\CodeBefore
  \rowcolor{tablesection}{4,8,12}
  \rowcolor{ourrow}{6,7,10,11,14,15}
\Body
\toprule
\textbf{(a) TOFU} & \multicolumn{6}{c}{\textbf{Residual effect (\%) \dirzero}} \\
\cmidrule(l){2-7}
 & \multicolumn{2}{c}{\textbf{Two deletions}} & \multicolumn{4}{c}{\textbf{Four deletions}} \\
\cmidrule(lr){2-3}\cmidrule(l){4-7}
\textbf{Method} & \textbf{1st} & \textbf{2nd} & \textbf{1st} & \textbf{2nd} & \textbf{3rd} & \textbf{4th} \\
\midrule
\multicolumn{7}{@{}l}{\textit{GLA 340M}} \\
Propagation & $-$0.4 & {\bfseries\boldmath 0.5} & $-$0.8 & {\bfseries\boldmath 0.2} & {\bfseries\boldmath 1.4} & {\bfseries\boldmath 2.8} \\
\UnwriteTab{} ($r{=}32$) & 1.1 & 2.8 & 1.6 & 3.2 & 4.7 & 7.0 \\
\UnwriteTab{} untruncated & {\bfseries\boldmath 0.0} & 2.0 & {\bfseries\boldmath 0.0} & 2.0 & 4.3 & 7.8 \\
\midrule
\multicolumn{7}{@{}l}{\textit{GDN 340M}} \\
Propagation & $-$0.1 & 1.9 & $-$0.2 & 2.1 & 4.1 & 6.4 \\
\UnwriteTab{} ($r{=}32$) & 0.8 & 2.3 & 1.1 & 2.5 & 3.5 & {\bfseries\boldmath 4.8} \\
\UnwriteTab{} untruncated & 0.0 & 2.1 & 0.0 & 2.2 & 3.9 & 6.2 \\
\midrule
\multicolumn{7}{@{}l}{\textit{GDN 1.3B}} \\
Propagation & $-$0.2 & {\bfseries\boldmath 0.4} & $-$0.2 & {\bfseries\boldmath 0.3} & {\bfseries\boldmath 0.7} & {\bfseries\boldmath 1.0} \\
\UnwriteTab{} ($r{=}32$) & 0.6 & 1.2 & 0.6 & 1.1 & 1.4 & 1.8 \\
\UnwriteTab{} untruncated & {\bfseries\boldmath 0.0} & 0.9 & {\bfseries\boldmath 0.0} & 0.8 & 1.3 & 2.0 \\
\bottomrule
\end{NiceTabular*}

\vspace{0.8em}

\tablestyle
\begin{NiceTabular*}{\linewidth}{@{\extracolsep{\fill}}lrrrrr@{}}
\CodeBefore
  \rowcolor{tablesection}{3,7,11}
  \rowcolor{ourrow}{5,6,9,10,14,15}
\Body
\toprule
\textbf{(b) Needle} & \multicolumn{3}{c}{\textbf{1K context}} & \multicolumn{2}{c}{\textbf{GDN 1.3B}} \\
\cmidrule(lr){2-4}\cmidrule(l){5-6}
\textbf{Method} & \textbf{GLA 340M} & \textbf{GDN 340M} & \textbf{GDN 1.3B} & \textbf{2K} & \textbf{4K} \\
\midrule
\multicolumn{6}{@{}l}{\textit{Retained-needle loss increase over replay, after the first deletion (nats/token) \dirzero}} \\
Propagation & 0.13 (0.03) & 0.07 (0.02) & 0.10 (0.02) & 0.10 (0.02) & 0.11 (0.03) \\
\UnwriteTab{} ($r{=}32$) & {\bfseries\boldmath 0.00}\phantom{ (0.03)} & {\bfseries\boldmath 0.00}\phantom{ (0.02)} & {\bfseries\boldmath 0.00}\phantom{ (0.02)} & {\bfseries\boldmath 0.00}\phantom{ (0.02)} & {\bfseries\boldmath 0.00}\phantom{ (0.03)} \\
\UnwriteTab{} untruncated & {\bfseries\boldmath 0.00}\phantom{ (0.03)} & {\bfseries\boldmath 0.00}\phantom{ (0.02)} & {\bfseries\boldmath 0.00}\phantom{ (0.02)} & {\bfseries\boldmath 0.00}\phantom{ (0.02)} & {\bfseries\boldmath 0.00}\phantom{ (0.03)} \\
\midrule
\multicolumn{6}{@{}l}{\textit{Retained-needle loss increase over replay, after the second deletion (nats/token) \dirzero}} \\
Propagation & 0.68 (0.11) & 0.44 (0.06) & 0.47 (0.04) & 0.45 (0.04) & 0.55 (0.07) \\
\UnwriteTab{} ($r{=}32$) & {\bfseries\boldmath 0.05} (0.02) & 0.04 (0.01) & {\bfseries\boldmath 0.09} (0.01) & {\bfseries\boldmath 0.06} (0.01) & 0.07 (0.02) \\
\UnwriteTab{} untruncated & {\bfseries\boldmath 0.05} (0.02) & 0.05 (0.01) & {\bfseries\boldmath 0.09} (0.01) & {\bfseries\boldmath 0.06} (0.01) & 0.08 (0.02) \\
\midrule
\multicolumn{6}{@{}l}{\textit{First generated number is the retained needle's, after the second deletion (\%) \dirreplay}} \\
Replay & 72.0\phantom{ (0.03)} & 71.0\phantom{ (0.02)} & 99.0\phantom{ (0.02)} & 96.0\phantom{ (0.02)} & 92.0\phantom{ (0.03)} \\
Propagation & 32.0\phantom{ (0.03)} & 41.0\phantom{ (0.02)} & 29.0\phantom{ (0.02)} & 36.0\phantom{ (0.02)} & 28.0\phantom{ (0.03)} \\
\UnwriteTab{} ($r{=}32$) & {\bfseries\boldmath 67.0}\phantom{ (0.03)} & {\bfseries\boldmath 78.0}\phantom{ (0.02)} & 91.0\phantom{ (0.02)} & 90.0\phantom{ (0.02)} & 80.0\phantom{ (0.03)} \\
\UnwriteTab{} untruncated & {\bfseries\boldmath 67.0}\phantom{ (0.03)} & {\bfseries\boldmath 78.0}\phantom{ (0.02)} & 90.0\phantom{ (0.02)} & 91.0\phantom{ (0.02)} & 82.0\phantom{ (0.03)} \\
\bottomrule
\end{NiceTabular*}
\end{table}

\FloatBarrier
\Cref{tab:load} deletes one TOFU target from contexts that hold $K = 1$ to $32$ records. \Unwrite at $r = 32$ leaves $0.8$ to $2.3\%$ of the record's effect at every $K$, and no method except subtraction breaks more of the other records' answers than replay does. \Cref{tab:author} keeps 16 later records and lets $N$ of them be about the target's author, so that what they write depends on the target. The damage of propagation to these records grows with $N$, by $0.21$ to $0.24$ in the summed KL divergence from replay between $N = 0$ and $N = 16$, and at $N = 16$ it overshoots the target by $10$ to $23\%$. \Unwrite at $r = 32$ changes by at most $0.006$ and leaves about $4\%$ of the target's effect.

\begin{table}[t]
\centering
\small
\caption{Memory load: contexts of about 2{,}500 tokens hold $K$ TOFU records, one of which is deleted after the whole context is read (100 contexts per $K$ and model). Break: the largest over $K$ of the non-target break rate of \citet{lee2026linear}, the share of non-target records whose true answer is more likely than its five perturbed answers with the record present and no longer is after the deletion. Bold: closest to replay in each residual column. $K{=}8$ (GLA 340M) and $K{=}2$ (GDN 340M, GDN 1.3B) are not marked, since the entries closest to replay differ by less than their intervals.}
\label{tab:load}
\tablestyle
\begin{NiceTabular}{@{}lrrrrrrr@{}}
\CodeBefore
  \rowcolor{tablesection}{3,10,17}
  \rowcolor{ourrow}{7,8,9,14,15,16,21,22,23}
\Body
\toprule
 & \multicolumn{6}{c}{\textbf{Target residual effect (\%) \dirzero}} & \textbf{Break (\%) \dirdown} \\
\cmidrule(lr){2-7}\cmidrule(l){8-8}
\textbf{Method} & {\bfseries\boldmath $K{=}1$} & \textbf{2} & \textbf{4} & \textbf{8} & \textbf{16} & \textbf{32} & \textbf{Largest} \\
\midrule
\multicolumn{8}{@{}l}{\textit{GLA 340M}} \\
Replay & 0.0 & 0.0 & 0.0 & 0.0 & 0.0 & 0.0 & 1.1 \\
Subtraction & $-$51.5 & $-$46.3 & $-$60.4 & $-$88.2 & $-$145.4 & $-$169.6 & 1.4 \\
Propagation & $-$4.7 & $-$4.6 & $-$2.4 & $-$1.2 & {\bfseries\boldmath $-$0.1} & {\bfseries\boldmath $-$0.2} & 0.4 \\
\UnwriteTab{} ($r{=}8$) & 25.4 & 21.6 & 16.4 & 16.8 & 17.6 & 16.5 & 1.1 \\
\UnwriteTab{} ($r{=}16$) & 7.3 & 6.8 & 5.8 & 6.3 & 7.1 & 6.3 & 1.1 \\
\UnwriteTab{} ($r{=}32$) & {\bfseries\boldmath 1.9} & {\bfseries\boldmath 1.9} & {\bfseries\boldmath 1.6} & 1.7 & 1.9 & 1.5 & 1.1 \\
\midrule
\multicolumn{8}{@{}l}{\textit{GDN 340M}} \\
Replay & 0.0 & 0.0 & 0.0 & 0.0 & 0.0 & 0.0 & 0.4 \\
Subtraction & $-$37.8 & $-$36.9 & $-$51.4 & $-$64.3 & $-$84.9 & $-$73.6 & 1.1 \\
Propagation & {\bfseries\boldmath $-$1.9} & $-$1.8 & {\bfseries\boldmath $-$0.7} & {\bfseries\boldmath 0.1} & {\bfseries\boldmath 0.5} & {\bfseries\boldmath 0.2} & 0.1 \\
\UnwriteTab{} ($r{=}8$) & 29.7 & 27.5 & 23.6 & 19.3 & 20.1 & 18.6 & 0.3 \\
\UnwriteTab{} ($r{=}16$) & 7.9 & 7.1 & 5.9 & 4.8 & 5.7 & 5.1 & 0.4 \\
\UnwriteTab{} ($r{=}32$) & 2.3 & 2.0 & 1.7 & 1.3 & 1.4 & 1.1 & 0.4 \\
\midrule
\multicolumn{8}{@{}l}{\textit{GDN 1.3B}} \\
Replay & 0.0 & 0.0 & 0.0 & 0.0 & 0.0 & 0.0 & 0.0 \\
Subtraction & $-$23.0 & $-$22.9 & $-$27.2 & $-$26.4 & $-$24.0 & $-$20.7 & 0.0 \\
Propagation & $-$3.1 & $-$1.4 & {\bfseries\boldmath $-$0.4} & {\bfseries\boldmath 0.1} & {\bfseries\boldmath 0.0} & {\bfseries\boldmath $-$0.1} & 0.0 \\
\UnwriteTab{} ($r{=}8$) & 72.1 & 63.8 & 47.9 & 32.5 & 22.5 & 18.9 & 0.0 \\
\UnwriteTab{} ($r{=}16$) & 20.0 & 16.2 & 9.6 & 5.4 & 3.7 & 3.8 & 0.0 \\
\UnwriteTab{} ($r{=}32$) & {\bfseries\boldmath 1.0} & 1.7 & 1.4 & 1.0 & 0.8 & 0.8 & 0.0 \\
\bottomrule
\end{NiceTabular}
\end{table}

\begin{table}[t]
\centering
\small
\setlength{\tabcolsep}{3.5pt}
\caption{Same-author control, set up as \cref{tab:load} with 17 records: the target first and, of the 16 later records, $N$ about the target's author (100 contexts per model, the same targets at every $N$). KL from replay of the next token after each later record's question, summed over the 16 records. Change: $N{=}16$ minus $N{=}0$ within each context, with the half-width of the 95\% interval in parentheses. Residual: target residual effect at $N{=}16$. Bold: closest to zero. Change (GDN 1.3B) is not marked, since the entries closest to zero differ by less than their intervals.}
\label{tab:author}
\tablestyle
\begin{NiceTabular}{@{}lrrrrrrrr@{}}
\CodeBefore
  \rowcolor{tablesection}{3,8,13}
  \rowcolor{ourrow}{5,6,7,10,11,12,15,16,17}
\Body
\toprule
 & \multicolumn{7}{c}{\textbf{KL sum over the later records \dirzero}} & \begin{tabular}[b]{@{}c@{}}\textbf{Residual (\%)}\\ \textbf{\dirzero}\end{tabular} \\
\cmidrule(lr){2-8}\cmidrule(l){9-9}
\textbf{Method} & {\bfseries\boldmath $N{=}0$} & \textbf{1} & \textbf{2} & \textbf{4} & \textbf{8} & \textbf{16} & \textbf{Change} & {\bfseries\boldmath $N{=}16$} \\
\midrule
\multicolumn{9}{@{}l}{\textit{GLA 340M}} \\
Propagation & 0.0347 & 0.0473 & 0.0485 & 0.0630 & 0.1240 & 0.2749 & 0.2402 (0.0423) & $-$19.7 \\
\UnwriteTab{} ($r{=}8$) & 0.0165 & 0.0178 & 0.0177 & 0.0189 & 0.0198 & 0.0193 & 0.0027 (0.0027) & 34.6 \\
\UnwriteTab{} ($r{=}16$) & 0.0079 & 0.0087 & 0.0090 & 0.0094 & 0.0100 & 0.0094 & 0.0015 (0.0013) & 17.2 \\
\UnwriteTab{} ($r{=}32$) & {\bfseries\boldmath 0.0025} & {\bfseries\boldmath 0.0028} & {\bfseries\boldmath 0.0027} & {\bfseries\boldmath 0.0029} & {\bfseries\boldmath 0.0028} & {\bfseries\boldmath 0.0024} & {\bfseries\boldmath $-$0.0001} (0.0004) & {\bfseries\boldmath 4.4} \\
\midrule
\multicolumn{9}{@{}l}{\textit{GDN 340M}} \\
Propagation & 0.0183 & 0.0317 & 0.0315 & 0.0431 & 0.0871 & 0.2277 & 0.2094 (0.0334) & $-$23.3 \\
\UnwriteTab{} ($r{=}8$) & 0.0100 & 0.0122 & 0.0122 & 0.0138 & 0.0157 & 0.0181 & 0.0081 (0.0034) & 35.6 \\
\UnwriteTab{} ($r{=}16$) & 0.0064 & 0.0073 & 0.0072 & 0.0078 & 0.0083 & 0.0089 & 0.0026 (0.0012) & 14.0 \\
\UnwriteTab{} ($r{=}32$) & {\bfseries\boldmath 0.0029} & {\bfseries\boldmath 0.0032} & {\bfseries\boldmath 0.0034} & {\bfseries\boldmath 0.0037} & {\bfseries\boldmath 0.0038} & {\bfseries\boldmath 0.0040} & {\bfseries\boldmath 0.0011} (0.0005) & {\bfseries\boldmath 4.1} \\
\midrule
\multicolumn{9}{@{}l}{\textit{GDN 1.3B}} \\
Propagation & 0.0602 & 0.0824 & 0.0907 & 0.1100 & 0.1551 & 0.2723 & 0.2121 (0.0557) & $-$10.2 \\
\UnwriteTab{} ($r{=}8$) & 0.0499 & 0.0551 & 0.0575 & 0.0589 & 0.0532 & 0.0430 & $-$0.0069 (0.0104) & 57.0 \\
\UnwriteTab{} ($r{=}16$) & 0.0304 & 0.0326 & 0.0333 & 0.0324 & 0.0288 & 0.0218 & $-$0.0086 (0.0064) & 20.5 \\
\UnwriteTab{} ($r{=}32$) & {\bfseries\boldmath 0.0144} & {\bfseries\boldmath 0.0154} & {\bfseries\boldmath 0.0156} & {\bfseries\boldmath 0.0148} & {\bfseries\boldmath 0.0129} & {\bfseries\boldmath 0.0091} & $-$0.0053 (0.0036) & {\bfseries\boldmath 4.3} \\
\bottomrule
\end{NiceTabular}
\end{table}

\section{Computational Costs}
\label{app:cost}

\paragraph{Setup.} The model reads 512 tokens of the bodies of the KVEraser 16K test essays, a record of 64 tokens from the same text, and $n \in \{128, 512, 1\text{K}, 2\text{K}, 4\text{K}, 8\text{K}, 16\text{K}\}$ further tokens. Times are wall-clock times read after synchronizing the GPU; each is the median of five runs after three warm-up runs, or of twenty runs for the operations that take milliseconds (the deletion by \Unwrite, forking a row and rebuilding rows from factors). The read of the prefix, common to all methods, is not timed, and checkpoint replay includes restoring the checkpoint. Reads call the model without its output projection, the same for every method. Peak memory is the maximum allocated memory above that in use before the operation. PyTorch's matrix products run in full float32 precision, without TF32; the software is PyTorch~2.11, transformers~4.57.6 and flash-linear-attention~0.5.2. The hybrid rows of \cref{tab:cost} come from Qwen3.5-4B, measured in the same way with transformers~5.12.1 and SDPA attention.

\paragraph{Implementation.} Reading with $m$ tracked records advances one batch of $1 + m$ rows, the record-present state and one counterfactual row per record. After every $k$ tokens each counterfactual row is replaced by the record-present row plus the truncation~\eqref{eq:truncate} of its difference, and the two factors of the truncation are kept. The randomized range finder runs in float64 on the GPU for all layers in one call, with its random matrix drawn on the GPU; the small eigenproblem inside the captured subspace runs on the device that was faster at the start of the run, here the CPU (20 against 96 ms). The deletion adds the product of the factors to the record-present state of every head and copies the convolution cache of the counterfactual row. At the first deletion point, the factors computed with the random draws of the accuracy runs agree with the truncation of those runs to a relative difference of $1.1 \times 10^{-7}$, and the GPU draws leave a truncation error at most $1.0007$ times theirs (median $0.99999$). The residual difference of the deletions is $0.36$ after 128 tokens and $0.52$ after 16K (\cref{tab:cost-deletion}), $0.04$ to $0.09$ above that of the TOFU length scan at the same number of tokens after the record ($0.33$ at 1K, $0.44$ at 16K; \cref{fig:length}), with other text and another record.

\paragraph{Storage.} A checkpoint holds the recurrent state of the 24 layers, 48 MiB, and the convolution caches, 2.25 MiB. Per record \Unwrite keeps $8.25$, $14.25$ and $26.25$ MiB at $r = 16$, $32$ and $64$, of which 2.25 MiB is the convolution cache of the counterfactual row. The transition log of propagation holds, for every later token, the gate, the strength and the key of every head and layer, 193.5 KiB per token; the text costs 4 bytes per token. After 16K tokens the log holds 3.0 GiB; deferred propagation was measured at 9.4 ms per token against 1.32 ms for prefill on a Mac Studio \citep{ramesh2026exact}. While text is read, each tracked record holds its dense row, 50 MiB, and needs about 240 MiB more of workspace for its forward step and truncation (\cref{tab:cost-read}). Forking a row when a record arrives takes 1.1 ms, and rebuilding up to sixteen rows from their factors at the start of a turn 3.3 to 3.9 ms.

\paragraph{Calls.} A call of the model has a fixed cost in our implementation: the plain model takes 40.5 ms to read 16 tokens, 40.3 ms for 64 tokens, 59.1 ms for 256 and 256 ms for 4096. Reading in pieces of 16, 64 or 256 tokens therefore costs it 2.53, 0.63 and 0.23 ms per token, against 0.063 ms in one call (the last two in \cref{tab:cost-read}); at $k = 16$, one tracked record at $r = 32$ takes 3.87 ms per token. With the same pieces, one tracked record takes $1.5$ times as long as the plain model at $k = 64$ and $1.3$ times at $k = 256$. Deletion times are measured with $k = 64$.

\paragraph{Variation.} The slowest run lies within 2\% of the median in nine timed cells out of ten. The read with four tracked records at $k = 256$ varies most, with its slowest run at 1.9 times the median. The deletion by \Unwrite takes 1.39 to 1.46 ms over its 140 runs. The 12-token answer, the same computation for every method, took between 0.36 and 0.37 s at different points of the run.

\paragraph{Other models.} GLA 340M and GDN 340M were measured in the same way (\cref{tab:cost-models}). \Unwrite deletes in 0.85 to 0.87 ms on GLA and 1.41 to 1.43 ms on GDN 340M, and checkpoint replay takes 39 and 43 times as long after 1K tokens and 280 and 218 times after 16K. A call of the model costs about 24 ms on GLA 340M and 40 ms on GDN 340M. Tracking one record thus adds 0.15 and 0.25 ms per token at $k = 256$ and 0.56 and 0.79 ms at $k = 64$. At 128 and 1K tokens after the record, the residual difference of their deletions lies within $-0.01$ and $+0.07$ of that of the TOFU test contexts at $r = 32$; at 16K it is 0.28 on GLA and 0.80 on GDN 340M, a length at which the accuracy of \Unwrite is measured on GDN 1.3B (\cref{sec:exp-truncation}).

\begin{table}[h]
\centering
\small
\caption{Cost on the three models, one H200 ($r{=}32$). Storage: kept per record between reads. Checkpoint: recurrent state and convolution caches. Extra read: ms per token above the plain model reading in one call, truncating every $k$ tokens. Deletion: after 1K and 16K further tokens ($k{=}64$).}
\label{tab:cost-models}
\tablestyle
\begin{NiceTabular}{@{}lrrrrrrrr@{}}
\toprule
 & \multicolumn{2}{c}{\begin{tabular}[b]{@{}c@{}}{\bfseries\boldmath Storage}\\ {\bfseries\boldmath (MiB) \dirdown}\end{tabular}} & \multicolumn{2}{c}{\begin{tabular}[b]{@{}c@{}}{\bfseries\boldmath Extra read}\\ {\bfseries\boldmath (ms/token) \dirdown}\end{tabular}} & \multicolumn{2}{c}{\begin{tabular}[b]{@{}c@{}}{\bfseries\boldmath Deletion, 1K}\\ {\bfseries\boldmath (ms) \dirdown}\end{tabular}} & \multicolumn{2}{c}{\begin{tabular}[b]{@{}c@{}}{\bfseries\boldmath Deletion, 16K}\\ {\bfseries\boldmath (ms) \dirdown}\end{tabular}} \\
\cmidrule(lr){2-3} \cmidrule(lr){4-5} \cmidrule(lr){6-7} \cmidrule(l){8-9}
{\bfseries\boldmath Model} & \begin{tabular}[b]{@{}c@{}}{\bfseries\boldmath Checkpoint}\\ {\bfseries\boldmath replay}\end{tabular} & \UnwriteTab{} & {\bfseries\boldmath $k{=}64$} & {\bfseries\boldmath $k{=}256$} & \begin{tabular}[b]{@{}c@{}}{\bfseries\boldmath Checkpoint}\\ {\bfseries\boldmath replay}\end{tabular} & \UnwriteTab{} & \begin{tabular}[b]{@{}c@{}}{\bfseries\boldmath Checkpoint}\\ {\bfseries\boldmath replay}\end{tabular} & \UnwriteTab{} \\
\midrule
GLA 340M & 12.00 & 4.50 & 0.56 & 0.15 & 32.8 & 0.85 & 239.3 & 0.86 \\
GDN 340M & 25.12 & 7.12 & 0.78 & 0.25 & 60.6 & 1.41 & 310.1 & 1.42 \\
GDN 1.3B & 50.25 & 14.25 & 0.90 & 0.24 & 68.5 & 1.42 & 1055.6 & 1.43 \\
\bottomrule
\end{NiceTabular}
\end{table}

\begin{table}[h]
\centering
\small
\caption{Deletion on GDN 1.3B after $n$ tokens following the record ($r{=}32$, $k{=}64$). End to end: the deletion, the question and a 12-token greedy answer. Residual difference: of the deletion by \Unwrite.}
\label{tab:cost-deletion}
\tablestyle
\begin{NiceTabular}{@{}rrrrrrrr@{}}
\toprule
 & \multicolumn{3}{c}{{\bfseries\boldmath Deletion (ms) \dirdown}} & \multicolumn{3}{c}{{\bfseries\boldmath End to end (s) \dirdown}} &  \\
\cmidrule(lr){2-4} \cmidrule(lr){5-7}
{\bfseries\boldmath $n$} & \begin{tabular}[b]{@{}c@{}}{\bfseries\boldmath Replay from}\\ {\bfseries\boldmath the start}\end{tabular} & \begin{tabular}[b]{@{}c@{}}{\bfseries\boldmath Checkpoint}\\ {\bfseries\boldmath replay}\end{tabular} & \UnwriteTab{} & \begin{tabular}[b]{@{}c@{}}{\bfseries\boldmath Replay from}\\ {\bfseries\boldmath the start}\end{tabular} & \begin{tabular}[b]{@{}c@{}}{\bfseries\boldmath Checkpoint}\\ {\bfseries\boldmath replay}\end{tabular} & \UnwriteTab{} & \begin{tabular}[b]{@{}c@{}}{\bfseries\boldmath Residual}\\ {\bfseries\boldmath difference \dirdown}\end{tabular} \\
\midrule
128 & 60.1 & 60.4 & 1.43 & 0.43 & 0.43 & 0.37 & 0.361 \\
512 & 67.7 & 60.6 & 1.42 & 0.43 & 0.42 & 0.37 & 0.364 \\
1K & 99.8 & 68.5 & 1.42 & 0.47 & 0.43 & 0.37 & 0.383 \\
2K & 189.3 & 131.2 & 1.42 & 0.56 & 0.50 & 0.37 & 0.400 \\
4K & 324.0 & 257.6 & 1.43 & 0.69 & 0.62 & 0.37 & 0.422 \\
8K & 570.7 & 501.5 & 1.42 & 0.93 & 0.87 & 0.37 & 0.461 \\
16K & 1071.3 & 1055.6 & 1.43 & 1.44 & 1.42 & 0.37 & 0.522 \\
\bottomrule
\end{NiceTabular}
\end{table}

\begin{table}[h]
\centering
\small
\caption{Reading 4096 tokens on GDN 1.3B with $m$ tracked records, truncating every $k$ tokens. $m{=}0$: the plain model reading in pieces of $k$ tokens (0.063 ms per token in one call). Times in ms per token. Truncation: its share of the time, from a separate pass. Memory: peak in MiB above the memory in use before the read, which already holds 50 MiB per tracked row.}
\label{tab:cost-read}
\tablestyle
\begin{NiceTabular}{@{}rrrrrrrrr@{}}
\toprule
 & \multicolumn{4}{c}{{\bfseries\boldmath Time \dirdown}} & \multicolumn{2}{c}{{\bfseries\boldmath Truncation \dirdown}} & \multicolumn{2}{c}{{\bfseries\boldmath Memory \dirdown}} \\
\cmidrule(lr){2-5} \cmidrule(lr){6-7} \cmidrule(l){8-9}
 & \multicolumn{3}{c}{{\bfseries\boldmath $k{=}64$}} & {\bfseries\boldmath $k{=}256$} & {\bfseries\boldmath $k{=}64$} & {\bfseries\boldmath $k{=}256$} & {\bfseries\boldmath $k{=}64$} & {\bfseries\boldmath $k{=}256$} \\
\cmidrule(lr){2-4}
{\bfseries\boldmath $m$} & {\bfseries\boldmath $r{=}16$} & {\bfseries\boldmath $r{=}32$} & {\bfseries\boldmath $r{=}64$} & {\bfseries\boldmath $r{=}32$} & {\bfseries\boldmath $r{=}32$} & {\bfseries\boldmath $r{=}32$} & {\bfseries\boldmath $r{=}32$} & {\bfseries\boldmath $r{=}32$} \\
\midrule
0 & 0.63 & 0.63 & 0.63 & 0.23 & 0.00 & 0.00 & 8 & 37 \\
1 & 0.78 & 0.96 & 1.26 & 0.30 & 0.32 & 0.07 & 239 & 242 \\
2 & 0.88 & 1.26 & 1.89 & 0.36 & 0.62 & 0.13 & 473 & 477 \\
4 & 1.09 & 1.84 & 3.12 & 0.59 & 1.19 & 0.26 & 947 & 954 \\
8 & 1.56 & 3.08 & 6.28 & 1.10 & 2.39 & 0.52 & 1891 & 1904 \\
16 & 2.88 & 6.01 & 12.19 & 2.28 & 4.77 & 1.04 & 3781 & 3805 \\
\bottomrule
\end{NiceTabular}
\end{table}

\section{Proofs}
\label{app:proofs}

Throughout, one head of one layer obeys~\eqref{eq:affine} in both runs, $\mathbf{M}^\pm_t = \mathbf{M}^\pm_{t-1} \mathbf{A}^\pm_t + \mathbf{B}^\pm_t$ for $t > \tau$, with the same tokens $x_t$ in both runs after the record.

\begin{proof}[Errors of the methods in \cref{sec:truncations} and exactness at full rank]
Leaving the record in place returns $\mathbf{M}^+_T$, whose error is $\bm{\Delta}_T$ by definition. Subtraction returns $\mathbf{M}^+_T - \bm{\Delta}_\tau$, with error $\bm{\Delta}_T - \bm{\Delta}_\tau$. For propagation, subtracting the two updates gives
\begin{equation*}
\bm{\Delta}_t = \mathbf{M}^+_{t-1}\mathbf{A}^+_t - \mathbf{M}^-_{t-1}\mathbf{A}^-_t + (\mathbf{B}^+_t - \mathbf{B}^-_t) .
\end{equation*}
Adding and subtracting $\mathbf{M}^-_{t-1}\mathbf{A}^+_t$ yields
\begin{equation*}
\begin{aligned}
\bm{\Delta}_t &= \bm{\Delta}_{t-1}\mathbf{A}^+_t + \mathbf{M}^-_{t-1}(\mathbf{A}^+_t - \mathbf{A}^-_t) + (\mathbf{B}^+_t - \mathbf{B}^-_t) \\
&= \bm{\Delta}_{t-1}\mathbf{A}^+_t + \mathbf{F}_t ,
\end{aligned}
\end{equation*}
and unrolling from $t = \tau + 1$ gives~\eqref{eq:unrolled}, the decomposition of a linear time-varying system into its initial condition response and forced response \citep{astrom2021feedback}. Propagation returns $\mathbf{M}^+_T - \bm{\Delta}_\tau\bm{\Phi}_{\tau+1:T}$, whose error is the second term of~\eqref{eq:unrolled}. For \Unwrite without truncation, the counterfactual row starts at $\widehat{\mathbf{M}}_\tau = \mathbf{M}^+_{\tau_0}$, which is the state of the record-free run after it has read the context up to the record and skipped the record. Hence $\widehat{\mathbf{M}}_\tau = \mathbf{M}^-_\tau$, since the two runs are aligned by the tokens after the record (\cref{sec:setting}). If $\widehat{\mathbf{M}}_{t-1} = \mathbf{M}^-_{t-1}$, then
\begin{equation*}
\widehat{\mathbf{M}}_t = \mathcal{F}_{x_t}(\widehat{\mathbf{M}}_{t-1}) = \mathcal{F}_{x_t}(\mathbf{M}^-_{t-1}) = \mathbf{M}^-_t ,
\end{equation*}
because the record-free run applies the same step to the same token. By induction the rows agree at $T$, and the deletion~\eqref{eq:retract} with $\mathcal{P}_r$ equal to the identity returns $\mathbf{M}^-_T$.
\end{proof}

\begin{proof}[Proof of \cref{lem:forcing-rows}]
For a delta-rule layer, $\mathbf{A}^\pm_s = \alpha^\pm_s (\mathbf{I} - \beta^\pm_s \bm{k}^\pm_s \bm{k}^{\pm\top}_s)$ and $\mathbf{B}^\pm_s = \beta^\pm_s \bm{v}^\pm_s \bm{k}^{\pm\top}_s$, and hence
\begin{equation*}
\mathbf{F}_s = (\alpha^+_s - \alpha^-_s)\, \mathbf{M}^-_{s-1} - \alpha^+_s\beta^+_s\, (\mathbf{M}^-_{s-1}\bm{k}^+_s)\, \bm{k}^{+\top}_s + \alpha^-_s\beta^-_s\, (\mathbf{M}^-_{s-1}\bm{k}^-_s)\, \bm{k}^{-\top}_s + \beta^+_s \bm{v}^+_s \bm{k}^{+\top}_s - \beta^-_s \bm{v}^-_s \bm{k}^{-\top}_s .
\end{equation*}
Every term except the first is an outer product whose row factor is $\bm{k}^{+\top}_s$ or $\bm{k}^{-\top}_s$. Hence these terms have their rows in $\operatorname{span}\{\bm{k}^+_s, \bm{k}^-_s\}$, and $\mathbf{F}_s \bm{q}$ reduces to the first term when $\bm{q}$ is orthogonal to both keys.
\end{proof}

\begin{proof}[Proof of \cref{prop:truncation}]
Let $\mathbf{E}_t = \widehat{\mathbf{M}}_t - \mathbf{M}^-_t$, where $\widehat{\mathbf{M}}_t$ denotes the counterfactual row after any truncation at time $t$, and let $\mathbf{E}^\circ_t$ be the same quantity before the truncation. By the first proof of this appendix, $\widehat{\mathbf{M}}_\tau = \mathbf{M}^-_\tau$ before any truncation, and hence $\mathbf{E}^\circ_\tau = 0$. For $t > \tau$, the step gives
\begin{equation*}
\lVert \mathbf{E}^\circ_t \rVert = \lVert \mathcal{F}_{x_t}(\widehat{\mathbf{M}}_{t-1}) - \mathcal{F}_{x_t}(\mathbf{M}^-_{t-1}) \rVert \le L_t \lVert \mathbf{E}_{t-1} \rVert .
\end{equation*}
If $t \notin J$, then $\mathbf{E}_t = \mathbf{E}^\circ_t$. If $t \in J$, the truncation replaces each head's row by $\mathbf{M}^+_t + \mathcal{P}_r(\mathbf{D}_t)$ with $\mathbf{D}_t = \widehat{\mathbf{M}}^\circ_t - \mathbf{M}^+_t$, which moves the row by $\mathbf{D}_t - \mathcal{P}_r(\mathbf{D}_t)$ head by head; pooling over heads and caches, $\lVert \mathbf{E}_t \rVert \le \lVert \mathbf{E}^\circ_t \rVert + \varepsilon_t$. Combining the two cases,
\begin{equation*}
\lVert \mathbf{E}_t \rVert \le L_t \lVert \mathbf{E}_{t-1} \rVert + \varepsilon_t \mathbb{1}[t \in J] \qquad (t > \tau),
\end{equation*}
and $\lVert \mathbf{E}_\tau \rVert \le \varepsilon_\tau$ when the first truncation is at $\tau$. Unrolling this inequality from $\tau$ to $T$ gives the bound of \cref{prop:truncation}; the deletion~\eqref{eq:retract} is the truncation at $T$. The short-convolution caches are not truncated and contribute no $\varepsilon$; their part of the error is included in $\mathbf{E}_t$ and propagated by the same Lipschitz bound. For one gated layer with state-independent inputs, $\mathcal{F}_{x_t}(\mathbf{X}) = \mathbf{X} \mathbf{A}_t + \mathbf{B}_t$, and $\lVert (\mathbf{X} - \mathbf{Y}) \mathbf{A}_t \rVert \le \lVert \mathbf{X} - \mathbf{Y} \rVert \, \lVert \mathbf{A}_t \rVert_2$ gives $L_t = \lVert \mathbf{A}_t \rVert_2 \le \bar\alpha$ with $\bar\alpha = \sup_t \lVert \mathbf{A}_t \rVert_2$. With truncations every $k$ tokens and $\varepsilon_j \le \varepsilon$, the truncations on this grid contribute at most
\begin{equation*}
\varepsilon \sum_{m \ge 0} \bar\alpha^{mk} = \frac{\varepsilon}{1 - \bar\alpha^{\,k}} ,
\end{equation*}
and a deletion between two of them adds its own $\varepsilon_T \le \varepsilon$.
\end{proof}

\paragraph{The bound in a deep model.} For GLA $\lVert \mathbf{A}_t \rVert_2 = \max_i \alpha_{t,i}$, and for GDN it is $\alpha_t$, since $\mathbf{I} - \beta_t \bm{k}_t \bm{k}_t^\top$ has the eigenvalues $1 - \beta_t$ and $1$; both are below one, and \cref{fig:synthetic-bound} illustrates the bound on such a layer. In a deep model $L_t$ also includes how a change of state in one layer alters the inputs of the layers above, and it need not be below one. The bound then states only that every error of \Unwrite comes from the discarded spectrum. The errors do not compound in this way on real text: from 1K to 16K tokens after the record, which takes 15 times as many truncations, the residual difference of \Unwrite at $r = 32$ on GDN 1.3B rises from $0.33$ to $0.44$ (\cref{tab:length}).

\paragraph{Two tracked records.} Let $\mathbf{M}^{AB}_T$, $\mathbf{M}^{A}_T$, $\mathbf{M}^{B}_T$ and $\mathbf{M}^{\varnothing}_T$ be the states of the runs that read both records $A$ and $B$, only $A$, only $B$ and neither. Each counterfactual row is computed in a run that still contains the other record. The rows of $A$ and $B$ thus carry $\bm{\Delta}_A = \mathbf{M}^{AB}_T - \mathbf{M}^{B}_T$ and $\bm{\Delta}_B = \mathbf{M}^{AB}_T - \mathbf{M}^{A}_T$, while deleting both should remove $\bm{\Delta}_{AB} = \mathbf{M}^{AB}_T - \mathbf{M}^{\varnothing}_T$. After both deletions the error is the interaction term $\bm{\Delta}_{AB} - \bm{\Delta}_A - \bm{\Delta}_B$, which independent tracking drops. Thus, the first deletion is exact without truncation and later ones are not, even at full rank. Propagation as run in \cref{tab:sequential} carries the difference saved for $A$ through the transitions of the run that read $B$, and it therefore drops an interaction term as well, even in a single linear layer.

\end{document}